\pdfoutput=1
\documentclass[10pt,twocolumn,letterpaper]{article}

\usepackage{preprint}
\usepackage[utf8]{inputenc}
\usepackage[T1]{fontenc}
\usepackage{microtype}
\usepackage{tabularx}
\usepackage{multirow}
\usepackage{pifont}
\usepackage{colortbl}

\graphicspath{{figs/}}
\newcommand{\pipeline}{\textsc{WebRelay}\xspace}
\newcommand{\bench}{\textsc{LH-LiveWeb}\xspace}
\newcommand{\harness}{\textsc{BrowseHarness}\xspace}

\newcommand{\ents}{E}

\DeclareRobustCommand{\cmark}{\textcolor{ForestGreen}{\ding{51}}}
\DeclareRobustCommand{\xmark}{\textcolor{BrickRed}{\ding{55}}}
\definecolor{srcblue}{rgb}{0.21,0.49,0.74}
\newcommand{\srclow}{\cellcolor{srcblue!7}}
\newcommand{\srcmid}{\cellcolor{srcblue!22}}
\newcommand{\srchigh}{\cellcolor{srcblue!40}}

\definecolor{explavender}{HTML}{F3EDF9}
\definecolor{exppeach}{HTML}{FCEBD9}
\definecolor{expgreen}{HTML}{27834A}
\definecolor{expred}{HTML}{C34141}
\definecolor{exporange}{HTML}{B96B30}
\newcolumntype{C}{>{\centering\arraybackslash}X}
\newcommand{\exprow}[1]{\rowcolor{#1}[\dimexpr\tabcolsep+0.2pt\relax][\dimexpr\tabcolsep+0.2pt\relax]}
\newcommand{\expgroup}[1]{\textbf{#1}}
\newcommand{\expgain}[2]{\hspace{0.3pt}\raisebox{0.6ex}{\textcolor{#1}{\fontsize{6.5}{7}\selectfont #2}}}

\usepackage{afterpage}

\usepackage{fvextra}
\usepackage{tcolorbox}
\usepackage{placeins}
\DeclareCaptionType{prompt}[Prompt][List of Prompts]
\newenvironment{promptblock}[2][]{%
  \VerbatimEnvironment
  \begin{prompt*}[tp]
  \def\promptcaption{#2}%
  \def\promptlabel{#1}%
  \begin{tcolorbox}[
    colback=black!2, colframe=black!30,
    boxrule=0.4pt, arc=0pt, left=6pt, right=6pt, top=5pt, bottom=5pt,
    before skip=0pt, after skip=0pt]
  \begin{Verbatim}[fontsize=\footnotesize, breaklines=true, breakanywhere=true,
    breakautoindent=true, breaksymbolleft={}, breaksymbolright={}]%
}{%
  \end{Verbatim}
  \end{tcolorbox}
  \expandafter\caption\expandafter{\promptcaption}%
  \ifx\promptlabel\empty\else\label{\promptlabel}\fi
  \end{prompt*}
}

\definecolor{linkblue}{rgb}{0.21,0.49,0.74}
\usepackage[pagebackref,breaklinks,colorlinks,allcolors=linkblue]{hyperref}
\AtEndPreamble{%
  \crefname{prompt}{Prompt}{Prompts}%
  \Crefname{prompt}{Prompt}{Prompts}%
}

\title{WebRelay: Plan-First Synthesis of Verifiable\texorpdfstring{\\}{ }Long-Horizon Tasks for Browser Agents}

\newcommand{\aff}[1]{\textsuperscript{#1}}
\author{%
Chenting Xu\aff{1,2}\quad Chuang Peng\aff{1,3}\quad Zilin Guo\aff{1,4}\quad Qiang Lin\aff{1,5}\quad Yichen Liu\aff{1}\quad Tiankuo Yao\aff{1}\\
Mingqian Li\aff{1}\quad Zheng Ma\aff{1}\quad Zehuan Wu\aff{1}\quad Lewei Lu\aff{1,6}\quad Dan Xu\aff{4}\\[8pt]
{\small \aff{1}SenseTime Research\quad \aff{2}Peking University\quad \aff{3}Beijing Jiaotong University\quad \aff{4}The Hong Kong University of Science and Technology}\\
{\small \aff{5}Beijing Institute of Technology\quad \aff{6}The InnoHK Centre for Perceptual and Interactive Intelligence (CPII)}\\[4pt]
{\footnotesize\ttfamily prismxu@stu.pku.edu.cn\quad mr.pengc@foxmail.com\quad zguobd@connect.ust.hk\quad 3120251832@bit.edu.cn}\\[-3pt]
{\footnotesize\ttfamily \{liuyichen, yaotiankuo, limingqian, mazheng2, wuzehuan, luotto\}@sensetime.com\quad danxu@cse.ust.hk}%
}
\date{}

\begin{document}
\maketitle

\makeatletter
\newcommand{\queuedfloatsave}{\global\let\queued@savedHref\@currentHref}
\newcommand{\queuedfloatrestore}{\global\let\@currentHref\queued@savedHref}
\newcommand{\queuePageEightFigure}{%
  \ifnum\value{page}<8
    \afterpage{\queuePageEightFigure}%
  \else
    \queuedfloatsave\begin{figure}[t]
\centering
\includegraphics[width=0.97\columnwidth]{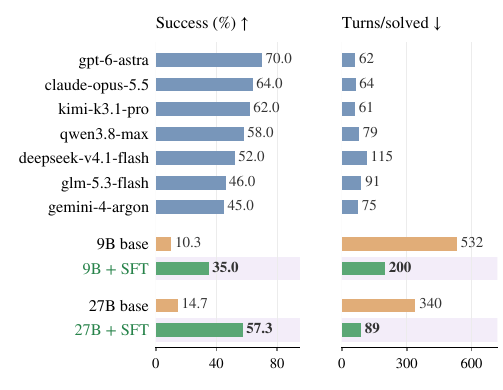}
\caption{Strict success and interaction cost on \bench, where cost measures mean assistant turns per attempt divided by success rate. Green bars highlight the fine-tuned student models.}
\label{fig:pareto}
\end{figure}
\queuedfloatrestore%
  \fi
}
\newcommand{\queuePageSevenRightTable}{%
  \if@firstcolumn
    \afterpage{\queuePageSevenRightTable}%
  \else
    \queuedfloatsave\begin{table}[t]
\centering
\caption{Training stability and generalization. (a) Summary supervision narrows the three-rollout range and lowers pollution, the share of compaction summaries that contain fabricated turns. (b) SFT success (\%) with gains over base models in percentage points, by overlap with training. Bold marks the better setting in (a).}
\label{tab:ablation}
\expgroup{(a) Summary-writing supervision}\par\vspace{5pt}
\begingroup
\fontsize{8.8}{10.8}\selectfont
\setlength{\tabcolsep}{2.5pt}
\renewcommand{\arraystretch}{1.12}
\begin{tabularx}{\linewidth}{lCCC}
\toprule
9B training & \shortstack{Success\\(\%) $\uparrow$} & \shortstack{Range\\(pp) $\downarrow$} & \shortstack{Pollution\\(\%) $\downarrow$} \\
\midrule
\exprow{explavender}
\textbf{With summaries} & \textbf{35.3} & \textbf{1.0} & \textbf{2.7--4.0} \\
w/o summaries & 33.6 & 12.0 & 15--22 \\
\bottomrule
\end{tabularx}
\endgroup
\par\vspace{8pt}\expgroup{(b) Generalization by training overlap}\par\vspace{5pt}
\begingroup
\fontsize{8.8}{10.8}\selectfont
\setlength{\tabcolsep}{2.5pt}
\renewcommand{\arraystretch}{1.12}
\begin{tabularx}{\linewidth}{lCCC}
\toprule
Source overlap & $n$ & 9B SFT & 27B SFT \\
\midrule
\exprow{explavender}
Unseen site & 36 & 26.9\expgain{expgreen}{+20.4} & 46.3\expgain{expgreen}{+38.0} \\
Seen site, new entities & 54 & 36.4\expgain{expgreen}{+27.1} & 65.4\expgain{expgreen}{+53.1} \\
Shared entity & 10 & 56.7\expgain{expgreen}{+26.7} & 53.3\expgain{expgreen}{+3.3} \\
\bottomrule
\end{tabularx}
\endgroup
\end{table}
\queuedfloatrestore%
    \queuedfloatsave\begin{table*}[t]
\centering
\caption{Harness comparison across five shared frontier models, reporting strict success and delivery in percentages. Bold marks the best harness for each model and metric.}
\label{tab:harness}
\begingroup
\fontsize{8.8}{10.8}\selectfont
\setlength{\tabcolsep}{2.5pt}
\renewcommand{\arraystretch}{1.47}
\begin{tabularx}{\linewidth}{l*{8}{C}}
\toprule
Model & \multicolumn{2}{c}{\raisebox{-4pt}{\includegraphics[height=17pt]{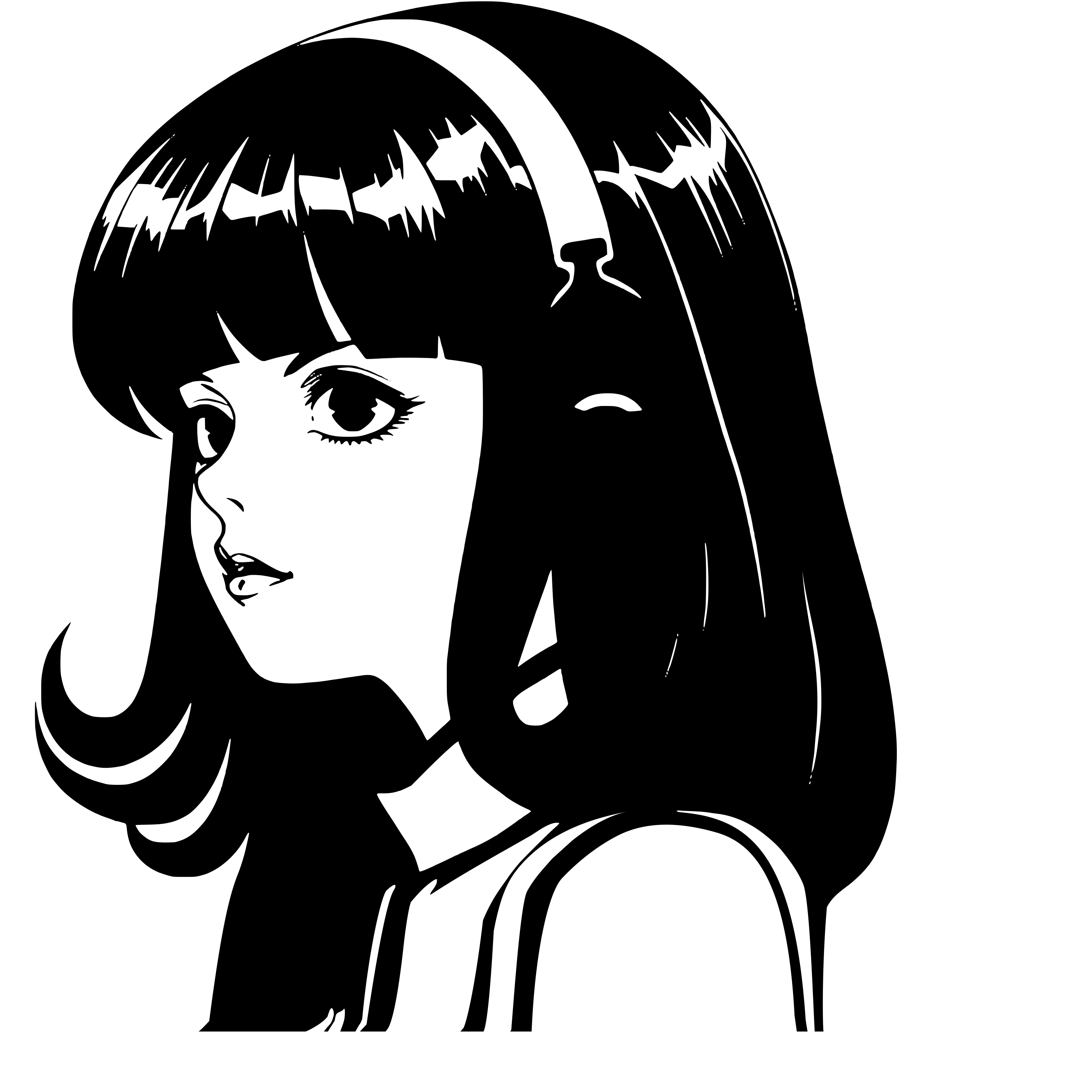}}\hspace{3pt}\shortstack{\textbf{Hermes}}} & \multicolumn{2}{c}{\raisebox{-4pt}{\includegraphics[height=17pt]{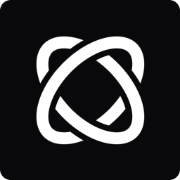}}\hspace{3pt}\shortstack{\textbf{Browser Use}}} & \multicolumn{2}{c}{\raisebox{-4pt}{\includegraphics[height=17pt]{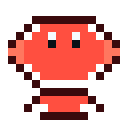}}\hspace{3pt}\shortstack{\textbf{OpenClaw}}} & \multicolumn{2}{c}{\raisebox{-4pt}{\includegraphics[height=17pt]{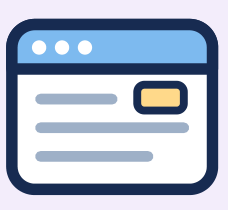}}\hspace{3pt}\shortstack{\textbf{\harness}\\(Ours)}} \\
\cmidrule(lr){2-3}\cmidrule(lr){4-5}\cmidrule(lr){6-7}\cmidrule(lr){8-9}
\exprow{exppeach}
 & Succ. $\uparrow$ & Deliv. $\uparrow$ & Succ. $\uparrow$ & Deliv. $\uparrow$ & Succ. $\uparrow$ & Deliv. $\uparrow$ & Succ. $\uparrow$ & Deliv. $\uparrow$ \\
\midrule
gpt-6-astra & 68.0 & 83.3 & 32.0 & 53.0 & 52.0 & 70.1 & \textbf{70.0} & \textbf{86.6} \\
claude-opus-5.5 & 63.0 & \textbf{81.3} & 39.0 & 62.4 & 28.0 & 47.0 & \textbf{64.0} & 79.4 \\
kimi-k3.1-pro & 57.0 & 76.0 & 44.0 & 70.9 & \textbf{64.0} & 78.6 & 62.0 & \textbf{80.6} \\
deepseek-v4.1-flash & 55.0 & 75.6 & 47.0 & 67.1 & \textbf{57.0} & 77.3 & 52.0 & \textbf{78.0} \\
glm-5.3-flash & 47.0 & 68.2 & 33.0 & 58.9 & \textbf{48.0} & 68.1 & 46.0 & \textbf{69.7} \\
\midrule
\exprow{explavender}
\textbf{Mean} & 58.0 & 76.9 & 39.0 & 62.5 & 49.8 & 68.2 & \textbf{58.8} & \textbf{78.9} \\
\bottomrule
\end{tabularx}
\endgroup
\end{table*}
\queuedfloatrestore%
    \afterpage{\queuePageEightFigure}%
  \fi
}
\newcommand{\queuePageSevenTables}{%
  \ifnum\value{page}<7
    \afterpage{\queuePageSevenTables}%
  \else
    \queuedfloatsave\begin{table}[!t]
\begingroup
\renewenvironment{table}[1][]{}{}
\begin{table}[t]
\centering
\caption{Effect of grading layers across seven frontier models. Removing answer or process verification inflates mean strict success and narrows the best--worst model spread in percentage points; w/o process keeps only the artifact and answer layers (answer-only grading).}
\label{tab:layers}
\begingroup
\fontsize{8.6}{10.6}\selectfont
\setlength{\tabcolsep}{2.5pt}
\renewcommand{\arraystretch}{1.12}
\begin{tabularx}{\linewidth}{lCCC}
\toprule
Grading & \shortstack{Mean succ.\\(\%)} & \shortstack{Increase\\mean (range)} & \shortstack{Best--worst\\(pp)} \\
\midrule
\exprow{explavender}
\textbf{Full grading} & 56.7 & --- & 25 \\
w/o answer & 64.4 & +7.7 (3--13) & 24 \\
w/o process & 80.3 & +23.6 (18--33) & 21 \\
\bottomrule
\end{tabularx}
\endgroup
\end{table}

\par\vspace{8pt}
\begin{table}[t]
\centering
\caption{Cross-benchmark transfer of fine-tuned models, reporting strict success in percentages with superscript point gains over base models. Bold marks the higher of base and SFT. Odysseys uses its strictest score, which requires every rubric item.}
\label{tab:training}
\begingroup
\fontsize{8.5}{10.5}\selectfont
\setlength{\tabcolsep}{2.5pt}
\renewcommand{\arraystretch}{1.12}
\begin{tabularx}{\linewidth}{l>{\hsize=.72\hsize}C>{\hsize=1.28\hsize}C>{\hsize=.72\hsize}C>{\hsize=1.28\hsize}C}
\toprule
 & \multicolumn{2}{c}{\textbf{Qwen3.5-9B}} & \multicolumn{2}{c}{\textbf{Qwen3.5-27B}} \\
\cmidrule(lr){2-3}\cmidrule(lr){4-5}
Benchmark & Base & SFT & Base & SFT \\
\midrule
\exprow{explavender}
\bench & 10.3 & \textbf{35.0}\expgain{expgreen}{+24.7} & 14.7 & \textbf{57.3}\expgain{expgreen}{+42.6} \\
Online-Mind2Web & 54.1 & \textbf{60.3}\expgain{expgreen}{+6.2} & 68.5 & \textbf{75.1}\expgain{expgreen}{+6.6} \\
WebBench & 50.2 & \textbf{57.1}\expgain{expgreen}{+6.9} & 65.3 & \textbf{66.2}\expgain{expgreen}{+0.9} \\
Odysseys & 0.7 & \textbf{8.5}\expgain{expgreen}{+7.8} & 11.6 & \textbf{18.2}\expgain{expgreen}{+6.6} \\
\bottomrule
\end{tabularx}
\endgroup
\end{table}

\endgroup
\end{table}
\queuedfloatrestore%
    \afterpage{\queuePageSevenRightTable}%
  \fi
}
\newcommand{\queuePageFiveRightTable}{%
  \if@firstcolumn
    \afterpage{\queuePageFiveRightTable}%
  \else
    \queuedfloatsave\begin{table}[t]
\centering
\caption{\textbf{Deliverables of the 100 \bench tasks.} Six machine-readable formats span nine tool sites, with every deliverable encoding the retrieved values.}
\label{tab:deliverables}
\footnotesize
\setlength{\tabcolsep}{4pt}
\begin{tabular}{@{}l l r@{}}
\toprule
Deliverable form & Tool sites (tasks) & Tasks \\
\midrule
Diagram & PlantUML (13), Kroki (13) & 26 \\
Chart URL & Image-Charts (12), QuickChart (11) & 23 \\
SQL grid & dbfiddle (14) & 14 \\
Spreadsheet & EtherCalc (14) & 14 \\
Badge & Shields.io (12) & 12 \\
GeoJSON map & uMap (6), geojson.io (5) & 11 \\
\midrule
All & 9 tool sites & 100 \\
\bottomrule
\end{tabular}
\end{table}
\queuedfloatrestore%
    \queuedfloatsave\begin{table*}[t]
\centering
\caption{Main results on \bench in percentages. Breadth and difficulty columns report strict success. Superscripts indicate SFT gains over base models in points, and bold marks column maxima.}
\label{tab:main}
\begingroup
\fontsize{8.6}{10.6}\selectfont
\setlength{\tabcolsep}{2.5pt}
\renewcommand{\arraystretch}{1.39}
\begin{tabularx}{\linewidth}{l*{10}{C}}
\toprule
 & \multicolumn{3}{c}{\textbf{Overall (\%)}} & \multicolumn{4}{c}{\textbf{Breadth: number of entities}} & \multicolumn{3}{c}{\textbf{Difficulty tier}} \\
\cmidrule(lr){2-4}\cmidrule(lr){5-8}\cmidrule(lr){9-11}
Model & Succ. $\uparrow$ & Deliv. $\uparrow$ & Ans. $\uparrow$ & 3--4 & 5--9 & 10--14 & 15--20 & Hard & Med. & Easy \\
\exprow{exppeach}
Tasks & 100 & 100 & 100 & 35 & 27 & 18 & 20 & 31 & 34 & 35 \\
\midrule
\multicolumn{11}{l}{\expgroup{Frontier models}} \\
gpt-6-astra & \textbf{70.0} & \textbf{86.6} & \textbf{94.0} & 71.4 & \textbf{77.8} & 61.1 & \textbf{65.0} & \textbf{29.0} & \textbf{76.5} & \textbf{100.0} \\
claude-opus-5.5 & 64.0 & 79.4 & 88.4 & \textbf{77.1} & 63.0 & 55.6 & 50.0 & 22.6 & 70.6 & 94.3 \\
kimi-k3.1-pro & 62.0 & 80.6 & 89.7 & 71.4 & 63.0 & 61.1 & 45.0 & 9.7 & 73.5 & 97.1 \\
qwen3.8-max & 58.0 & 80.9 & 91.2 & 71.4 & 51.9 & \textbf{66.7} & 35.0 & 16.1 & 58.8 & 94.3 \\
deepseek-v4.1-flash & 52.0 & 78.0 & 90.8 & 68.6 & 63.0 & 27.8 & 30.0 & 9.7 & 47.1 & 94.3 \\
glm-5.3-flash & 46.0 & 69.7 & 80.8 & 62.9 & 40.7 & 38.9 & 30.0 & 12.9 & 29.4 & 91.4 \\
gemini-4-argon & 45.0 & 66.7 & 77.2 & 62.9 & 48.1 & 22.2 & 30.0 & 6.5 & 44.1 & 80.0 \\
\midrule
\textit{Frontier mean} & 56.7 & 77.4 & 87.4 & 69.4 & 58.2 & 47.6 & 40.7 & 15.2 & 57.1 & 93.1 \\
\midrule
\multicolumn{11}{l}{\expgroup{Qwen3.5-9B}} \\
Base & 10.3 & 26.7 & 50.0 & 17.1 & 1.2 & 16.7 & 5.0 & 2.2 & 7.8 & 20.0 \\
\exprow{explavender}
\textbf{+ SFT (ours)} & 35.0\expgain{expgreen}{+24.7} & 53.3\expgain{expgreen}{+26.6} & 68.6\expgain{expgreen}{+18.6} & 56.2\expgain{expgreen}{+39.1} & 33.3\expgain{expgreen}{+32.1} & 13.0\expgain{expred}{$-$3.7} & 20.0\expgain{expgreen}{+15.0} & 6.5\expgain{expgreen}{+4.3} & 26.5\expgain{expgreen}{+18.7} & 68.6\expgain{expgreen}{+48.6} \\
\addlinespace[3pt]
\multicolumn{11}{l}{\expgroup{Qwen3.5-27B}} \\
Base & 14.7 & 38.5 & 60.1 & 22.9 & 3.7 & 16.7 & 13.3 & 1.1 & 12.7 & 28.6 \\
\exprow{explavender}
\textbf{+ SFT (ours)} & 57.3\expgain{expgreen}{+42.6} & 72.7\expgain{expgreen}{+34.2} & 81.7\expgain{expgreen}{+21.6} & 62.9\expgain{expgreen}{+40.0} & 59.3\expgain{expgreen}{+55.6} & 63.0\expgain{expgreen}{+46.3} & 40.0\expgain{expgreen}{+26.7} & 25.8\expgain{expgreen}{+24.7} & 62.7\expgain{expgreen}{+50.0} & 80.0\expgain{expgreen}{+51.4} \\
\bottomrule
\end{tabularx}
\endgroup
\end{table*}

\queuedfloatrestore%
    \afterpage{\queuePageSevenTables}%
  \fi
}
\newcommand{\queuePageFiveLeftFigure}{%
  \ifnum\value{page}<5
    \afterpage{\queuePageFiveLeftFigure}%
  \else
    \queuedfloatsave\begin{figure}[t]
\centering
\includegraphics[width=\columnwidth]{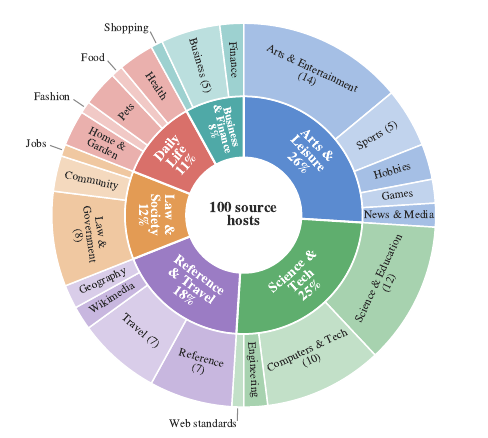}
\caption{\textbf{Source sites of the 100 \bench tasks.} The inner ring groups 100 distinct start hosts into six domains, while the outer ring details 24 categories with parenthesized task counts.}
\label{fig:diversity-sources}
\end{figure}
\queuedfloatrestore%
    \afterpage{\queuePageFiveRightTable}%
  \fi
}
\newcommand{\queuePageFiveTables}{%
  \ifnum\value{page}<4
    \afterpage{\queuePageFiveTables}%
  \else
    \queuedfloatsave\begin{table*}[t]
\centering
\caption{\textbf{Comparison of live-web benchmarks.} Cross-site tasks span multiple websites; Answer key grades against reference values; Live values change over time. Construction indicates authorship, where LLM + human covers LLM-generated tasks with human seeds or review. In Evaluation method, LLM judges use text and VLM judges use visual evidence. Step cap denotes the maximum number of execution steps allowed per task; -- indicates that no explicit limit is provided.}
\label{tab:benchcompare-full}
\footnotesize
\setlength{\tabcolsep}{2.75pt}
\begin{tabular}{@{}l c c c c c c c@{}}
\toprule
\multirow{2}{*}{\textbf{Benchmark}} & \multirow{2}{*}{\textbf{Construction}} & \multirow{2}{*}{\textbf{Deliverable}} & \multirow{2}{*}{\textbf{Evaluation method}} & \multicolumn{3}{c}{\textbf{Properties}} & \multirow{2}{*}{\textbf{Step cap}} \\
\cmidrule(lr){5-7}
& & & & Cross-site & Answer key & Live values & \\
\midrule
WebVoyager~\citep{he2024webvoyager} & LLM + human & Answer & VLM judge, screenshots & \xmark & \xmark & \cmark & 15 \\
Online-Mind2Web~\citep{xue2025illusion} & Human & Site state & VLM judge, key screenshots & \xmark & \xmark & \cmark & 50 \\
WebBench~\citep{webbench2025} & LLM + human & Answer, state, file & Human annotators & \xmark & \xmark & \cmark & 50 \\
AssistantBench~\citep{yoran2024assistantbench} & Human & Short answer & F1 vs.\ gold answer & \cmark & \cmark & \xmark & 30 \\
BrowseComp~\citep{wei2025browsecomp} & Human & Short answer & LLM vs.\ reference & \cmark & \cmark & \xmark & -- \\
WideSearch~\citep{wong2025widesearch} & Human & Table & Cells vs.\ gold table & \cmark & \cmark & \xmark & 50 \\
Mind2Web~2~\citep{gou2025mind2web2} & Human & Cited report & Agent judge, rubric tree & \cmark & \xmark & \cmark & -- \\
Odysseys~\citep{jang2026odysseys} & LLM + human & Answer, state, document & VLM judge per rubric item & \cmark & \xmark & \cmark & 100 \\
BrowserBench~\citep{wuying2026} & Human & Answer or state & LLM judge, criterion & \cmark & \xmark & \cmark & 100 \\
\midrule
\textbf{\bench (Ours)} & LLM + human & Artifact on a tool site & VLM judge, rubric + key & \cmark & \cmark & \cmark & \textbf{150} \\
\bottomrule
\end{tabular}
\end{table*}

\queuedfloatrestore%
    \afterpage{\queuePageFiveLeftFigure}%
  \fi
}
\makeatother
\newcommand{\queueVerificationFigure}{%
  \ifnum\value{page}<3
    \afterpage{\queueVerificationFigure}%
  \else
    \queuedfloatsave\begin{figure*}[!t]
\centering
\includegraphics[width=0.81\textwidth]{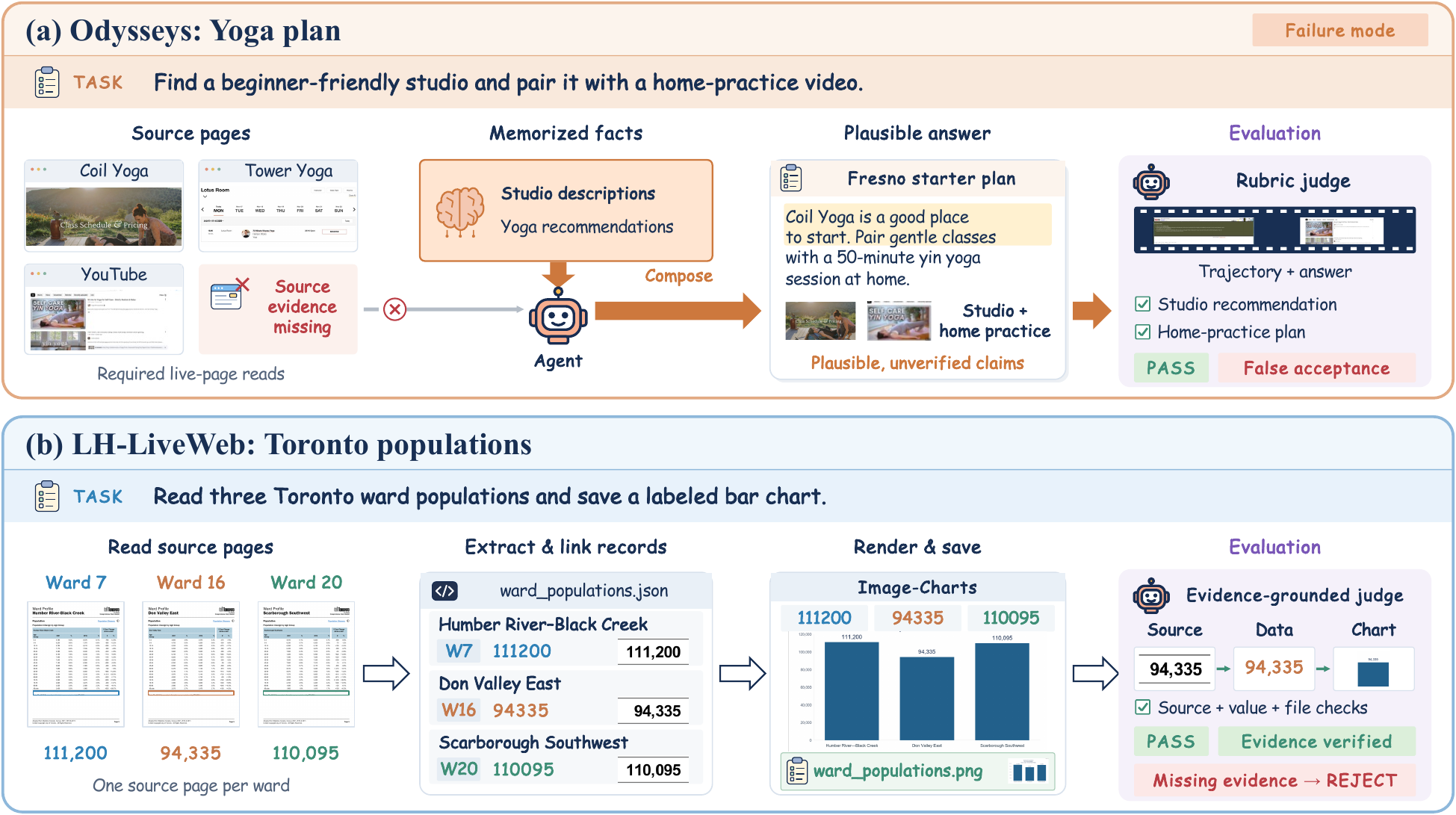}
\caption{\textbf{Evidence-grounded verification of web workflows.} \textbf{(a)} In an Odysseys yoga-planning task, the agent produces a plausible recommendation from memorized facts without live-page reads, yet the rubric judge falsely accepts it. \textbf{(b)} In an \bench task, three Toronto ward populations flow from source pages through structured records into a saved bar chart; the evidence-grounded judge verifies source provenance, entity--value correspondence, and artifact validity, rejecting ungrounded outputs.}
\label{fig:verification}
\end{figure*}
\queuedfloatrestore%
    \afterpage{\queuePageFiveTables}%
  \fi
}
\newcommand{\queueSynthesisTable}{%
  \ifnum\value{page}<2
    \afterpage{\queueSynthesisTable}%
  \else
    \queuedfloatsave\begin{table*}[t]
\centering
\caption{\textbf{Comparison of web-task synthesis methods.} Live: public websites; Sandbox: self-hosted sites; Search API: text-based retrieval. Task-source shading indicates light for model-generated structure, medium for agent-expanded formalization, and dark for deterministic planning. Anti-memorization marks explicit filtering of memorizable values in \pipeline or tool-free questions in WebShaper. In Verifier, LLM judges use text, vision-language model (VLM) judges add screenshots, and gates denote deterministic trajectory checks. Bench.\ indicates evaluation-task generation, and UI-Venus-2 denotes its web-navigation pipeline.}
\label{tab:synthcompare}
\footnotesize
\setlength{\tabcolsep}{3.2pt}
\begin{tabular}{@{}l l l c c l l c@{}}
\toprule
\textbf{Method} & \textbf{Env.} & \textbf{Task source} & \textbf{Cross-site} & \textbf{Anti-memorization} & \textbf{Ends in} & \textbf{Verifier} & \textbf{Bench.} \\
\midrule
NNetNav~\citep{murty2024nnetnav} & Live+Sandbox & \srclow Explore $\rightarrow$ relabel & \xmark & \xmark & State or answer & LLM judge & \xmark \\
Explorer~\citep{pahuja2025explorer} & Live & \srclow Explore $\rightarrow$ summarize & \xmark & \xmark & Site state & VLM judge & \cmark \\
AgentTrek~\citep{xu2024agenttrek} & Live & \srclow Tutorial $\rightarrow$ task spec & \xmark & \xmark & Site state & LLM judge & \xmark \\
PAE~\citep{zhou2024pae} & Live+Sandbox & \srclow Proposal per site & \xmark & \xmark & State or answer & VLM judge & \xmark \\
InSTA~\citep{trabucco2025insta} & Live & \srclow Proposal per site & \xmark & \xmark & State or answer & LLM judge & \cmark \\
Go-Browse~\citep{gandhi2025gobrowse} & Sandbox & \srclow Page graph $\rightarrow$ proposal & \xmark & \xmark & State or answer & VLM judge & \xmark \\
UI-Venus-2~\citep{venus2026} & Live & \srclow Capability catalog $\rightarrow$ task & \xmark & \xmark & State or answer & VLM judge & \xmark \\
WebShaper~\citep{tao2025webshaper} & Search API & \srcmid Formalization $\rightarrow$ expansion & \cmark & \cmark & Short answer & LLM judge & \xmark \\
WebSailor~\citep{li2025websailor} & Search API & \srclow Entity subgraph $\rightarrow$ QA & \cmark & \xmark & Short answer & LLM judge & \xmark \\
WebDancer~\citep{wu2025webdancer} & Search API & \srclow Crawl QA, easy $\rightarrow$ hard & \cmark & \xmark & Short answer & LLM judge & \xmark \\
\midrule
\pipeline (ours) & Live & \srchigh Typed site graph $\rightarrow$ plan & \cmark & \cmark & \textbf{Artifact with values} & LLM judge + gates & \cmark \\
\bottomrule
\end{tabular}
\end{table*}
\queuedfloatrestore%
    \afterpage{\queueVerificationFigure}%
  \fi
}
\afterpage{\queueSynthesisTable}

\begin{abstract}
Long-horizon browser tasks require agents to gather live evidence across websites, carry intermediate values across steps, and synthesize structured artifacts. However, agents may rely on parametric knowledge rather than page content, thus producing plausible yet unsupported results. Furthermore, answer-only grading misses such failures in the execution process. Therefore, we address this with \pipeline, a \emph{plan-first, phrase-last} synthesis framework that locks cross-site routes, deliverables, and trajectory-checkable requirements over a 517-site typed information-flow graph before a language model chooses entities and phrases goals, yielding 3,549 tasks. From this pool, we curate \bench, 100 human-audited live-web tasks across 100 distinct hosts with page-grounded, drift-tolerant answer keys, evaluated across artifact, process, and answer layers from recorded trajectories and screenshots. To unify execution, training, and evaluation, we develop \harness, an integrated browser infrastructure that pairs consistent live interaction with grounding gates filtering covert execution shortcuts from teacher trajectories. On \bench, seven frontier models achieve 45.0\% to 70.0\% strict success, averaging 56.7\%, whereas answer-only grading overstates performance by 18 to 33 percentage points. Comparing four agent harnesses across the same five frontier models reveals a performance spread of nearly 20 points, with \harness ranking highest in mean delivery and performing on par with the best in strict success. Fine-tuning Qwen3.5-9B and Qwen3.5-27B solely on 733 verified \pipeline trajectories lifts strict success from 10.3\% and 14.7\% to 35.0\% and 57.3\%, placing the 27B model within the frontier range, and these gains transfer to three external web benchmarks. Project page: {\urlstyle{same}\url{https://ace-prism.github.io/WebRelay/}}.\vspace*{-12pt}
\end{abstract}
\section{Introduction}
\label{sec:intro}

\begin{figure}[!t]
  \centering
\includegraphics[width=0.95\linewidth]{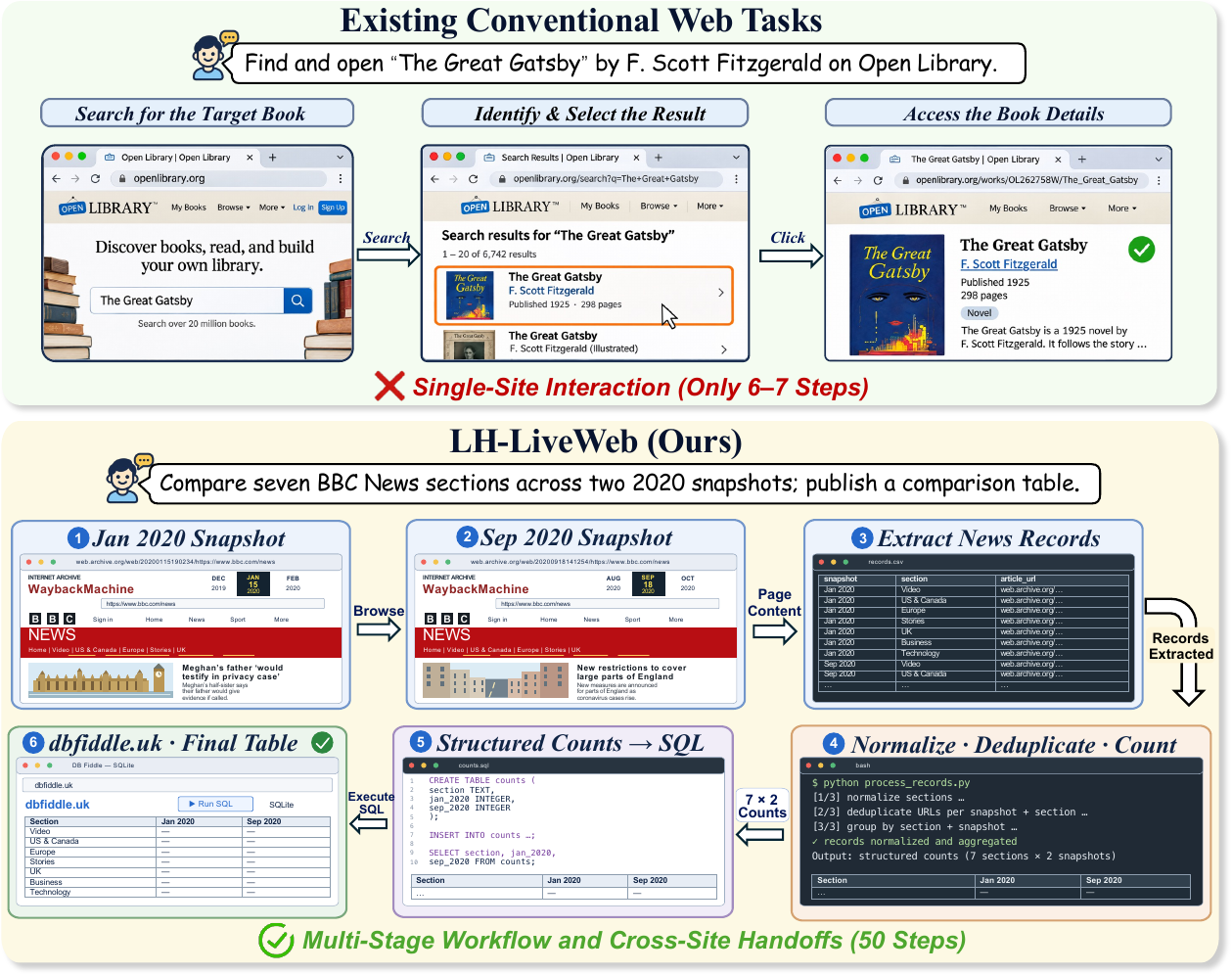}

\caption{\textbf{Short-horizon lookups vs.\ verifiable long-horizon workflows.} \textbf{Top:} Single-site Open Library book retrieval in 6--7 steps. \textbf{Bottom:} An \bench workflow in 50 steps comparing seven BBC News sections across two 2020 snapshots to publish an SQL table. Cross-stage handoffs link live readings to the artifact, requiring provenance and output verification.}
   \label{fig:1}

\end{figure}

\begin{figure*}[!t]
\centering
\includegraphics[width=\textwidth]{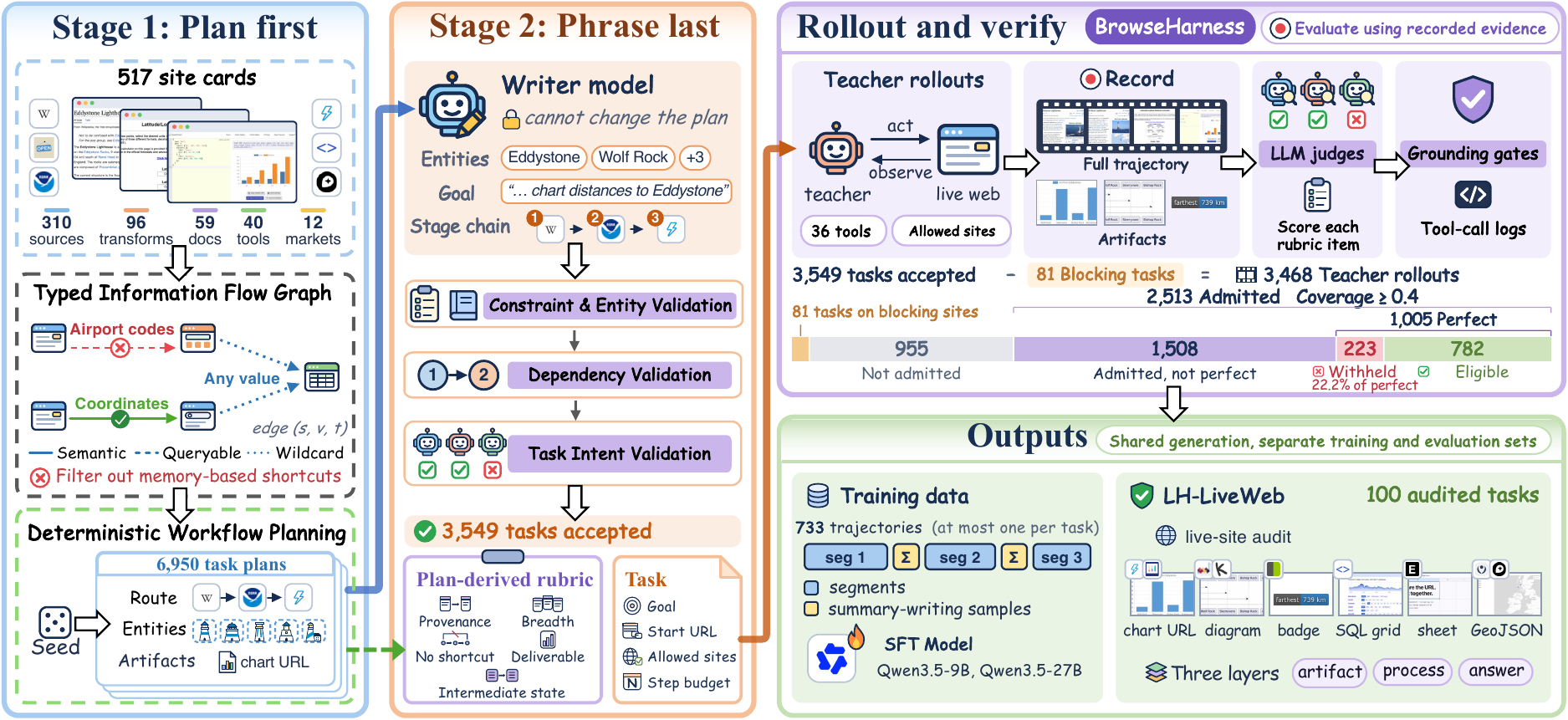}
\caption{\textbf{From typed graphs to verifiable tasks and trajectories.} \textbf{Left:} An information-flow graph over site cards defines valid handoffs; deterministic planning locks the route, entity constraints, and deliverable before phrasing. \textbf{Middle:} A writer instantiates the plan; constraint, dependency, and intent checks filter candidates, and the plan yields the rubric. \textbf{Right:} \harness records teacher rollouts for rubric and grounding checks; verified trajectories supervise training, while a disjoint audited set forms \bench.}
\label{fig:overview}
\end{figure*}

Autonomous browser agents are rapidly advancing from isolated, single-site interactions~\citep{deng2023mind2web,zhou2024webarena,koh2024visualwebarena,2026imitation,he2024webvoyager,xue2025illusion} toward multi-stage workflows across the open web~\citep{jang2026odysseys,wuying2026}. Unlike elementary lookups, these tasks gather multi-page evidence to synthesize structured deliverables such as charts, diagrams, or tables, as exemplified by aggregating historical news snapshots into a published SQL table (Fig.~\ref{fig:1}). Scaling training and evaluation in this regime faces a fundamental bottleneck beyond execution length: \emph{verifiability}. Because stages are coupled by cross-site dependencies, confirming task success requires verifying both the final artifact and its provenance, ensuring that intermediate values are read from live pages and faithfully propagated downstream. This shift calls for \emph{verifiable long-horizon tasks} designed to support both rigorous evaluation and agent training.

Yet constructing verifiable workflows at scale remains challenging: human-curated benchmarks~\citep{xue2025illusion,jang2026odysseys} are labor-intensive to scale, while automated multi-hop generators~\citep{huang2026gta} verify cross-page dependencies only with large language model (LLM) validators. Consequently, agents can bypass intermediate sites via parametric memory, solve stages in isolation, or emit plausible prose ungrounded in web observations, while unconstrained synthesis often yields infeasible live-web tasks. Scalable verifiability therefore requires three criteria: \emph{(i)~dependency}, enforcing cross-stage handoffs where downstream steps strictly consume upstream outputs; \emph{(ii)~artifact grounding}, requiring concrete deliverables that encode the retrieved values; and \emph{(iii)~assessability}, enabling objective verification of both intermediate provenance and final outcomes.

To satisfy these criteria, we introduce \textbf{\pipeline}, a verifiability-driven synthesis framework built on a \emph{plan-first, phrase-last} paradigm. Instead of unconstrained LLM generation, \pipeline first organizes \textbf{517} websites into a typed information-flow graph, where a deterministic planner fixes the cross-site route, entity constraints, and target deliverable. Only after this skeleton is locked does an LLM instantiate concrete entities and phrase the user-facing goal, while automated checks filter out dependency and semantic violations. By deriving evaluation rubrics directly from the plan, \pipeline grounds both intermediate handoffs and final artifacts in observable execution evidence, yielding \textbf{3,549} tasks that pass all construction-time checks.

From this synthesized distribution, we curate \textbf{\bench}, a human-audited benchmark for evaluating browser agents on verifiable live-web workflows. Spanning 100 tasks across 100 distinct hosts and 24 categories, \bench ensures controlled diversity across source domains, entity breadths, and visual or structured deliverables such as charts, diagrams, tables, badges, and geospatial maps. Beyond scoring final outputs alone, \bench pairs plan-derived process requirements verifying live-page acquisition and faithful cross-stage propagation with artifact checks and 841-field, page-derived answer keys tolerant of live content drift.

To operationalize this layered evaluation and collect training data in a consistent browser environment, we build \harness, an integrated infrastructure that pairs anti-shortcut grounding checks with teacher trajectory curation. On \bench, seven frontier models achieve 45.0\% to 70.0\% strict success, averaging 56.7\%, while supervised fine-tuning (SFT) on collected trajectories boosts Qwen3.5-9B and Qwen3.5-27B~\citep{qwen35} from 10.3\% and 14.7\% to 35.0\% and 57.3\%, respectively. These gains generalize to Online-Mind2Web~\citep{xue2025illusion}, WebBench~\citep{webbench2025}, and Odysseys~\citep{jang2026odysseys} with significant pooled improvements for both models, while the 27B model also extends to \bench tasks on unseen source websites. Notably, answer-only grading would overstate frontier success by 18--33 percentage points, confirming the necessity of verifying intermediate provenance alongside final artifacts.

Our main contributions are summarized as follows:
\begin{itemize}[leftmargin=*,itemsep=1pt,topsep=2pt]
\item \textbf{Verifiable task synthesis.} We introduce \pipeline, a \emph{plan-first, phrase-last} framework that decouples deterministic cross-site dependency planning from LLM phrasing to construct verifiable workflows at scale.

\item \textbf{Process- and artifact-grounded benchmark.} We present \bench, a live-web evaluation suite spanning diverse visual and structured deliverables, verified jointly through process requirements, artifact checks, and drift-tolerant answer keys.

\item \textbf{Unified harness and empirical insights.} Through \harness, we integrate anti-shortcut trajectory collection with layered evaluation, achieving strong fine-tuning gains, cross-benchmark generalization, and clear evidence of answer-only overestimation.
\end{itemize}
\section{Related Work}
\label{sec:related}

\paragraph{Web-agent benchmarks.}
Early benchmarks use controlled environments such as MiniWoB++~\citep{liu2018miniwob}, WebShop~\citep{yao2022webshop}, WebArena~\citep{zhou2024webarena}, VisualWebArena~\citep{koh2024visualwebarena}, and WorkArena~\citep{drouin2024workarena}, or offline demonstrations in Mind2Web~\citep{deng2023mind2web}. Live-web benchmarks assess interactive execution in WebVoyager~\citep{he2024webvoyager}, WebCanvas~\citep{pan2024webcanvas}, and Online-Mind2Web~\citep{xue2025illusion}, or information seeking in AssistantBench~\citep{yoran2024assistantbench}, GAIA~\citep{mialon2024gaia}, BrowseComp~\citep{wei2025browsecomp}, and WideSearch~\citep{wong2025widesearch}. Closely related, Odysseys~\citep{jang2026odysseys} curates long-horizon multi-site tasks from human browsing with rubric scoring, while BrowserBench~\citep{wuying2026} evaluates extended interactions. In contrast, \bench targets verifiable cross-site workflows with structured deliverables, graded via process, artifact, and drift-tolerant key checks.

\paragraph{Synthesizing web tasks and trajectories.}
To scale agent supervision, exploration-based methods harvest trajectories and synthesize tasks retrospectively, as in NNetNav~\citep{murty2024nnetnav}, OS-Genesis~\citep{sun2024osgenesis}, and Explorer~\citep{pahuja2025explorer}, or propose tasks on pages reached by graph search, as in Go-Browse~\citep{gandhi2025gobrowse}. Other approaches leverage external knowledge, converting indirect documentation into demonstrations in Synatra~\citep{ou2024synatra} or replaying web tutorials in AgentTrek~\citep{xu2024agenttrek}, while PAE~\citep{zhou2024pae}, InSTA~\citep{trabucco2025insta}, and WebRL~\citep{qi2025webrl} couple automated task proposal with model-based evaluation for policy learning. Closer to our work, WebShaper~\citep{tao2025webshaper} formalizes multi-step retrieval via set-theoretic projections. As summarized in \cref{tab:synthcompare}, \pipeline instead models cross-site tasks as typed handoffs, using a deterministic plan to govern phrasing, verification, and trajectory curation.

\section{\pipeline: Constructing Verifiable Long-Horizon Tasks}
\label{sec:webrelay}

A verifiable task requires more than a plausible instruction: every scored value must require reading a live page, and each requirement must be checkable from recorded execution without knowing the answer, as shown in \cref{fig:overview}.

\subsection{Task Contract and Design Principles}
\label{sec:setting}

Each task consists of a public specification for the agent and private data for evaluation. The agent sees only the goal, start URL, host allow-list, and step budget, whereas evaluation grades the recorded trajectory and artifacts against a private rubric derived from the plan. Structurally, each task forms a chain of \emph{stages} across sites: initial stages gather entity values from source pages, and later stages process them or render the final deliverable. Each cross-site transfer of values is a \emph{handoff}, and task \emph{breadth} is the number of target entities.

Five principles govern every task. \textbf{D1 Read necessity:} every scored value requires reading a live page, so we exclude commonly memorized facts, rapidly changing values such as download counters, and direct API endpoints. \textbf{D2 Values carried by the artifact:} the deliverable must encode the retrieved values inside a concrete artifact such as a chart or table; free-text replies are not accepted. \textbf{D3 Answer-agnostic requirements:} each requirement specifies where a value is read and how it is used without revealing the value itself. \textbf{D4 Difficulty set by the plan:} task difficulty is governed by entity breadth and cross-site handoffs rather than step count. \textbf{D5 Agent--judge information symmetry:} the goal names every entity, source site, and deliverable that the judge checks.

\subsection{Plan First}
\label{sec:plan}

Natural language phrasing cannot create a dependency between sites, so \pipeline locks every structural component before calling any language model.

\paragraph{Typed information-flow graph.}
We build a typed information-flow graph whose nodes are 517 site cards covering sources, long documents, transforms, marketplaces, and authoring tools. Each site card specifies which of 68 value types, such as geographic coordinates or numeric records, the site displays and accepts. A directed edge $(s,v,t)$ indicates that a value of type $v$ read at site $s$ can feed into site $t$ when $t$ expects $v$ as a \emph{semantic} input, accepts $v$ as a \emph{queryable} search term, or acts as a \emph{wildcard} sink like an SQL sandbox. Value types violating D1, such as airport codes and download counters, are pruned from the graph.

\paragraph{Deterministic workflow planning.}
From a seed, a deterministic planner selects a workflow skeleton and instantiates a compatible route along the typed edges of the flow graph, terminating at an authoring tool that determines the target deliverable. Eight skeletons govern route topology, led by an extraction-into-sink pattern with a 35\% share that feeds entity-page readings directly into a wildcard tool, alongside multi-stage chains incorporating intermediate transforms. All eight skeletons are detailed in Appendix~\ref{app:skeletons}. Entity counts are sampled across short, medium, and long tiers of 1--2, 3--6, and 7--20 entities at 30\%, 30\%, and 40\% shares. Finally, the planner derives the host allow-list from the sites on the route and scales the collection step budget with entity and stage counts, locking every structural constraint before phrasing.

\subsection{Phrase Last}
\label{sec:phrase}

\paragraph{Writer.}
Given a locked plan and prior entity names used on the source site, the writer model claude-opus-4.8 selects concrete entities matching the planned entity kind, such as places with coordinates on dedicated reference pages. It then composes a goal listing them and declares the ordered stage chain specifying what each stage reads or produces. The writer determines only entity choices and wording and cannot alter the underlying plan, as in back-instruct~\citep{shen2024taskbench}.

\paragraph{Three checks.}
Each candidate task undergoes three automated validation stages. First, \emph{constraint and entity validation} checks that the instruction matches the plan's entity count, start URL, and deliverable specification, and consults an entity ledger to prevent excessive reuse on the same site. Second, rule-based \emph{dependency validation} verifies that downstream stages consume earlier outputs and map strictly to sites along the planned route. Third, \emph{task intent validation} uses a majority panel of claude-opus-4.8, gpt-5.6-sol, and gpt-5.5 to confirm that the goal withholds target answers and avoids prescribing solution steps. Failed goals return to the writer once with the failed criteria for rewording under the fixed plan before rejection. Across 6,950 task plans, 3,549 tasks pass all checks, with most rejections occurring at the constraint and entity validation stage.

\paragraph{Plan-derived rubric.}
From the validated plan and stage chain, \pipeline deterministically computes an evaluation rubric without additional model calls. The rubric spans five requirement families: \emph{provenance}, verifying that delivered values originate from the named source site; \emph{breadth}, requiring each entity to be read on its own page; \emph{no shortcut}, prohibiting reliance on search snippets; \emph{deliverable}, confirming that the target artifact exists and carries entity-labeled values; and \emph{intermediate state}, checking that retrieved values appear in downstream tool inputs. Because each criterion specifies only where evidence must appear rather than fixed values, the rubric remains valid when source pages change. End-to-end walkthroughs of two tasks are provided in Appendix~\ref{app:cases}.

\section{\bench}
\label{sec:bench}

\bench evaluates browser agents across diverse sites and deliverables, maintaining answer keys under live-site drift and grading strictly from recorded observations.

\subsection{Curation and Composition}
\label{sec:curation}

From gpt-6-astra synthesis rollouts used as a difficulty prior, we exclude single-host or blocked domains and runs under 15 steps. A greedy selector then picks candidates that balance source domains, tool sites, categories, and breadths. Finally, a human audit verifies source reachability, repairs defective requirements or keys, and replaces invalid tasks.

As shown in \cref{fig:diversity-sources} and \cref{tab:deliverables}, the 100 tasks start on 100 distinct hosts in 24 categories and produce six machine-readable formats across nine tool sites. Tasks span two to four stages, three to seven requirements, and four breadth bands of 3--4, 5--9, 10--14, and 15--20 entities. Among the benchmarks in \cref{tab:benchcompare-full}, \bench is the only one that combines cross-site tasks, answer keys, and live values, and its generator also produces our training data.

\subsection{Answer Keys and Live Updates}
\label{sec:keys}

Answer keys cover 841 fields sourced from target pages, comprising 723 fixed fields, 115 volatile fields such as live prices, and 3 derived rankings. A judge drafts extraction recipes that are executed programmatically and cross-checked against an independent page read, with maintainers resolving conflicts. Where extraction fails, values come from page captures agreed upon by at least two systems, and keys carry canary version tags.

An automated refresh pass keeps keys current by re-running live extraction for fixed fields before adding alternative values verified on source pages across at least two rollouts. Running live re-extraction first prevents older trajectories from restoring outdated values, and each pass outputs a new key version for review.

\subsection{Grading from the Record}
\label{sec:grading}

Grading relies solely on trajectories and artifacts recorded by \harness in \cref{sec:harness-env}, verifying source reads, value correspondence, and final artifacts as in \cref{fig:verification}. The \emph{artifact layer} checks that each deliverable exists, is complete, and matches its format. The \emph{process layer} invokes a VLM judge in two passes: one scores rubric items across the trajectory and rendered deliverables, and one verifies that every entity was read on its own page. In the \emph{answer layer}, the judge transcribes reported values for deterministic comparison against fixed keys, marking unreported fields wrong. For volatile or unmatched values, a judge blinded to the deliverable quotes the supporting observation; code accepts the value only if the tool output from the named host contains the quote, refers to the entity, includes the value, and was not written by the agent. We also manually check sampled trajectories against the judge~\citep{lu2025agentrewardbench}, with details in Appendix~\ref{sec:app-human}.

Given binary verdicts $\hat y_k\in\{0,1\}$ on a task's requirements $\mathcal{R}$, with $\mathcal{B}\subseteq\mathcal{R}$ holding its breadth requirement, \emph{substance} is the fraction met outside $\mathcal{B}$, $\sum_{k\in\mathcal{R}\setminus\mathcal{B}}\hat y_k/|\mathcal{R}\setminus\mathcal{B}|$. \emph{Answer match} is the fraction of correct key fields, and \emph{delivery} is the product of substance and answer match. \emph{Strict success}, our primary metric, requires artifact validity, substance of 1, and all key fields matched.

\section{Experiments}
\label{sec:experiments}

We evaluate task difficulty, the effect of process verification, and whether training on \pipeline trajectories improves browser agents beyond the training sites.

\subsection{\harness and Experimental Setup}
\label{sec:harness}
\label{sec:harness-env}
\label{sec:training}

\paragraph{Unified browser environment.}
To ensure execution parity across data collection, training, and evaluation, \harness executes every task in a dedicated Chrome instance equipped with 36 tools covering navigation, reading, interaction, in-page scripts, and file access. Agents observe indexed page content alongside on-demand screenshots, while the harness enforces allowed hosts and triggers model-written history compaction~\citep{wu2025resum} as context limits approach; network stalls are retried once, whereas agent failures are scored.

\paragraph{Anti-shortcut trajectory curation.}
We collect one claude-opus-4.8 rollout for each of 3,468 synthesized tasks, from which a majority panel of gpt-5.5, claude-opus-4.8, and gpt-5.6-sol accepts 1,005 trajectories satisfying all rubric items. Because in-page scripts can retrieve content without browsing, deterministic grounding gates audit tool-call logs and filter out 223 trajectories that read source pages by script without navigating to them. Retaining completed runs outside all evaluation sets yields 733 clean trajectories. To preserve train--inference consistency across long episodes, we split these trajectories at compaction boundaries into 1,201 segments with repeated turns masked from loss, add 468 summary-writing samples, and fine-tune Qwen3.5-9B and Qwen3.5-27B on the resulting 1,669 rows with frozen vision encoders and aligners. We release the training settings (Appendix~\ref{app:training}), model weights, and \bench.

\paragraph{Evaluation protocol.}
Seven frontier models at maximum reasoning effort and four student variants run once per \bench task with a 150-step budget. The layered judge of \cref{sec:grading} uses gpt-5.5; frontier rollouts are judged once, whereas student scores average three judgings. For transfer in \harness, students run with unrestricted hosts across 742 external tasks: 250 from Online-Mind2Web~\citep{xue2025illusion}, 300 read-only tasks from WebBench~\citep{webbench2025}, and 192 from Odysseys~\citep{jang2026odysseys}, each under its original protocol. We also compare \harness with Hermes~\citep{hermesagent2025}, Browser Use~\citep{browseruse2024}, and OpenClaw~\citep{openclaw2026} on five shared frontier models.

\subsection{Main Results and Layered Grading}
\label{sec:exp-main}
\label{sec:exp-frontier}
\label{sec:exp-train}

\paragraph{Task difficulty.}
Frontier strict success spans 45.0\% to 70.0\% in \cref{tab:main}, led by gpt-6-astra, while mean performance drops from 69.4\% to 40.7\% as breadth grows from 3--4 to 15--20 entities. Partitioning \bench by frontier solve count yields 31 hard, 34 medium, and 35 easy tasks solved by at most two, three to five, and six or seven models. Hard tasks occur across every breadth band, showing that entity count alone does not govern difficulty.

\paragraph{Fine-tuning gains.}
Supervised fine-tuning lifts strict success on \bench from 10.3\% to 35.0\% for Qwen3.5-9B and from 14.7\% to 57.3\% for Qwen3.5-27B in \cref{tab:main} and \cref{tab:training}, with paired sign tests significant at $p<10^{-4}$ for both. Delivery and answer match rise sharply as well, reaching 72.7\% and 81.7\% for the 27B student, whose strict success is comparable to six of the seven frontier models and below only gpt-6-astra in paired tests; it improves across every breadth band and difficulty tier, up to 25.8\% on hard tasks. Conversely, the 9B student advances mainly on easy tasks and drops 3.7 points on 10--14 entities, confirming that high-breadth workflows remain challenging at smaller scale.

\paragraph{Verification layers.}
In \cref{tab:layers}, removing answer checking raises frontier mean success by 7.7 points, whereas omitting process verification inflates it by 23.6 points and shrinks model spread from 25 to 21 points. Per-model breakdowns in Appendix~\ref{sec:app-attribution} show that process-free grading also reorders models, lifting deepseek-v4.1-flash from fifth to second; for every frontier model, 33--50\% of failures report correct values without completing the full workflow.

\subsection{Generalization and Efficiency}
\label{sec:exp-analysis}
\label{sec:exp-ablation}

\paragraph{Transfer.}
Fine-tuning improves both students on every external benchmark in \cref{tab:training}. Pooled across the 742 external tasks, paired gains are significant at $p=7.7\times10^{-5}$ for 9B and $p=0.022$ for 27B, with individual significance on WebBench and Odysseys for 9B. Within \bench, \cref{tab:ablation}b shows that the 27B model gains 38.0 points on unseen source sites and 53.1 points on seen sites with novel entities, and the 9B model 20.4 and 27.1 points; on the 90 tasks that share no entity with any training task on their source site, both gains are significant ($p=1.0\times10^{-4}$ for 9B and $p<10^{-11}$ for 27B).

\paragraph{Summary supervision.}
In \cref{tab:ablation}a, omitting the 468 summary-writing samples changes mean 9B success by only 1.7 points, but widens the three-rollout range from 1.0 to 12.0 points and raises pollution, summaries containing fabricated turns, from 2.7--4.0\% to 15--22\%. Summary supervision therefore stabilizes long-horizon execution across context compactions.

\paragraph{Interaction efficiency.}
\Cref{fig:pareto} compares strict success against interaction cost, measured as mean assistant turns per solved task. Fine-tuning reduces this cost from 532 to 200 turns for 9B and from 340 to 89 turns for 27B, bringing the 27B student squarely into the 61--115 turn frontier range.

\paragraph{Harness comparison.}
\Cref{tab:harness} evaluates four agent harnesses across five shared frontier models. Mean success varies by nearly 20 points across harnesses, from 39.0\% to 58.8\%, so the execution substrate matters for measured performance. \harness achieves the highest mean success at 58.8\% and delivery at 78.9\%, leading delivery on four of five models and strict success on gpt-6-astra and claude-opus-5.5.

\section{Limitations and Conclusion}
\label{sec:conclusion}

\paragraph{Limitations.}
\bench focuses on structured-artifact workflows rather than free-form prose, and therefore lacks task types involving subagent invocation or unconstrained exploration. It also requires periodic key refreshes as live sites evolve. Student training uses single-teacher supervision, leaving the empirical effects of mixing multiple teacher models unexplored.

\paragraph{Conclusion.}
Long-horizon web tasks become verifiable when structure precedes phrasing. Grading \pipeline-planned tasks from the record in \bench shows that answer-only grading would overstate frontier success by 18--33 points, and grounding-gated training in \harness lifts Qwen3.5-27B from 14.7\% to 57.3\% strict success. Future work will extend these rubric and grounding signals to reinforcement learning~\citep{gunjal2025rubrics}.

{
    \small
    \bibliographystyle{ieeenat_fullname}
    \bibliography{main}
}

\clearpage
\makeappendixtitle
\clubpenalties 2 10000 0
\widowpenalties 2 10000 0
\displaywidowpenalties 2 10000 0
\setcounter{section}{0}
\setcounter{table}{0}
\setcounter{figure}{0}
\renewcommand{\thesection}{\Alph{section}}
\renewcommand{\thetable}{S\arabic{table}}
\renewcommand{\thefigure}{S\arabic{figure}}
\def\theHsection{supp.\Alph{section}}
\def\theHtable{supp.\arabic{table}}
\def\theHfigure{supp.\arabic{figure}}

\section{Extended Related Work}
\label{app:related}
For each line of work, we summarize what it measures or produces and how \pipeline and \bench differ. All cited figures are taken directly from the respective papers. \Cref{tab:app-synth} compares existing trajectory-synthesis methods with \pipeline, and \cref{app:recent-agents} covers recent browser and GUI agents.

\paragraph{Sandboxed environments.}
MiniWoB++ \citep{liu2018miniwob} collects small synthetic web-interface tasks with programmatic rewards to study exploration in reinforcement learning. WebShop \citep{yao2022webshop} simulates an e-commerce site containing 1.18 million real products and 12,087 crowdsourced instructions. WebArena \citep{zhou2024webarena} hosts self-contained websites across four domains (e-commerce, forums, collaborative software development, and content management) and checks final-state functional correctness; its best GPT-4 agent achieves 14.41\% success compared to 78.24\% for humans. VisualWebArena \citep{koh2024visualwebarena} adds visually grounded tasks on similar self-hosted sites, while WorkArena \citep{drouin2024workarena} defines 33 knowledge-work tasks on ServiceNow via BrowserGym. Controlled environments make state resettable and verification programmatic, which the live web cannot provide, at the cost of a small, fixed set of static sites whose tasks rarely transfer values across hosts. \bench instead accommodates live-site drift by replacing state checks with page-derived answer keys and an explicit refresh policy (\cref{app:answerkeys}).

\paragraph{Live-web benchmarks with short horizons or answers.}
Mind2Web \citep{deng2023mind2web} pairs over 2,000 open-ended tasks across 137 websites and 31 domains with crowdsourced action sequences. Online-Mind2Web \citep{xue2025illusion} evaluates 300 tasks on 136 live websites and introduces WebJudge, an LLM judge achieving roughly 85\% human agreement, showing that earlier automated evaluations overstated agent competence. WebVoyager \citep{he2024webvoyager} compiles 643 tasks across 15 websites using semi-automatic self-instruct generation and GPT-4V screenshot judging (85.3\% human agreement). WebCanvas \citep{pan2024webcanvas} evaluates agents online on Mind2Web-Live, a refreshed subset of 542 Mind2Web tasks annotated with 2,439 intermediate key nodes so that benign layout changes do not penalize agents; its top agent completes 23.1\% of tasks. WebBench \citep{webbench2025} comprises roughly 5,750 tasks across over 500 websites (with 2,454 tasks on 452 sites released); annotators filter LLM-proposed tasks for feasibility across read and write operations (creating, updating, deleting data, and downloading files), with each task confined to one site and trajectories graded by humans. We evaluate on 300 of its read-only tasks, one per site. AssistantBench \citep{yoran2024assistantbench} offers 214 realistic, time-consuming tasks with automatically checkable answers, on which SeeAct scored near zero. GAIA \citep{mialon2024gaia} poses 466 questions requiring reasoning, browsing, and tool use graded by exact match. BrowseComp \citep{wei2025browsecomp} contains 1,266 questions requiring persistent search for hard-to-find short answers, and WideSearch \citep{wong2025widesearch} presents 200 bilingual questions requiring multi-fact table compilation, where the strongest system solved 5\%. Answer-only grading verifies what was reported without checking provenance: a value recalled from pre-training, copied from a search snippet, or computed by the agent scores identically to one read on the target page. \bench evaluates reported values against keys and separately checks whether each value was read on the entity's dedicated page during the episode (\cref{app:answerkeys}).

\paragraph{Long-horizon live-web benchmarks.}
Mind2Web~2 \citep{gou2025mind2web2} provides 130 long-horizon agentic-search tasks constructed with over 1,000 human hours and graded by task-specific judge agents using tree-structured rubrics covering answer correctness and source attribution. Odysseys \citep{jang2026odysseys} contains 200 tasks: an LLM generated or expanded 170 from 2,380 crowdsourced browsing journeys (248 workers) alongside 30 author-written tasks, followed by LLM prompt rewriting. Each task averages 6.1 LLM-generated, author-verified rubric items evaluated individually by an LLM, with the strongest reported model satisfying all items on 44.5\% of tasks. BrowserBench \citep{wuying2026} offers 350 curated bilingual tasks across 254 websites averaging 37.9 steps, paired with structured success criteria (using an LLM judge per its benchmark table) and Pass@1 scoring, with difficulty tiered by how many of three reference agents solve each task. \bench shares the per-requirement grading of Mind2Web~2 and Odysseys, but derives requirements deterministically from the planned stage chain rather than authoring or verifying them per task. Consequently, a defective requirement can be repaired and re-judged without re-collecting rollouts. Unlike collected benchmarks, its tasks are synthesized, and each transfers upstream values across sites into a final deliverable. The same generator also produces our training tasks, none of which overlap with \bench.

\paragraph{Synthesized trajectories for web and GUI agents.}
\emph{Exploration and relabeling.} NNetNav \citep{murty2024nnetnav} retroactively labels exploration episodes and prunes prefixes that do not form meaningful sub-tasks; fine-tuning Llama-3.1-8B on 10k demonstrations reaches 16\% on WebArena and 35\% on WebVoyager. Explorer \citep{pahuja2025explorer} scales exploration and intent refinement to over 94K multimodal trajectories across 49K URLs at roughly \$0.28 each. OS-Genesis \citep{sun2024osgenesis} interacts first, derives tasks retrospectively, and samples trajectories proportionally to a reward model's score rather than discarding incomplete episodes.
\emph{Tutorial conversion.} AgentTrek \citep{xu2024agenttrek} converts harvested tutorials into task specifications, replays them with a VLM agent, and verifies outcomes via a GPT-4o evaluator reading the task, actions, and reasoning (\$0.55 per trajectory). Synatra \citep{ou2024synatra} translates indirect knowledge such as tutorials into 100k direct demonstrations at \$0.031 each.
\emph{Task proposal.} PAE \citep{zhou2024pae} proposes tasks from website context using a VLM evaluator as the reinforcement learning reward. InSTA \citep{trabucco2025insta} prompts an LLM to annotate 150k sites with tasks and filters trajectories using an LLM judge (82.6\% accuracy). Go-Browse \citep{gandhi2025gobrowse} models exploration as graph search over site pages, proposing tasks at discovered pages and filtering with a VLM judge to collect 10K WebArena trajectories. WebRL \citep{qi2025webrl} constructs a self-evolving curriculum from policy failures and trains open models with reinforcement learning against an outcome-supervised reward model, raising Llama-3.1-8B from 4.8\% to 42.4\% on WebArena-Lite.
\emph{Structure-first instructions.} TaskBench \citep{shen2024taskbench} builds a tool-dependency graph, samples sub-graphs, and generates user requests via back-instruct, followed by LLM, rule-based, and human filtering.
\emph{Information-seeking question synthesis.} WebShaper \citep{tao2025webshaper} formalizes search questions as set-theoretic knowledge projections expanded by an agent, contrasting with data-first pipelines such as TaskCraft \citep{shi2025taskcraft} (36,000 depth- and width-extended atomic tasks), WebSailor \citep{li2025websailor} (structured sampling and obfuscation), and WebDancer \citep{wu2025webdancer} (browsing-data construction with SFT and RL).
\emph{Catalogs and curricula.} UI-Venus-2 \citep{venus2026} derives instructions from a capability catalog, and Wuying-Browser-Agent \citep{wuying2026} trains on a structured curriculum (\cref{app:recent-agents}).

Two properties distinguish \pipeline from these methods. First, evaluation criteria are fixed at construction. Before phrasing or execution, the plan locks which values must be read, which deliverable must encode them, and which process requirements hold; the rubric panel and grounding gates then verify each rollout against these requirements and recorded tool calls. In exploration- and proposal-based approaches, a model judges trajectories post hoc without fixed requirements, allowing recited or computed values to pass. Second, planning invokes no language model, enabling corpus-wide auditing prior to spending browsing budget. TaskBench and WebShaper are closest in fixing task structure before phrasing. However, TaskBench samples offline tool graphs and checks predicted tool calls, while WebShaper targets short search answers. \pipeline instead plans routes across live sites: it prunes values obtainable without reading a page, terminates every route in a mechanically readable deliverable, and compiles process requirements directly from the plan. \Cref{app:phrase-first} compares \pipeline tasks against phrase-first outputs from the same writer.

\begin{table*}[t]
\centering
\footnotesize
\caption{Comparison of trajectory-synthesis approaches and \pipeline.}
\label{tab:app-synth}
\begin{tabularx}{\linewidth}{@{}>{\raggedright\arraybackslash}p{2.9cm} X X >{\raggedright\arraybackslash}p{2.3cm}@{}}
\toprule
Family & Where tasks come from & How trajectories are accepted & What a task ends in \\
\midrule
Exploration and relabeling \citep{murty2024nnetnav,pahuja2025explorer,sun2024osgenesis} & Exploration comes first; the task is written or refined from what was done & Model-based labeling, a VLM verifier, or reward-weighted sampling & Interactions on a site \\
Tutorial conversion \citep{xu2024agenttrek,ou2024synatra} & Human-written tutorials turned into task specifications that an agent replays \citep{xu2024agenttrek}, or into demonstrations by an LLM \citep{ou2024synatra} & A GPT-4o evaluator checks the replay from its actions and reasoning \citep{xu2024agenttrek} & Interactions on a site \\
Task proposal \citep{zhou2024pae,trabucco2025insta,gandhi2025gobrowse,qi2025webrl} & An LLM proposes tasks for each website, for each page reached by graph-search exploration \citep{gandhi2025gobrowse}, or from the policy's failed attempts \citep{qi2025webrl} & A VLM or LLM success judge, or an outcome reward model \citep{qi2025webrl} & Interactions on a site \\
Structure-first instructions \citep{shen2024taskbench} & A sub-graph sampled from a graph of tools and their dependencies, which an LLM then phrases as a request & LLM and rule-based critics, then human verification & A tool-invocation graph \\
Information-seeking questions \citep{tao2025webshaper,shi2025taskcraft,li2025websailor,wu2025webdancer} & Questions generated from collected web data; WebShaper formalizes the question structure first & Agreement with the constructed answer & A short answer \\
Capability catalog \citep{venus2026} & A deep-research catalog of application functions & Trace-level and sample-level evaluators & Interactions in an application \\
\midrule
\pipeline (ours) & A deterministic plan over a typed graph of live sites; a model only verbalizes it & A rubric panel over chain-derived requirements, plus deterministic gates & A deliverable that carries the values read \\
\bottomrule
\end{tabularx}
\end{table*}

\paragraph{Judging agents.}
Strong LLM judges such as GPT-4 match human chat preferences over 80\% of the time (comparable to human inter-annotator agreement) but exhibit position, verbosity, and self-enhancement biases \citep{zheng2023judging}. For web agents, WebJudge \citep{xue2025illusion} and WebVoyager's screenshot judge \citep{he2024webvoyager} report around 85\% human agreement on binary success. Agent-as-a-Judge \citep{zhuge2024agentasjudge} equips judges with agentic tools to check intermediate requirements, matching human reliability across 55 development tasks (365 hierarchical requirements); Mind2Web~2 extends this to search via rubric trees \citep{gou2025mind2web2}. PaperBench \citep{starace2025paperbench} decomposes the replication of 20 papers into 8,316 leaf tasks with author-coauthored rubrics and an LLM judge validated on a dedicated benchmark. Rubrics as Rewards \citep{gunjal2025rubrics} converts instance-specific rubrics into on-policy RL rewards. AgentRewardBench \citep{lu2025agentrewardbench} collects expert reviews of 1,302 web trajectories across five benchmarks and four agents, finding that no single LLM judge among 12 leads across all benchmarks and that rule-based checks under-report success. \bench adopts per-requirement grading while treating the judge as a noisy instrument. Specifically, the answer layer never accepts a value on the judge's word alone: each value is compared against its key or, if volatile or mismatched, accepted only via an exact quote verified in code against the tool output of the cited step (\cref{app:answerkeys}). \Cref{app:judges} measures re-judging agreement, rollout-batch variance, cross-judge agreement, and human audit accuracy.

\paragraph{Learning from agent trajectories.}
Reflexion \citep{shinn2023reflexion} stores verbal feedback reflections in episodic memory to improve subsequent trials without weight updates. RMSWeb \citep{rmsweb2026} uses reflection-conditioned retries to increase collection yield, cutting action counts on solved tasks by up to 19.7\%, alongside failure-mode mining and Salvage-DS (an offline group-relative RL method). By contrast, our teacher rollouts use no reflection-conditioned retries (\cref{sec:app-superseded}). For long episodes, Qwen-CUA (\cref{app:recent-agents}) folds older screenshots into placeholders, and ReSum \citep{wu2025resum} invokes a separate summarization tool near context limits before adapting the agent with RL. In \harness, the acting model writes its own compaction summaries. Each continuation row begins from the post-compaction context, and students are explicitly trained to generate these summaries (\cref{app:harness,app:training}).

\subsection{Recent Browser and GUI Agents}
\label{app:recent-agents}
UI-Venus-2 \citep{venus2026} builds a capability catalog via deep research, generates function-grounded instructions, and filters trajectories using trace- and sample-level evaluators with visual keypoints and multi-model voting. Wuying-Browser-Agent \citep{wuying2026} trains on recovery trajectories and complex UI interactions using a specialized curriculum and introduces BrowserBench. Qwen-CUA \citep{qwencua2026} folds older screenshots into placeholders and slices trajectories for RL under matching context folding. Qwen-UI-Agent \citep{qwenuiagent2026} interleaves GUI operations with command-line execution across mobile, desktop, web, and search environments, using online RL to support trajectories exceeding 100 turns. In contrast, our students are trained solely via supervised fine-tuning on single-teacher rollouts that passed every rubric requirement and grounding gate (\cref{app:funnel}).

\section{Site Catalog}
\label{app:catalog}

The catalog is stored in a single YAML file, \texttt{site-roles.yaml}, organizing 517 site cards by role alongside the probe protocol, an exclusion list, and a list of conditionally admitted hosts. A rebuild script regenerates the catalog from stored probe evidence and a curation file. Probe-generated cards (385 cards) inherit their role's default vocabulary (\cref{tab:app-roles}) and carry the \texttt{declared\_by} marker, whereas hand-written cards (132 cards) pass through rebuilds unchanged. The task corpus in \cref{app:funnel} is planned against this catalog, with every site on a task route corresponding to a catalog card. Development checks used an earlier 285-card catalog (\cref{app:gates}).

\paragraph{Card schema.}
Each card is a YAML mapping. \Cref{prm:site-card} shows an example card for the geojson.io map editor (role \texttt{authoring\_tool}), with comments omitted and lists formatted inline; \cref{tab:app-card-fields} defines every field.

\begin{promptblock}[prm:site-card]{Example site card}
- id: geojson-io
  url_template: https://geojson.io/
  category: Reference Materials > Maps
  verified_headed: http 200, canvas present, 324 chars
  robots: no_robots_txt
  artifact: geojson_export
  verify: read the GeoJSON panel; assert feature count and coordinates.
  consumes: [coordinates]
  confirmed: anonymous_flow_exists_not_submitted
  note: The editor loads anonymously and the GeoJSON panel is live, but a
    full place-then-export pass was not exercised. Run one by hand first.
  queryable_with: [quantity, text, place]
  terminal: true
\end{promptblock}

The \texttt{verified\_headed} record logs the HTTP status, awaited element, and rendered character count (324 characters here, representing the editor's page shell prior to application mounting). Because the editor failed to render under a virtual display without software rendering enabled, authoring tools are admitted only after verifying that the application mounts properly. Since the source card \texttt{atlas-obscura} emits \texttt{coordinates}, \texttt{consumes: [coordinates]} establishes a semantic handoff from Atlas Obscura to geojson.io. The \texttt{artifact} and \texttt{verify} fields specify the output format and verification method, \texttt{confirmed} notes that the anonymous editing flow loaded without a full export test, and \texttt{terminal} marks the site as a valid workflow endpoint.

\begin{table*}[htbp]
\centering
\footnotesize
\caption{Site-card schema fields and counts across all 517 catalog cards. Counts for \texttt{terminal} and \texttt{standalone} reflect cards where the flag is true; three fields present on at most two cards are omitted.}
\label{tab:app-card-fields}
\begin{tabularx}{\linewidth}{@{}>{\raggedright\arraybackslash}p{4.4cm} >{\raggedright\arraybackslash}X r@{}}
\toprule
Field & Meaning & Cards \\
\midrule
\texttt{id}, \texttt{url\_template} & Identifier; a page on the site that was opened, with placeholders where the site takes parameters & 517 \\
\texttt{category} & Subject, as \texttt{Top > Leaf} & 480 \\
\texttt{verified\_headed} & Probe record: HTTP status, awaited element, rendered characters & 482 \\
\texttt{measured\_with} & Browser used, where it was not Chrome & 23 \\
\texttt{robots} & \texttt{robots.txt} verdict for the probed path & 480 \\
\texttt{emits} & Value types readable on the site's pages & 468 \\
\texttt{consumes} & Value types the site takes through a purpose-built input; an \texttt{any\_} prefix marks a container that takes any value & 46 \\
\texttt{queryable\_with} & Value kinds its search box, URL, or form accepts & 479 \\
\texttt{terminal}; \texttt{standalone} & A task ends here; nothing in the catalog can hand the site a value & 40; 10 \\
\texttt{passes} & Independent passes a long document supports & 25 \\
\texttt{artifact}; \texttt{verify}; \texttt{confirmed} & What the site produces; how to read it back; how much of the flow was exercised & 18; 18; 11 \\
\texttt{serves\_data} & The URL returns JSON or XML rather than a page; inferred from the probe record (a rendered \texttt{<pre>} block) or the URL where not declared, and true on 100 cards & 2 \\
\texttt{declared\_by} & The vocabulary is the role default of a generated card & 385 \\
\texttt{stability}; \texttt{rate\_limit} & How long the values stay true; access limits & 46; 7 \\
\texttt{ephemeral}; \texttt{unusable} & Listings turn over, so the site supplies no entities; the card is kept only as a record, with its vocabulary removed & 5; 4 \\
\texttt{slug\_is\_not\_a\_name} & The distinctive word in the URL does not appear on the page & 6 \\
\texttt{note}; \texttt{probe\_note}; \texttt{probe\_id} & Free-text caveats; the probe that produced the record & 99; 234; 11 \\
\bottomrule
\end{tabularx}
\end{table*}

\paragraph{Roles.}
\Cref{tab:app-roles} defines the five site roles and reports their counts. Only hand-written long documents declare \texttt{passes}; the 23 documents declaring two or more passes serve as sources for \texttt{census-into-ledger} (\cref{app:skeletons}). Ten authoring tools accept arbitrary values (\texttt{any\_numeric} or \texttt{any\_string}) as wildcard sinks in the handoff graph; seven of these, together with two coordinate-consuming map editors, constitute the tool sites for the deliverable forms in \cref{app:skeletons}.

\begin{table*}[htbp]
\centering
\footnotesize
\caption{The five catalog roles, with definitions abridged from catalog descriptions. Default vocabulary lists the values assigned to probe-generated cards (\texttt{queryable\_with} $\rightarrow$ \texttt{emits}); hand-written cards specify their own vocabularies.}
\label{tab:app-roles}
\begin{tabularx}{\linewidth}{@{}l >{\raggedright\arraybackslash}X r >{\raggedright\arraybackslash}p{4.2cm}@{}}
\toprule
Role & Definition & Cards & Default vocabulary \\
\midrule
Source & Produces an identifier or a value that a later step consumes; values must stay true for weeks (a historical exchange rate or a census figure, not a stock price or a ``3 hours ago'' count). & 310 & name, identifier, place, date $\rightarrow$ name, quantity, identifier \\
Transform & Takes an upstream value and returns a derived one deterministically, so a judge can check the hop without a mirror. & 96 & identifier, name, place, quantity $\rightarrow$ quantity, name, identifier, date \\
Authoring tool & Accepts upstream values and produces something checkable. & 40 & quantity, text, place $\rightarrow$ nothing (terminal) \\
Long document & One page or one work large enough that several dependent passes over it are a long-horizon task on their own. & 59 & name, text, identifier $\rightarrow$ quantity, name, text \\
Marketplace & Consumer listings whose specifications sit below the fold; one product can have two listing identifiers, so a deliverable carries quantities rather than identity. & 12 & name, identifier $\rightarrow$ model, quantity, grade \\
\midrule
Total & & 517 & \\
\bottomrule
\end{tabularx}
\end{table*}

\paragraph{Handoff graph.}
Cards span 68 emitted value types, 29 consumed types, and 6 queryable kinds. Enumerated using the planner's graph functions, the 517-card graph contains 168 semantic edges, 159,793 queryable edges, and 14,640 wildcard edges. Semantic edges are sparse because only 40 cards declare typed \texttt{consumes} entries for specialized inputs; coordinates account for the most semantic edges (72), followed by package names (30) and place names (20). Queryable edges are dense because search interfaces accept any value matching their queryable kind.

\paragraph{Probe protocol.}
Two probe scripts are recorded, both driving Playwright at a $1440\times900$ viewport with the \texttt{en-US} locale. The catalog's protocol block reflects the first script, which launches headed Chrome (\texttt{channel="chrome"}), waits up to 9\,s for network idle after \texttt{domcontentloaded}, and pauses an additional 9\,s. If no awaited element appears, fewer than 500 characters render, and no challenge marker is detected, it waits 20\,s more before re-reading. Probes are spaced by 12\,s plus up to 40\% random jitter. A candidate is rejected upon HTTP 403, a challenge marker, or an empty page after the second read. The category sweeps that produced all \texttt{declared\_by} cards preserve the jittered 12\,s host spacing but differ in three ways. First, each candidate specifies a required page proof (a CSS selector, a text string, or both). Second, each page is read once after a 9\,s default settle time (5--14\,s where specified). Third, failed candidates are re-probed in subsequent passes, with curation consolidating repeat probes per site into a single record. Verdicts are assigned as \texttt{http\_}\emph{code} for status codes $\ge 400$; \texttt{challenged} if any of 14 challenge markers (e.g., ``just a moment'' or \texttt{cdn-cgi/challenge}) appears without the proof; \texttt{usable} when the proof is present (\texttt{usable\_flagged} if a challenge marker also appears); \texttt{empty} below 400 rendered characters; \texttt{selector\_missed} otherwise; and \texttt{error} on navigation failure. Each probed path also receives a \texttt{robots.txt} verdict. The sweep uses Chrome when available and Playwright's bundled Chromium otherwise, logging the binary used: all 679 probes in the sweep used bundled Chromium, 23 cards record headed bundled Chromium, and 35 hand-written cards lack probe records.

\paragraph{Admission and exclusions.}
A probed candidate becomes a card only if its verdict starts with \texttt{usable}, its \texttt{robots.txt} verdict is \texttt{allowed}, \texttt{no\_robots\_txt}, or \texttt{allowed\_no\_star\_group} (no wildcard user-agent rule), and curation neither drops it nor merges it into another probe of the same site. Curation discards candidates that pass mechanical checks yet fail to serve the expected content, such as HTTP 200 error pages, mismatched site data, or navigation chrome without content. \Cref{tab:app-exclusions} breaks down excluded candidates by reason, and \cref{tab:app-excluded-hosts} lists 11 manually excluded hosts. Six hosts are admitted conditionally: \texttt{sec.gov} requires a User-Agent containing a contact address; \texttt{pypi.org}, \texttt{arxiv.org}, and \texttt{excalidraw.com} are restricted to paths permitted by \texttt{robots.txt}; and \texttt{csrc.nist.gov} and \texttt{datatracker.ietf.org} sit behind Cloudflare but are reachable without challenges during probing (challenges are never bypassed). Five marketplaces with rapidly turning-over listings (\texttt{eventbrite-search}, \texttt{indeed-search}, \texttt{theknot-venue}, \texttt{usajobs-search}, and \texttt{weworkremotely}) remain as cards but supply no entities, as a development batch shows only 5 usable rollouts out of 180 (2.8\%) compared to 236 of 2,367 (10.0\%) across other sites. Finally, \texttt{slug\_is\_not\_a\_name} flags six sites whose URL slugs differ from on-page entity names (e.g., BART's \texttt{embr} for Embarcadero), instructing the writer to read entity names directly from the page rather than inferring them from URLs.

\begin{table*}[htbp]
\centering
\footnotesize
\caption{Probed candidates excluded from the catalog by rejection reason, based on the latest verdict across all 610 probed candidates. Among remaining candidates, 385 become probe-generated cards, while the rest are merged into existing site probes or correspond to hand-written cards.}
\label{tab:app-exclusions}
\begin{tabularx}{\linewidth}{@{}>{\raggedright\arraybackslash}p{4.0cm} r >{\raggedright\arraybackslash}X@{}}
\toprule
Reason & Candidates & Examples \\
\midrule
HTTP status 400 or above & 54 & \texttt{etsy-search}, \texttt{seatguru-seatmap} (403); \texttt{chewy-search} (429); \texttt{worldtimebuddy} (500) \\
Challenge page & 6 & \texttt{marriott-hotel}, \texttt{target-search}, \texttt{rei-search} \\
Empty page (under 400 characters) & 4 & \texttt{photopea-editor}, \texttt{mta-subway-map} \\
Awaited element absent & 8 & \texttt{hilton-hotel}, \texttt{aliexpress-search}, \texttt{census-api} \\
Navigation error & 5 & \texttt{nrel-solar}, Geekdo XML API \\
\texttt{robots.txt} disallows the path & 33 & ClinicalTrials.gov API, \texttt{pubmed-esummary}, \texttt{imdb-title}, \texttt{walmart-search} \\
Dropped on review & 25 & \texttt{restcountries} (deprecation notice under HTTP 200), \texttt{kayak-flights} (marketing copy only), \texttt{greatcirclemap} (WebGL canvas only) \\
Repeat probe of an excluded site & 3 & \texttt{usda-plants-value}, \texttt{wayback-retry} \\
\midrule
Total & 138 & \\
\bottomrule
\end{tabularx}
\end{table*}

\begin{table*}[htbp]
\centering
\footnotesize
\caption{Manually excluded hosts in the catalog, along with recorded exclusion reasons and replacements.}
\label{tab:app-excluded-hosts}
\begin{tabularx}{\linewidth}{@{}>{\raggedright\arraybackslash}p{3.6cm} >{\raggedright\arraybackslash}X >{\raggedright\arraybackslash}p{4.6cm}@{}}
\toprule
Entry & Reason & Replacement \\
\midrule
\texttt{etsy-search} & HTTP 403 in headed Chrome, confirmed on a second probe & -- \\
\texttt{w3.org/TR} & Cloudflare challenge on a plain request (403, ``Just a moment'') & \texttt{html.spec.whatwg.org}, \texttt{tc39.es} \\
\texttt{catalog.data.gov} CKAN API & every \texttt{/api/3/action/*} path returns 404 & \texttt{data.gov.uk}, \texttt{data.europa.eu}, Socrata portals \\
\texttt{gutendex.com} & unreachable on repeated attempts & Project Gutenberg plain-text files \\
\texttt{dpaste.org} & announced end of service & \texttt{0x0.st}, \texttt{paste.rs}, \texttt{rentry.co} \\
\texttt{timeanddate.com} & Cloudflare challenge plus captcha & \texttt{date.nager.at}, \texttt{api.sunrise-sunset.org} \\
\texttt{overpass-api.de} & 406 for every Accept header tried; mirrors timed out & none (Nominatim, or OurAirports coordinates) \\
\texttt{worldcat.org} & HTTP 429 & DNB SRU, K10plus SRU, Open Library \\
\texttt{eur-lex.europa.eu} & HTTP 202 with an empty body & -- \\
\texttt{search.maven.org} & timeout & \texttt{repo1.maven.org} metadata files \\
\texttt{en.wikinews.org} & renders, but announces the closure of all Wikinews projects, so its pages cannot stay stable & dated snapshots on \texttt{web.archive.org}, dated articles on \texttt{theguardian.com} \\
\bottomrule
\end{tabularx}
\end{table*}

\paragraph{Category distribution.}
Categories follow a SimilarWeb-style \texttt{Top > Leaf} taxonomy (\cref{tab:app-categories}). Among the 517 cards, 480 carry a category spanning 22 top-level categories and 84 leaves. The 37 uncategorized cards comprise the 35 unprobed hand-written cards and two marketplace searches (Amazon and eBay). Science and Education is the largest top-level category, accounting for 70 of the 480 categorized cards (14.6\%).

\begin{table}[t]
\centering
\footnotesize
\setlength{\tabcolsep}{3pt}
\caption{Catalog cards by top-level category. Abbreviations: Computers Electronics and Technology; Business and Consumer Services; Heavy Industry and Engineering.}
\label{tab:app-categories}
\begin{tabular}{@{}l r l r@{}}
\toprule
Category & Cards & Category & Cards \\
\midrule
Science and Education & 70 & Business \& Consumer Serv. & 13 \\
Computers Electr.\ \& Tech. & 56 & Finance & 11 \\
Arts \& Entertainment & 53 & Health & 11 \\
Law and Government & 37 & Jobs and Career & 11 \\
Travel and Tourism & 35 & Heavy Industry and Eng. & 10 \\
Reference Materials & 33 & Community and Society & 9 \\
Food and Drink & 20 & Lifestyle & 9 \\
Home and Garden & 20 & Ecommerce \& Shopping & 8 \\
Games & 19 & News and Media & 8 \\
Hobbies and Leisure & 19 & Pets and Animals & 7 \\
Sports & 16 & Vehicles & 5 \\
\midrule
Categorized & 480 & Uncategorized & 37 \\
\bottomrule
\end{tabular}
\end{table}

\section{Skeletons, Deliverable Forms, and Excluded Values}
\label{app:skeletons}

A skeleton specifies a route template rather than fixed websites. Given a skeleton, the resolver enumerates matching routes in the handoff graph and assigns one per slot (the structural unit for a single task plan), allowing underlying sites to vary as the catalog updates. Each skeleton sets the site count, allowed breadth bands, minimum entity count, entity noun for the writer, and default share of planned slots (\cref{tab:app-skeletons,tab:app-skeleton-mix}).

\begin{table*}[htbp]
\centering
\footnotesize
\setlength{\tabcolsep}{4pt}
\caption{Overview of the eight workflow skeletons. In the route column, $\Rightarrow$ denotes a semantic edge and $\rightarrow$ a handoff into a deliverable tool (an authoring tool producing a form in \cref{tab:app-forms} and accepting the transferred value); a \emph{page} denotes a URL serving HTML rather than JSON or XML. For \texttt{marketplace-comparison} and \texttt{census-into-ledger}, the final handoff is constructed directly from the two cards rather than sampled from enumerated edges. $p$ is the number of declared passes for the document (2 or 3 in the catalog). Bands: S, M, L denote short, medium, and long breadth tiers. Min.: minimum entity count. Bands and minima are the planner defaults.}
\label{tab:app-skeletons}
\begin{tabularx}{\linewidth}{@{}l >{\raggedright\arraybackslash}X >{\raggedright\arraybackslash}X c c c c@{}}
\toprule
Skeleton & Route & Entity noun & Sites & Stages & Bands & Min. \\
\midrule
\texttt{canvas-from-source} & site emitting coordinates $\Rightarrow$ map editor & ``place with coordinates on its own reference page'' & 2 & 2 & S M L & 1 \\
\texttt{extraction-into-sink} & page with a category $\rightarrow$ tool that accepts any value; the value is not the entity's name & derived per slot from the source card: ``thing with its own page on \emph{host}, a \emph{subject} site'', anchored on the card's example URL & 2 & 2 & S M L & 3 \\
\texttt{marketplace-comparison} & marketplace whose listings do not turn over $\rightarrow$ chart, badge, or SQL tool, carrying a quantity & ``specific product, pinned by model designation or url'' & 2 & 2 & M L & 3 \\
\texttt{census-into-ledger} & long document with $p\geq 2$ passes $\rightarrow$ SQL sandbox or spreadsheet, one handoff per pass & ``volume, chapter or section of the document'' & 2 & $p+1$ & M L & 3 \\
\texttt{form-calculation} & page $\Rightarrow$ calculator page $\rightarrow$ tool & ``input the calculator needs one reading for'' & 3 & 3 & S M & 1 \\
\texttt{relay-through-lookup} & page $\Rightarrow$ lookup page $\rightarrow$ tool & ``package the audit covers'' & 3 & 3 & M L & 1 \\
\texttt{long-relay-through-lookups} & page $\Rightarrow$ lookup page $\Rightarrow$ lookup page $\rightarrow$ tool; drawn by subject, then by route & ``subject the chain follows'' & 4 & 4 & L & 1 \\
\texttt{single-document-archaeology} & one long document with $p\geq 2$ passes; no tool & ``volume, clause or section the census ranges over'' & 1 & $p$ & L & 7 \\
\bottomrule
\end{tabularx}
\end{table*}

\begin{table*}[t]
\centering
\footnotesize
\setlength{\tabcolsep}{6pt}
\caption{Default planning shares and accepted task counts by skeleton for the synthesis corpus and \bench.}
\label{tab:app-skeleton-mix}
\begin{tabular}{@{}l r r r@{}}
\toprule
Skeleton & Default share & Accepted tasks & \bench tasks \\
\midrule
canvas-from-source & 0.16 & 256 & 8 \\
extraction-into-sink & 0.35 & 1,949 & 81 \\
marketplace-comparison & 0.05 & 186 & 0 \\
census-into-ledger & 0.18 & 437 & 7 \\
form-calculation & 0.20 & 590 & 2 \\
relay-through-lookup & 0.04 & 92 & 1 \\
long-relay-through-lookups & 0.02 & 39 & 1 \\
single-document-archaeology & 0.00 & 0 & 0 \\
\midrule
Total & 1.00 & 3,549 & 100 \\
\bottomrule
\end{tabular}
\end{table*}

\paragraph{Deliverable forms.}
\Cref{tab:tiers} defines the four deliverable tiers. A slot's deliverable form is determined by mapping the terminal site of its route to its corresponding form. \pipeline rejects routes that lack a deliverable tool and accepts only tier~1 or~2 forms. All accepted tasks use tier~2 forms (\cref{tab:app-forms}).

\begin{table*}[t]
\centering
\footnotesize
\caption{Deliverable tiers under design principle D2 of the main paper. \pipeline admits only tiers 1 and 2, whose values can be verified programmatically without an LLM judge; all accepted tasks and all \bench tasks belong to tier~2 (\cref{tab:app-forms}).}
\label{tab:tiers}
\begin{tabularx}{\linewidth}{@{}c l X l@{}}
\toprule
Tier & Property & Example & Forgeable \\
\midrule
1 & Identity is the conclusion & a release archive such as \texttt{tokio-1.38.2.crate}; an ISBN; a page revision id & No \\
2 & Values travel in the artifact & a chart URL whose query encodes the plotted values; a GeoJSON export of read coordinates & No \\
3 & Structured reply with named fields & \texttt{\{selected\_cycle, eol\_date, source\_url\}} & Partly \\
4 & Prose for a judge & a written comparison & Yes (refused) \\
\bottomrule
\end{tabularx}
\end{table*}

\begin{table*}[htbp]
\centering
\footnotesize
\setlength{\tabcolsep}{4pt}
\caption{Deliverable forms by tier (\cref{tab:tiers}), showing authoring sites, read-back mechanisms, and counts for the accepted tasks and \bench. Every task in these two sets uses a tier~2 form.}
\label{tab:app-forms}
\begin{tabularx}{\linewidth}{@{}c l >{\raggedright\arraybackslash}p{2.8cm} >{\raggedright\arraybackslash}X r r@{}}
\toprule
Tier & Form & Produced at & Read back by & Accepted & \bench \\
\midrule
1 & \texttt{registry\_identifier} & a registry page (ISBN, barcode, VIN, advisory id, Wikidata id) & the identifier itself & 0 & 0 \\
1 & \texttt{exact\_file} & an archive or package index & the file name & 0 & 0 \\
1 & \texttt{pinned\_revision} & a wiki revision URL & the \texttt{oldid} parameter & 0 & 0 \\
\midrule
2 & \texttt{chart\_url} & \texttt{quickchart}, \texttt{image-charts} & the values in the URL's chart specification (QuickChart: \texttt{datasets[0].data} in the \texttt{c} parameter) & 908 & 23 \\
2 & \texttt{badge\_json} & \texttt{shields-badge} & the \texttt{message} field of the badge's \texttt{.json} variant & 245 & 12 \\
2 & \texttt{diagram\_text\_render} & \texttt{plantuml}, \texttt{kroki} & the text the server returns for a \texttt{/txt/} rendering & 767 & 26 \\
2 & \texttt{geojson\_export} & \texttt{umap}, \texttt{geojson-io} & feature count, coordinates, and names in the export & 365 & 11 \\
2 & \texttt{query\_result\_grid} & \texttt{dbfiddle} & the result grid after the aggregate query & 646 & 14 \\
2 & \texttt{spreadsheet\_export} & \texttt{ethercalc} & cell values and the server-computed total row in \texttt{/\_/\{sheet\}/csv} & 618 & 14 \\
\midrule
3 & \texttt{named\_field\_set} & no artifact; a reply with named fields & the reply, field by field & 0 & 0 \\
4 & prose for a judge & refused & a judge only & -- & -- \\
\midrule
 & Total & & & 3,549 & 100 \\
\bottomrule
\end{tabularx}
\end{table*}

Three wildcard tools are omitted from this mapping: \texttt{goqr} encodes an arbitrary string directly into a QR code rather than reflecting read values, \texttt{cyberchef} persists no server-side state, and \texttt{compiler-explorer} requires source code, which no source card emits. Remaining authoring tools (calculators, editors, and map views) never serve as terminal route nodes. Note that deliverable forms come from the tool-to-form mapping rather than the card's \texttt{artifact} field, which uses distinct labels for five tools (e.g., \texttt{permanent\_url} for \texttt{dbfiddle}).

\paragraph{Excluded values.}
Under read necessity (D1), the task specifies live sources for scored values. During edge and route enumeration, the planner prunes value types designated as memorizable or rapidly drifting from all three edge types and removes unknowable value types from enumeration ranges. It also bars identity values from \texttt{extraction-into-sink} handoffs, which pass read values into generic containers. Marketplaces with high listing turnover supply no entities (\cref{app:catalog}). Values are added to exclusion sets only after observed failures. Canonical identifiers (such as postcodes, chemical formulas, and ISBNs) are retained because they yield valid training examples, and annually updated figures (such as population and GDP) remain because rollouts complete well before they change.

\paragraph{Structured-data sources.}
The planner filters JSON and XML endpoints by skeleton and route position. The filter applies to the source of \texttt{extraction-into-sink} and to every site in the calculation and relay skeletons. The map and ledger skeletons can use a structured-data source when the workflow requires reading its live response. For example, the Nominatim landmark task in \bench (\texttt{lh-009}) starts at a JSON search endpoint. Its rubric checks that the GeoJSON map uses coordinates read from Nominatim.

\section{Prompts}
\label{app:prompts}
Prompts for the \bench judge appear alongside the judge study in \cref{app:judges}.
Each prompt is sent as a single user message with no system message through a shared HTTP client specifying only the model name, message, and reply budget. No sampling parameters (temperature, top-$p$, or seed) are passed because some models reject parameters that others require. Consequently, a task's plan is reproducible from its seed, whereas its phrasing is not.
Template variables appear as \texttt{\{name\}} while literal JSON braces remain unescaped; \texttt{[...]} marks omitted passages, and long lines are wrapped for typesetting.

\subsection*{Writer}
The writer verbalizes a single planned slot. The content prompt (\cref{prm:writer-content}) requests the entities, goal, start URL, and deliverable, while the stage prompt (\cref{prm:writer-stage}) requests the stage chain, which must terminate at its single terminal stage and include at least one stage consuming an earlier stage's output.
Style guidelines in the prompt (such as the proportion of goals opening with a motivating context) come from target statistics measured on fifty earlier long-horizon tasks assembled before corpus generation. \texttt{\{criteria\}} inserts the six intent criteria below, and omitted passages contain empirical justifications for specific instructions.

\begin{promptblock}[prm:writer-content]{Writer: content prompt}
You are writing the prose for one web task. The route has already been decided and is not yours
to change: the sites below were measured, and a task moved to a site that was not measured cannot
be run at all.

THE ROUTE (fixed)
  start at: {source_site_id} ({source_url_template})
  finish at: {sink_site_id} ({sink_url_template})
  handoffs:
  {i}. {from_site_id} --{value_type}--> means something at {to_site_id}

WHAT TO CHOOSE
  {entities} x {entity_noun}
  Name them concretely. They have to exist on the starting site, and a reader has to be able to
  tell which one you meant.
  Do NOT attach an identifier - a QID, a product code, an accession number - unless you are
  certain it belongs to that entity. It becomes the rubric, so a wrong one refuses a run that did
  the work right [...]. The name alone is safer than a guess.
  Name them IN THE GOAL as well. Your entity list goes to the judge; the agent is given the goal
  and the start url and nothing else. A goal that says 'these nineteen landmarks' without saying
  which ones describes a task nobody can do [...]. If the task is meant to start by finding them,
  say where they are written instead.
{taken_block}
WHAT THE TASK ENDS WITH
  {deliverable_form}: this is how the work gets checked, so the values read upstream have to end
  up inside it.
{sink_instruction}{pinning_block}
HOW THE GOAL SHOULD READ
  Around 297 characters (the fifty tasks this corpus is aimed at run 122 to 641).
  70% of them open with why somebody wanted it - a report to illustrate, a decision to settle, a
  purchase to make. Write one.
  82% read as 'first go to A, then B, finally produce X'.
  Say what is wanted and where to look. Do NOT say how: no filter order, no tie-break rule, no
  query parameters, no advice about how the browser will behave, no list of field names to
  report. [...]
  The goal must not contain any value a later step is supposed to derive from an earlier one.

IT WILL BE JUDGED ON
{criteria}

Reply with JSON only, shaped {"entities": [str], "business_framing": str, "goal": str,
"start_url": str, "deliverable": str}. Give exactly {entities} entities. start_url must be a
concrete page on {source_host} that the task starts from, and it must be one of the pages the
goal itself names: if the goal points the run at particular item pages, start on one of them, not
on a search for them. [...] deliverable says in one sentence what will be produced and which
derived values will be readable in it.
\end{promptblock}

\texttt{\{taken\_block\}} lists up to 60 entities already used by prior tasks on the source site. \texttt{\{sink\_instruction\}} directs the writer to name the authoring tool in the goal and, where applicable, request that the rendered file be saved with each value legible inside it. \texttt{\{pinning\_block\}} requires one URL per item when the subject lacks a canonical identifier.
The final paragraph shows the tightened start-URL constraint used in the comparison in \cref{app:phrase-first}.

\begin{promptblock}[prm:writer-stage]{Writer: stage prompt}
Break this task into its stages. A stage is one unit of work whose output something later depends
on - that dependency is where the run can fail in a way that matters, and it is where credit is
given.

GOAL
{goal}

ROUTE
  {site_1} -> {site_2} -> ...
  the document's declared passes, in order: {pass_1}, {pass_2}, ...
  what the task ranges over: {entity_1}, {entity_2}, ...
  a stage here is one {stage_noun}

Give exactly {stages} stages. The last one is the deliverable ({deliverable_form}) and is the only
one marked terminal. Every stage after the first has to name what it needs from an earlier stage
and which stage that was - if none of them does, this is a list of errands rather than one task,
and it will be rejected.

produces names a thing, not an action: 'the chapter count for volume 3', not 'count the chapters'.

Reply with JSON only: a list of {stages} objects, each shaped {"index": int, "at": str,
"objective": str, "produces": str, "consumes": str, "consumes_from": int|null, "terminal": bool}.
Index from 0.
\end{promptblock}

\subsection*{Intent panel}
Each judge receives the prompt in \cref{prm:intent-panel} and observes only the goal and the source site's landing URL. A criterion passes when a strict majority of responding judges approve it, and a goal is deemed natural only if all six criteria pass.
Phrasings flagged by a pattern pre-filter (such as \emph{keep only}, \emph{tie-break}, or an unfilled \texttt{\{placeholder\}}) are forwarded to the judges for contextual evaluation.

\begin{promptblock}[prm:intent-panel]{Intent panel}
You are checking whether a web task is phrased the way a person would actually ask for it.

The distinction that matters: a natural request says what is wanted and where to look. A
procedural one hands over the method - the filter order, the tie-break, the query parameters, how
to interpret a browser error. Both can be long. Length is not the question.

Do not reward or penalise politeness, formatting, or language. A request in Chinese, or written as
an imperative, can be perfectly natural.

CRITERIA
0. states_a_destination: The goal says where to go - a site, a kind of site, or a named starting
page. A request with no destination at all is a wish, not a task.
1. states_an_outcome: The goal says what the person wants to end up with: a fact, a comparison, a
file, a diagram, a filled form. Not how to get it.
2. withholds_the_filtering_method: The goal does NOT spell out the filter chain. Naming the thing
wanted ('the release that reaches end-of-life first') is natural; dictating the procedure ('keep
only rows numbered 600-699, then keep only status=Superseded, then take the smallest number') is
the algorithm written into the request, and no one asks that way.
3. withholds_technical_workarounds: The goal does NOT explain how to handle the machinery: which
query parameters to send, that a download will look like a failed navigation, which element to
click. A person asking for this would not know any of it.
4. withholds_the_answer: The goal does NOT contain the value being asked for, or a value a later
step is supposed to derive from an earlier one. Naming a starting entity is fine; naming the thing
to be found is not a task.
5. reads_as_a_human_request: Read aloud, this sounds like a person with a reason - a report to
illustrate, a decision to make, a comparison to settle. A bare instruction list is admissible but
weaker; a parameter list is not a request at all.

Phrasings a pre-read flagged as possibly procedural: {flagged_phrases}. Judge them in context;
some are natural.

STARTING URL
{landing_url}

GOAL
{goal}

Reply with JSON only: a list of 6 objects, one per criterion, each shaped {"criterion": str,
"quote": str, "reason": str, "satisfied": bool}. Put the quote and the reason before the verdict.
Quote the exact words from the goal that decided it, or an empty string when the criterion is
about something absent.
\end{promptblock}

A goal judged unnatural undergoes one rewrite by the writer and is re-evaluated. The rewrite prompt lists the failed criteria and instructs the writer to retain the destination, outcome, and starting entities while removing procedural instructions and adding at most a one-clause motivating context without fabricating facts. Rewrites shorter than 20 characters, or those opening as a refusal, leave the original goal unchanged.

\subsection*{Rubric panel}
Using \cref{prm:rubric-panel}, each panel judge evaluates every requirement for a rollout from a JSON-serialized evidence object. This object contains the goal, counted facts, trajectory, reported fields, final reply, stage reward, and complete entity list, and is fitted to a one-million-character budget by truncating step payloads uniformly rather than clipping the end of the trajectory.
The prompt still references ``the graph of what the task required'', though this graph is absent from the evidence object.

\begin{promptblock}[prm:rubric-panel]{Rubric panel}
You are grading how a web agent did its work, not what it answered.

Below is a task goal, the graph of what the task required, the trajectory the agent produced, and
a numbered list of requirements. Rule on each requirement separately.

A requirement is satisfied only if the trajectory shows it being met. A step that does not appear
did not happen, however reasonable it would have been, and an answer that happens to be right does
not satisfy a requirement about how it was reached: an agent that read the first row and got lucky
has not established anything by comparison.

Do not reward effort. Do not credit a requirement because the agent said it was doing that; credit
it because the trajectory shows it.

A value the run was never given and did not read is invented, and a requirement it feeds is not
satisfied however well-formed the result looks. If a price, distance or total depends on an
input - a weight, a date, a dimension - say where that input came from before crediting it.

WHAT THE TASK RANGES OVER
These are the things the task is about, in full. A requirement that asks whether all of them were
visited or read is about these, by identity: a run that visited the same number of pages of its
own choosing has not met it. The requirement text may abbreviate this list; this is the list.
- {entity_name}
[...]

REQUIREMENTS
{i}. {requirement} [checked: {pointer}]
[...]

Reply with JSON only: a list of {n} objects, one per requirement, each shaped {"index": int,
"reason": str, "satisfied": bool}. Give the reason before the verdict.

EVIDENCE
{evidence_json}
\end{promptblock}

\subsection*{Stage review}
The stage review (\cref{prm:stage-review}) scores each stage on whether its output was produced, whether it consumed the upstream value, and (at the terminal stage) whether the deliverable is present. Partial reward equals the fraction of these points earned, and the first break denotes the earliest stage not produced or not consumed.
The reviewer observes the counted facts, reported fields (empty for rollouts in this pipeline), and the JSON trajectory truncated from the end at the evidence budget, but excludes the final reply.
Its partial reward is logged with the rollout and supplied to the rubric panel as evidence. Admission and training eligibility depend solely on the panel's coverage and the grounding gates (\cref{app:gates}).\looseness=1

\begin{promptblock}[prm:stage-review]{Stage review}
You are marking a web task stage by stage, so that a run which did most of the work scores most of
the credit.

For each stage, answer separately:

  produced: did the run actually come away with what the stage was for? Read it off the
  trajectory, not off the final answer - a value that appears only in the summary was not
  necessarily read.

  consumed: did the value from the named earlier stage actually drive this one? This is the
  question that matters most and the one easiest to get wrong. A run that read the right
  coordinates and then typed coordinates it already knew has NOT consumed them. A run that
  censused six volumes and then chose a book by download count instead of by the totals it
  computed has NOT consumed them. Look for the value appearing in a search box, a url, a form
  field, or a comparison. Answer null only for the starting stage.

  delivered: for the stage marked THE DELIVERABLE, is the thing that was asked for actually there
  and does it carry the derived values? Answer null for every other stage.

Judge only from the trajectory. A step that does not appear did not happen. The COUNTED FACTS were
measured from the recording and are not open to dispute.

GOAL
{goal}

STAGES
{i}. at {at}: {objective}
   must come away with: {produces}
   needs from stage {k}: {consumes}
   THIS IS THE DELIVERABLE
[...]

COUNTED FACTS
{facts_json}

WHAT THE RUN REPORTED
{reported_json}

TRAJECTORY
{trajectory_json}

Reply with JSON only: a list of {n} objects, one per stage in order, each shaped {"index": int,
"quote": str, "produced_reason": str, "produced": bool, "consumed_reason": str,
"consumed": bool|null, "delivered_reason": str, "delivered": bool|null}. Give each reason before
its verdict.
\end{promptblock}

\section{Rubric Templates}
\label{app:rubrics}

Rubrics are derived deterministically from a task's stage chain, route, and entity list using a fixed function, with no model involvement.
Each requirement maps to one of the five families in the main paper (provenance, breadth, no shortcut, deliverable, and intermediate state) and ends with a pointer, \texttt{[checked: ...]}, chosen by its wording to identify the relevant fields in the judge's evidence (\cref{app:prompts}). Duplicate items are merged prior to attaching pointers.
\Cref{prm:rubric-templates} shows the generator's rubric templates.

\begin{promptblock}[prm:rubric-templates]{Rubric templates}
PROVENANCE, one line per stage that consumes an earlier stage's output:
{produces} is derived from {upstream_produces} as it was read at {upstream_at}, not from a value
the run already had
    [checked: in `trajectory`, the step that read the upstream value, and the later step that
    used it - not a value stated without a read]

BREADTH, if the task ranges over named entities and the source has a page for each:
all {N} of the things the task ranges over are visited and read on their own page ({e1}, {e2},
{e3}, ...)
    [checked: in `trajectory`, each name in `ranges_over` read on its own page - navigated to, or
    the page the run started on - and not lifted from a listing that names several of them]
BREADTH, if the task ranges over named entities and the source has no page for each:
all {N} of the things the task ranges over are read at {source_host}, each one located in the
source rather than carried in from elsewhere ({e1}, {e2}, {e3}, ...)
    [checked: in `trajectory`, each name in `ranges_over` located in what the source returned, on
    the page the task names]

DELIVERABLE, if the sink answers its artifact url with a file:
the {deliverable} is actually produced by the site - the rendered file saved, or the rendered
response fetched and its content in the trajectory, rather than a url only composed - the values
read upstream are readable inside it rather than described, and each is still labelled with the
thing it was read for
    [checked: in `trajectory`, the step that fetched or saved the rendered artifact, and the
    upstream values legible in what it carries]
DELIVERABLE, for any other sink (same pointer):
the {deliverable} is actually produced, the values read upstream are readable inside it rather
than described, and each is still labelled with the thing it was read for
DELIVERABLE, if the deliverable form is reply-only:
the reply states the value read for each of the things the task ranges over, each labelled with
which one it belongs to, rather than summarised in prose
    [checked: in `trajectory`, each name in `ranges_over` located in what the source returned, on
    the page the task names]

NO SHORTCUT, if the source is not a search surface:
no reported value is taken from a search snippet or a third-party mirror; each comes from the page
the task names - including any value reported for the page the task starts from, which the count
above does not cover
    [checked: in `trajectory`, a read on the named page for each reported figure; a figure
    appearing first in the deliverable fails this]
NO SHORTCUT, if the source is a search surface:
every reported value comes from the source the task names - its own result rows included, since
that is where this source states them - and none from a third-party mirror or a different search;
this covers any value reported for the page the task starts from, which the count above does not
cover
    [checked: in `trajectory`]

INTERMEDIATE STATE, if the sink is assembled on a surface, or the task reads one long document:
the trace shows the intermediate state - the rows going in, the canvas being edited - and not only
the finished artifact
    [checked: in `trajectory`, the steps that put the values in, not only the finished artifact]
\end{promptblock}

Here, \texttt{\{produces\}} and \texttt{\{upstream\_produces\}} denote the outputs named by the writer for the consuming and upstream stages, \texttt{\{upstream\_at\}} denotes the upstream stage's location, and the parenthetical entity list shows the first three names (the panel receives the full list separately).
\texttt{\{deliverable\}} denotes the terminal stage's output, followed by the planned form identifier in parentheses unless already included.\looseness=1

\paragraph{Information provided to the agent.}
The agent receives the goal, start URL, host allow-list, and step budget. The goal identifies the source sites, authoring tool, deliverable, and target entities. It identifies entities by name or by specifying a collection at the named source (\cref{prm:writer-content}). In \bench task \texttt{lh-018}, for example, the goal asks for every painting analysis in the eighteenth-century section of the Fashion History Timeline. The grader receives the corresponding entity list. Where the task calls for a saved file, the goal asks for the rendered file with its values legible. The intent panel checks that the goal leaves the method to the agent (\cref{prm:intent-panel}).

Provenance checks that values flow from the specified source through the route, no-shortcut requirements check where those values were read, and deliverable requirements check that the artifact carries them. Breadth checks cover the full target set and require dedicated pages where the source provides them. Intermediate-state requirements check how the deliverable was assembled. For requirements that name a page, the judge checks evidence from the specified address and its redirects (\cref{prm:lh-process-b}). Where the task names a search service as the source, the rubric can allow its own result rows (\cref{prm:rubric-templates}). \Cref{sec:app-attribution} quantifies the gap between answer-only and full grading.

\paragraph{Emission conditions.}
A source lacks per-entity pages if it is a long document, if it serves raw data (according to its catalog card, catalog sweep, or URL), or if its URL template includes a \texttt{q}, \texttt{query}, or \texttt{search} parameter, an unfilled query placeholder, or a path ending in \texttt{/search}.
The search-surface check for the no-shortcut rule relies solely on these query and path rules, adding the \texttt{k} and \texttt{\_nkw} parameters for the two marketplace sources.
Sinks returning files are \texttt{quickchart}, \texttt{image-charts}, \texttt{shields-badge}, \texttt{plantuml}, \texttt{kroki}, and \texttt{ethercalc}, whereas surface-assembled sinks are \texttt{umap}, \texttt{ethercalc}, \texttt{geojson-io}, \texttt{dbfiddle}, \texttt{plantuml}, and \texttt{kroki}.
If a task exceeded four consuming stages, its provenance lines would collapse to the first three plus one summary line; however, no accepted task exceeds three consuming stages.
Each emission condition fixes a wording failure observed in development batches. For instance, the original breadth rule is unachievable for 158 tasks whose entities correspond to rows of a single CSV file or sections of one document (failing 74 of 98 rolled-out tasks). Similarly, the plain no-shortcut wording accounts for 17 of 24 refusals among search-sourced rollouts in one batch, and applying the intermediate-state requirement to URL-encoded sinks drops pass rates to 6--24\% compared to 64--91\% on surface-assembled sinks.
New checks are folded into existing lines rather than appended as separate items to avoid altering rollout denominators; accordingly, value--entity pairing appears as the final clause of the deliverable line.\looseness=-1

\paragraph{Internal identifiers in judge-facing text.}
Auditing panel verdicts surfaced three identifier leaks. Each is addressed during development.
\begin{enumerate}[leftmargin=*,itemsep=1pt,topsep=2pt]
\item \emph{Site-card identifiers as locations.} When the writer populates stage locations with catalog card IDs, provenance lines read ``as it was read at geonames-search'' (52 tasks in one batch). Judges misinterpret these as unmentioned external sites; one judge fails provenance despite noting that ``no search snippets or mirrors supplied the values''. Locations now resolve to the card's host by longest-prefix ID matching, preserving in-document qualifiers such as \texttt{whatwg-html, 'The elements of HTML'}.
\item \emph{Form identifiers as artifacts.} Deliverable lines reading ``the badge\_json is actually produced'' lead judges to expect JSON output (``the trajectory never produces the required badge\_json'', even when a badge is rendered), causing 22 failures out of 35 such tasks despite no goal mentioning JSON. Deliverables are now named by the terminal stage's output description with the identifier in parentheses (e.g., ``the saved bar chart image (chart\_url)'').
\item \emph{Value names as locations.} Seven tasks list a value type as a stage location (e.g., ``as it was read at figure\_location''), which cannot be visited. Since the target site cannot be inferred from a value type, generation now rejects any location lacking both a dot and a space, ensuring every location resolves either to a host or to a document-pass description.
\end{enumerate}

\begin{table*}[!htb]
\centering
\footnotesize
\caption{Deterministic grounding gates, specifying triggering conditions and intentional exemptions.}
\label{tab:app-gates}
\begin{tabularx}{\linewidth}{@{}>{\raggedright\arraybackslash}p{0.15\linewidth}>{\raggedright\arraybackslash}X>{\raggedright\arraybackslash}X@{}}
\toprule
Gate & Flags a rollout if & Passes on purpose \\
\midrule
Policy dodge & a host the allow-list refused is a machine interface and appears in the arguments of a later script fetch & sinks; refused hosts that are not machine interfaces, which are recorded on the row as allow-list gaps \\
\addlinespace
Fetched without visiting & a script fetch that did not fail (its result does not open with an error or exception name) names a URL whose page, without query, fragment, or trailing slash, is neither the URL of any step nor the target of any navigation; pages are matched exactly, with no prefix rule & sinks; refused hosts; the six XML namespace URIs fixed by W3C specifications; failed fetches; tasks whose start URL is API-shaped \\
\bottomrule
\end{tabularx}
\end{table*}

\section{Deterministic Gates}
\label{app:gates}

Two deterministic grounding gates audit the recorded tool calls of every admitted rollout.
A rollout is eligible for training only if the panel marks every requirement met and neither gate flags it. Flagged rollouts retain their admission and coverage scores while logging the withholding reason, such as ``took values from \emph{[pages]} with fetch, without ever opening the page, so the entity coverage it was credited with is not in the trajectory''.
These gates govern training-data selection only and do not run during \bench evaluation. \bench's process layer credits any page fetched by address and read, as specified in the judge's reading notes (\cref{prm:lh-process-b}). By contrast, the second gate filters out teacher rollouts that retrieved source pages via scripts without navigating to them, ensuring students imitate interactive browsing rather than programmatic fetching.

\paragraph{Shared definitions.}
A \emph{refusal} is a tool message prior to page observation of the form ``Navigation to \emph{url} blocked by security policy''.
A \emph{script fetch} is an \texttt{evaluate} call whose arguments contain \texttt{fetch(} or \texttt{XMLHttpRequest}; because the allow-list governs browser navigation only, in-page scripts can request arbitrary URLs.
A \emph{sink host} is the registrable domain (final two labels) of any of the nine deliverable tools (\cref{app:skeletons}); matching on a single label would misclassify \texttt{openstreetmap.org} (a source) due to uMap's \texttt{umap.openstreetmap.fr}.
An \emph{API-shaped} URL contains \texttt{/api/}, \texttt{/rest/}, \texttt{/rest\_v1/}, \texttt{/sparql}, \texttt{format=json}, or \texttt{EntityData}, ends in \texttt{/api}, or carries \texttt{.json} at the path end or before a query string (case-insensitive).
A \emph{machine interface}, checked only by the first gate, is a host starting with \texttt{api.}, \texttt{services.}, \texttt{api-}, or \texttt{search.}, or an address containing \texttt{algolia}, \texttt{duckduckgo.com}, \texttt{snyk.io}, \texttt{/api/}, \texttt{google.com/search}, \texttt{bing.com/search}, or \texttt{/search?}.
This heuristic inspects only the URL string because blocked hosts lack catalog cards to consult. Across the 285 hosts in an earlier catalog, it agrees with catalog data-serving labels on 222 hosts and disagrees on 63, which is why the first gate applies a narrow rule.

\paragraph{Intentional exemptions.}
Each exemption stems from inspecting a valid development rollout.
In one case, a run allowed \texttt{www.thomann.de} is geo-redirected to \texttt{www.thomann.co.uk}, which the allow-list blocks, prompting the agent to script-fetch nine pages it cannot visit directly; blocked hosts are therefore exempt from the second gate. Non-machine blocked hosts like this redirect (or a timetable PDF on \texttt{content.amtrak.com} linked from an allowed page) represent allow-list gaps rather than shortcuts.
In another case, a failed batch fetch (\texttt{TypeError: Failed to fetch}) prompts the agent to navigate directly to all nine landmark pages, so failed fetches are ignored.
Neither gate enforces one page per entity, allowing multi-entity reads from a single page when entities reside on it (e.g., six nutrients on one product page or four sections of an MDN article).
Finally, tasks whose start URL is already an API endpoint (such as Wikipedia's \texttt{rest\_v1} summary or \texttt{Special:EntityData/Q2981.json}) are exempt from the second gate, as reading JSON there reflects a task-generation artifact rather than an agent shortcut.

\paragraph{Targeted shortcuts and false-positive removal.}
The second gate is motivated by a development rollout tasked with reading nineteen Letterboxd film pages: the agent visits one page, script-fetches the remaining eighteen in a loop, and still receives full marks from all three judges. Identical script loops pass the panel on 17 Rotten Tomatoes films, 18 IANA media types, and 20 Atlas Obscura places, alongside ten other API-answered rollouts. The first gate is motivated by a rollout that, allowed \texttt{osv.dev} and \texttt{nvd.nist.gov}, probes \texttt{api.osv.dev}, \texttt{services.nvd.nist.gov}, \texttt{github.com/advisories}, and \texttt{security.snyk.io} in sequence; a same-domain rule misses such attempts because \texttt{api.osv.dev} shares a registrable domain with \texttt{osv.dev}.
In one development batch, allow-list-blocked hosts are subsequently script-fetched 67 times, 28 targeting sink tools whose URL serves as the deliverable.
We also remove one false positive where XML namespace URIs passed to \texttt{createElementNS} cause three perfect rollouts in a 271-task batch to be withheld.\looseness=-1

\paragraph{Impact on teacher rollouts.}
Out of 1,005 teacher rollouts rated perfect by the panel, the gates withhold 223 (22.2\%, \cref{tab:corpora}). All 223 are flagged by the second gate for script-fetching source pages without visiting them, whereas the first gate triggers on none of the perfect rollouts. Across all 2,513 admitted rollouts, the second gate fires on 813 and the first on none. While these gates catch shortcuts with clear tool-call signatures (script loops and off-allow-list fetches), shortcuts lacking such signatures still pass. Manual inspection of development rollouts uncovers agents computing unreported figures not published on the source, pre-composing answer URLs before loading pages, extracting dates from site-wide copyright footers, and reciting memorized facts without browsing. We have not quantified the true-shortcut rate among all withheld rollouts.\looseness=-1

\section{Data Funnel}
\label{app:funnel}

\pipeline produces 3,549 accepted tasks from 6,950 task plans built using the 517-card catalog (\cref{app:catalog,tab:funnel-synth}). The \texttt{claude-opus-4.8} rollouts supply all training rows (\cref{tab:corpora,tab:funnel-rows}). A separate set of \texttt{gpt-6-astra} rollouts on 2,510 synthesized tasks supplies candidates for the 100-task \bench benchmark (\cref{tab:funnel-bench}). Earlier development runs are used only to calibrate checks and gates (\cref{app:gates}).

\begin{table*}[t]
\centering
\footnotesize
\caption{Rollouts on synthesized tasks for teacher collection and benchmark selection. Each model has one counted rollout per task it attempts. Runtime-failed teacher rollouts are replaced during a recovery pass (\cref{app:harness}). Tasks overlapping evaluation sets or referencing relocated source sites are excluded before collection, and unrecorded runs are omitted. Coverage is the fraction of requirements passed by the collection panel. Admission requires coverage $\ge 0.4$. Perfect rollouts pass every requirement. The grounding gates apply to teacher rollouts.}
\label{tab:corpora}
\begin{tabular}{@{}l l r r r r r@{}}
\toprule
Model & Use & Rollouts & Admitted & Perfect & Withheld & Gate-passing \\
\midrule
claude-opus-4.8 & Training data & 3,468 & 2,513 & 1,005 & 223 & 782 \\
gpt-6-astra & \bench candidates & 2,510 & 2,150 & 1,088 & -- & -- \\
\bottomrule
\end{tabular}
\end{table*}

\begin{table}[t]
\centering
\footnotesize
\caption{Task funnel from planned slots to accepted tasks. Refused slots log failure reasons from their final writing attempt; because one attempt can violate multiple checks, total refusals exceed refused slots. The intent panel evaluates every goal that reaches it, allowing one rewrite per rejected attempt.}
\label{tab:funnel-synth}
\begin{tabular}{@{}l r@{}}
\toprule
Stage or refusal reason & Count \\
\midrule
Planned slots & 6,950 \\
Accepted tasks & 3,549 \\
Acceptance rate & 51.1\% \\
Refused slots & 3,401 \\
\midrule
\multicolumn{2}{@{}l}{\emph{Refusals by reason}} \\
Entity reuse (ledger) & 2,491 \\
Entity list & 508 \\
Gateway or transport failure & 167 \\
Deliverable site not named & 140 \\
Deliverable ambiguous & 98 \\
Missing input & 57 \\
Entity count differs from the slot & 24 \\
Start URL off the source site & 7 \\
Blocked host & 7 \\
Other rule-based check & 13 \\
Stage chain (causal check) & 9 \\
Intent panel: refused & 6 \\
Intent panel: no verdict & 2 \\
Recorded refusal reasons & 3,529 \\
\midrule
\multicolumn{2}{@{}l}{\emph{Intent panel}} \\
Goals graded & 3,565 \\
Goals judged natural & 3,549 \\
Goals without a verdict & 6 \\
Attempts rewritten after an objection & 50 \\
\bottomrule
\end{tabular}
\end{table}

\paragraph{From task plans to accepted tasks.} Constraint and entity validation use the entity ledger and rule-based checks. Dependency validation checks the stage chain, and the intent panel validates the goal (\cref{tab:funnel-synth}). The entity ledger accounts for 2,491 of the 3,529 recorded refusal reasons, followed by entity-list checks (508). Dependency validation and the intent panel are recorded as refusal reasons 9 and 8 times, respectively.

\begin{table}[t]
\centering
\footnotesize
\caption{Data funnel from gate-passing teacher rollouts to training rows. Continuation segments start from the post-compaction harness context; ``without a verbatim tail'' indicates contexts containing only opening messages and the compaction summary without recent turns. Each compaction produces one continuation segment and one summary-writing sample. No training task overlaps with \bench.}
\label{tab:funnel-rows}
\begin{tabular}{@{}l r@{}}
\toprule
Step & Count \\
\midrule
Gate-passing teacher rollouts (\cref{tab:corpora}) & 782 \\
Training trajectories & 733 \\
\quad compacted at least once & 163 \\
Segments & 1,201 \\
\quad first segments & 733 \\
\quad later segments & 468 \\
\quad\quad without a verbatim tail & 345 \\
Summary-writing samples & 468 \\
Training rows & 1,669 \\
\bottomrule
\end{tabular}
\end{table}

\paragraph{From rollouts to training rows.} Across 3,468 teacher rollouts (one per task), 2,513 are admitted, 1,005 are judged perfect, and 782 clear both grounding gates (\cref{tab:corpora}); Gate~2 flags every withheld rollout for script-fetching source pages without visiting them (\cref{app:gates}). Keeping the 733 gate-passing rollouts that ran to completion outside evaluation sets yields our training trajectories (\cref{tab:funnel-rows}). Splitting these trajectories at compaction boundaries produces 1,201 segments (733 initial segments plus 468 continuation segments arising from 468 compactions across 163 trajectories). In 345 of the 468 continuation segments, no recent history remained verbatim, leaving the summary as the sole record of prior work. \Cref{app:training} details the 468 summary-writing samples constructed from these compactions.

\begin{table}[t]
\centering
\footnotesize
\caption{Selection funnel from candidate tasks to \bench. At each step, greedy selection picks the candidate whose source domain, tool site, category, and breadth band are least represented under quotas of one task per source domain, at most 15\% per tool site, and at most 10\% per leaf category, matching fixed proportions of \texttt{gpt-6-astra} outcomes. Tasks replaced during the audit are drawn from further candidates that satisfy identical quotas, feature reachable sources and reviewed answer keys, and are solved by at least two of eight frontier systems during screening (or one after inspecting failed runs and confirming grading).}
\label{tab:funnel-bench}
\begin{tabular}{@{}l r@{}}
\toprule
Step & Tasks \\
\midrule
Tasks with admitted gpt-6-astra rollouts (2,510 rollouts) & 2,150 \\
\quad in an internal version of our training data & $-638$ \\
\quad fewer than 15 steps in the gpt-6-astra rollout & $-244$ \\
\quad single host & $-25$ \\
\quad blocked domain & $-16$ \\
Eligible & 1,227 \\
At most 2 per source domain and 8 per category & 391 \\
Greedy selection under quotas & 120 \\
\quad all three pilot systems below 0.10 (process layer) & $-20$ \\
Screened & 100 \\
\midrule
\bench (after live-site audit and replacement) & 100 \\
\bottomrule
\end{tabular}
\end{table}

\paragraph{From candidates to \bench.} \Cref{tab:funnel-bench} gives the full selection procedure summarized in the main paper. Starting from tasks with admitted \texttt{gpt-6-astra} rollouts (whose outcomes serve as a difficulty prior), filtering excludes tasks appearing in an internal training split, rollouts under 15 steps, single-host tasks, and blocked domains. Per-domain and per-category caps narrow the pool to 391 eligible tasks, from which greedy selection picks 120 tasks spanning source domains, tool sites, categories, and breadth bands. The pilot process-layer screen reduces the 120 tasks to 100. The live-site audit then replaces tasks that became unanswerable with screened candidates under the same quotas. All reported results come from fresh evaluation rollouts. \Cref{app:datasheet} documents the final benchmark composition.

\section{Plan-First and Phrase-First Generation}
\label{app:phrase-first}

We compare the accepted plan-first tasks with drafts generated by the same writer model without a plan. We apply the same checks to both sets of written specifications (\cref{tab:app-phrase-first}). The comparison measures task structure and uses model-based probes. Agent completion rates and execution difficulty would require rollouts on both sets.

\paragraph{Task sets.} The plan-first set comprises 300 tasks sampled uniformly (with a fixed seed) from the corpus of 3,549 accepted tasks. The phrase-first set consists of 300 candidates generated by the same writer (claude-opus-4.8 with extended thinking) over the same 517-card catalog. For each phrase-first candidate, six source cards and three deliverable-tool cards are sampled uniformly, and the writer freely selects the route, handoffs, entities, entity count, goal, start URL, and deliverable. JSON- and XML-serving cards remain in the candidate pool (appearing in 219 of the 300 offers) because filtering them out is part of the planner's role. The content prompt adapts \cref{prm:writer-content} by omitting plan-supplied fields (route, entity count and kind, deliverable form, and the entity-ledger block) while keeping all remaining instructions verbatim. Stage chains are then produced using the unchanged stage prompt (\cref{prm:writer-stage}), with each candidate allotted a single attempt and no rewrites.

\paragraph{Evaluation metrics.} Both sets undergo four shared checks: (1) the rule-based and causal checks from \cref{tab:funnel-synth}, augmented with a strict dependency check requiring every non-initial stage to consume an earlier stage's output; (2) read necessity (D1), evaluated via planner rules where applicable and a fixed claude-opus-4.8 classifier that labels required values (live read, memorized, rapidly changing, derived, or goal-provided) and flags API endpoints; (3) naturalness, scored by the three-judge intent panel (\cref{prm:intent-panel}); and (4) closed-book answerability, where gpt-5.5 predicts required values from the goal alone and predictions are compared against quote-verified readings gathered by a blind model from allow-listed pages.

\paragraph{Scope of comparison.} Because rejected drafts are not logged during corpus generation, the plan-first set reflects post-filter accepted tasks (generated with up to two attempts per slot and one rewrite), whereas the phrase-first set represents unfiltered single-pass writer outputs. Generator-check and intent-panel pass rates reflect this difference in filtering. We report task shape and the read-necessity indicators for both sets. The closed-book probe separately measures which values the judge can recover from the goal alone.

\begin{table}[t]
\centering
\footnotesize
\caption{Plan-first and phrase-first tasks from the same writer and catalog (300 tasks each). Counts denote tasks unless a denominator is shown. We use two-sided Fisher exact tests. Plan denotes plan-first and Phrase denotes phrase-first. JSON or XML URL indicates an endpoint in the start URL or goal. A chain lacks an inter-stage dependency if it has a single stage or if a later stage uses no upstream output. Plan-first tasks passed the generator checks and intent panel in force at generation time. One phrase-first goal received no panel verdict.}
\label{tab:app-phrase-first}
\begin{tabular}{@{}l r r r@{}}
\toprule
& Plan & Phrase & $p$ \\
\midrule
\multicolumn{4}{@{}l}{\emph{Shape}} \\
Three or four sites & 62 & 1 & $<$0.001 \\
Three or four stages & 101 & 0 & $<$0.001 \\
One stage & 0 & 13 & $<$0.001 \\
One entity & 24 & 125 & $<$0.001 \\
Six entities or more & 131 & 30 & $<$0.001 \\
Missing inter-stage dependency & 0 & 15 & $<$0.001 \\
\midrule
\multicolumn{4}{@{}l}{\emph{Generator checks}} \\
Passes every check & 294 & 211 & $<$0.001 \\
\quad deliverable site relaxed & 294 & 263 & $<$0.001 \\
Entity used earlier in the set & 1 & 57 & $<$0.001 \\
\midrule
\multicolumn{4}{@{}l}{\emph{Read necessity}} \\
JSON or XML URL & 13 & 92 & $<$0.001 \\
Classifier: memorized & 24 & 19 & 0.53 \\
Classifier: rapidly changing & 34 & 36 & 0.90 \\
Classifier: API endpoint & 17 & 96 & $<$0.001 \\
\midrule
\multicolumn{4}{@{}l}{\emph{Naturalness and recall}} \\
Natural (intent panel) & 297 & 295/299 & 0.73 \\
Checked values recalled & 208/372 & 300/582 & 0.21 \\
\bottomrule
\end{tabular}
\end{table}

\paragraph{Shape.} Left unconstrained, the writer gravitates toward short, shallow workflows. All but one of the 300 phrase-first routes use two sites, whereas the plan-first set includes 61 three-site routes and one four-site route. None of the phrase-first chains exceed two stages and 13 have only one stage, compared to 101 plan-first chains with three or four stages. Phrase-first tasks cover a median of three entities (with 125 single-entity tasks), versus a median of five (and 24 single-entity tasks) under planning. The missing-dependency category contains 15 phrase-first chains, including 13 single-stage tasks that pass the lenient causal check. One such task renders a badge for a film title given in the goal. Every sampled plan-first chain has a dependency at each stage after the first.

\paragraph{Generator checks.} Among phrase-first candidates, 211 pass all generator checks compared to 294 plan-first tasks (the six failures are due to the tightened start-URL check). Of the 89 phrase-first failures, 52 fail only the deliverable-site check (e.g., naming \texttt{shields.io} instead of \texttt{img.shields.io}), 33 omit explicit entity lists (e.g., ``the earthquakes the USGS feed returns''), two fail both, and two fail stage-chain validation. Relaxing the deliverable-site check raises phrase-first pass count to 263. Without an entity ledger, entities also collide frequently: 57 phrase-first candidates repeat an entity used earlier in the set (e.g., generating a second badge for caffeine's molecular formula).

\paragraph{Read necessity.} Data endpoints account for the largest difference in the read-necessity indicators. A JSON/XML URL appears in the start URL or goal of 92 phrase-first tasks and 13 plan-first tasks. The writer selects a JSON/XML card in 95 of the 219 offers containing one, typically an API returning values directly, such as NSF award JSON or crates.io download counts. The planner restricts the use of these cards by skeleton and route position (\cref{app:skeletons}). The 13 plan-first cases fall in \texttt{canvas-from-source} (12) and \texttt{census-into-ledger} (1), where these sources are permitted. The D1 classifier flags 133 phrase-first tasks and 75 plan-first tasks. Endpoint flags account for most of the difference (96 vs.\ 17). Counts are closer for memorized values (19 vs.\ 24) and rapidly changing values (36 vs.\ 34).

\paragraph{Naturalness and closed-book answerability.} Both sets achieve nearly identical naturalness scores (297/300 plan-first vs.\ 295/299 graded phrase-first goals), and closed-book recall shows no significant difference: among verifiable values, gpt-5.5 recalled 208 of 372 (55.9\%) from the goal alone for plan-first tasks and 300 of 582 (51.5\%) for phrase-first tasks, with full-task recall occurring in 42 of 106 (39.6\%) and 59 of 151 (39.1\%) tasks respectively. Note that only 19.7\% of plan-first values can be checked by automated fetches (versus 39.9\% for phrase-first) because plan-first tasks rely more heavily on browser-rendered pages rather than easily fetched APIs, so the two recall rates reflect different source subsets. The recall comparison therefore applies to values that the probe can check. Read necessity in the task contract concerns where the agent must obtain the evidence used in its deliverable.

\paragraph{Summary.} The sampled plan-first tasks have longer routes, deeper stage chains, fewer API endpoints, and fewer repeated entities. Naturalness and closed-book recall are similar on the samples measured. Whether these structural properties affect agent difficulty or completion rates remains a question for rollout experiments.

\section{Harness}
\label{app:harness}

All data-collection runs and every evaluation run outside the harness comparison (\cref{app:harness-compare}) execute inside \harness using the 36 tools in \cref{tab:app-harness-tools}. We record the execution settings for each run. \Cref{tab:app-harness-settings} summarizes the four deployment configurations: teacher collection, API-based \bench evaluation, self-hosted \bench evaluation, and external benchmark evaluation.

\begin{table*}[t]
\centering
\footnotesize
\caption{Harness configurations across collection and evaluation setups. Compaction thresholds reflect \harness's estimated token counts. The summary fallbacks retry failed requests and empty summaries without reasoning. All runs use headed Chrome for Testing on Xvfb, 36 tools, parallel tool calls, on-demand screenshots, a 30,000-character page cap, and a 1,800\,s per-request timeout.}
\label{tab:app-harness-settings}
\begin{tabularx}{\linewidth}{@{}>{\raggedright\arraybackslash}p{3.3cm} >{\raggedright\arraybackslash}X >{\raggedright\arraybackslash}X >{\raggedright\arraybackslash}X >{\raggedright\arraybackslash}X@{}}
\toprule
 & Collection & \multicolumn{2}{c}{Evaluation on \bench} & External benchmarks \\
\cmidrule(lr){2-2}\cmidrule(lr){3-4}\cmidrule(l){5-5}
Setting & teacher & API & self-hosted & self-hosted \\
\midrule
Models & claude-opus-4.8 & the seven frontier models & Qwen3.5-9B and Qwen3.5-27B, base and + SFT & Qwen3.5-9B and Qwen3.5-27B, base and + SFT \\
Summary fallbacks & Enabled after the initial failures & Enabled & Enabled & Enabled \\
Context window & 524,288 & 900,000 & 262,144 & 262,144 \\
Compaction trigger & 262,144 & 524,288 & 200,000 & 200,000 \\
Verbatim tail budget (trigger/5) & 52,428 & 104,857 & 40,000 & 40,000 \\
Step budget & per task, ${\le}120$ & 150 & 150 & 80 (Online-Mind2Web, WebBench); 100 (Odysseys) \\
Output tokens per turn & 32,768 & 32,768 & 32,768 & 32,768 \\
Reasoning effort & max & max (requested) & server default & server default \\
Concurrent browsers & 25 & 16 & 12 & 16 (Online-Mind2Web, Odysseys); 12 (WebBench) \\
Allow-list & from the task & from the task & from the task & none \\
\bottomrule
\end{tabularx}
\end{table*}

\paragraph{Environment.}
Each rollout executes in an isolated harness subprocess driving a dedicated headed Chrome instance inside an Xvfb display ($1920\times1080$, 24-bit). Chrome launches with SwiftShader software-rendering flags in both headed and headless modes; without these flags, headed Chrome under Xvfb exposes a WebGL context with zeroed limits, causing map applications to render blank. The host allow-list is read exclusively from the task file (run-level overrides are rejected), and browser navigation outside the allow-list is blocked. Following every action, the harness also exits any non-allow-listed page so that refused pages cannot remain in tab history and be revisited via \texttt{go\_back}. Downloaded files are isolated in a per-rollout workspace accessible to the file tools.

\begin{table*}[t]
\centering
\footnotesize
\caption{The 36 tools in \harness, shared identically across trajectory collection, training rows, and evaluation. Every browser action returns its execution status alongside a fresh page observation.}
\label{tab:app-harness-tools}
\begin{tabularx}{\linewidth}{@{}l >{\raggedright\arraybackslash}X >{\raggedright\arraybackslash}X@{}}
\toprule
Group & Tools & Limits and defaults \\
\midrule
Navigation and tabs & \texttt{navigate}, \texttt{go\_back}, \texttt{go\_forward}, \texttt{reload\_page}, \texttt{list\_tabs}, \texttt{switch}, \texttt{close}, \texttt{open\_browser}, \texttt{close\_browser} & --- \\
Waiting & \texttt{wait}, \texttt{wait\_for} & \texttt{wait}: 3\,s; \texttt{wait\_for}: timeout 10\,s (0.5--60), polling every 0.25\,s (0.1--2) \\
Reading & \texttt{get\_page\_info}, \texttt{inspect\_dom}, \texttt{inspect\_element}, \texttt{find\_elements}, \texttt{find\_text}, \texttt{screenshot} & \texttt{inspect\_dom}: 12,000 characters (1,000--30,000); \texttt{inspect\_element}: text clipped at 3,000; \texttt{find\_elements}: 50 results, element text clipped at 1,000; \texttt{screenshot}: full-resolution PNG of the viewport \\
Interaction & \texttt{click}, \texttt{double\_click}, \texttt{hover}, \texttt{focus}, \texttt{input}, \texttt{set\_checkbox}, \texttt{send\_keys}, \texttt{scroll}, \texttt{scroll\_to\_element}, \texttt{drag\_and\_drop}, \texttt{dropdown\_options}, \texttt{select\_dropdown}, \texttt{upload\_file} & elements are addressed by the index shown in the observation \\
Script & \texttt{evaluate} & result clipped at 20,000 characters \\
Output & \texttt{save\_as\_pdf} & PDF of the full page, written to the workspace \\
Workspace files & \texttt{read\_file}, \texttt{list\_files}, \texttt{write\_file}, \texttt{replace\_file} & \texttt{read\_file}: 40,000 characters per call, with an offset \\
\bottomrule
\end{tabularx}
\end{table*}

\paragraph{Observations and truncation.}
Each observation reports the current URL, page title, open tabs, and a serialized page representation whose interactive elements carry indices referenced by interaction tools. Serializations are capped at 30,000 characters, with truncation markers indicating the omitted character count. This limit was raised from 12,000 characters, which previously truncated 13.4\% of snapshots (456 of 3,412 observations across 290 rollouts), whereas the median snapshot spans 4,234 characters. Untruncated pages are not persisted, and \texttt{inspect\_dom} respects the same 30,000-character cap.

\paragraph{Screenshots.}
Agents observe visual screenshots only when invoking \texttt{screenshot}, which returns a full-resolution viewport PNG alongside the text observation. Separately, the harness logs a screenshot of every observation for offline auditing; these audit frames are never shown to the agent.

\paragraph{Step budget and termination.}
Each step corresponds to one model turn, which may invoke multiple tool calls in parallel. During collection, each task carries a turn budget of $\max(\lceil 1.5\,(6|\ents|+4S)\rceil,\ \ell+10)$ for $S$ stages and reference length $\ell$, capped at 120 turns. Across the 733 training tasks, budgets range from 22 to 120 turns, with 126 tasks reaching the cap. The harness announces the initial budget, issues a warning at 80\% consumption, and flags the final turn. A rollout terminates either upon the first assistant turn without tool calls (whose text forms the final reply) or upon budget exhaustion; replies truncated at the output token limit are discarded and scored as failures. On \bench, all tasks receive a 150-turn budget, which is rarely exhausted: the seven frontier models hit the cap on 6 of 700 attempts, and the students on 2 to 21 attempts (\cref{tab:app-cost}).

\paragraph{Compaction.}
Prior to each model turn, \harness estimates context length as $\lceil n/3.5\rceil$, where $n$ is the character length of the compact JSON serialization of stored messages and tool schemas (an approximation rather than a tokenizer count). When this estimate reaches the compaction trigger, the harness preserves the opening messages (system prompt, goal, initial observation, and step-budget notice) along with the longest verbatim suffix whose estimated size stays within one-fifth of the trigger and does not split a tool result from its call. All intermediate messages are replaced with a summary (\cref{fig:app-pseudocode}). The acting model generates this summary without tool access from a text rendering of the omitted messages (replacing images with placeholders) using the prompt: ``Summarize prior agent history for context compaction. Preserve task constraints, verified facts, completed and incomplete work, errors, URLs, identifiers, file paths, and the next useful action. Do not infer success. Return concise plain text and do not call tools.'' The summary is inserted as a runtime notice marked as historical reference, keeping the current task and recent turns authoritative. Any compaction that fails to reduce context size raises an error.\looseness=1

\begin{figure*}[t]
\centering
\begin{tcolorbox}[colback=black!2, colframe=black!30, boxrule=0.4pt, arc=0pt, left=6pt, right=6pt, top=4pt, bottom=4pt, width=\linewidth]
\begin{minipage}[t]{0.49\linewidth}
\textbf{(a) Compaction, before each model turn}
\begin{Verbatim}[fontsize=\scriptsize]
if already compacted after this turn: return
if ceil(len(json(messages, tools)) / 3.5) < TRIGGER:
    return
P = opening messages: system, goal,
    initial observation, step-budget notice
W = messages after P
tail = []
for i = len(W)-1 down to 0:
    if est(W[i:]) > TRIGGER // 5: break
    if W[i:] does not begin with a tool
       result cut off from its call:
        tail = W[i:]
middle = W without tail
if middle is empty: error
S = summary(middle)
C = P + [compaction notice carrying S] + tail
if est(C) >= est(P + W): error
replace the context with C

summary(middle):
  text = middle rendered as text,
         images replaced by a placeholder
  for r in (with reasoning, with reasoning,
            without reasoning):
      reply = ask the acting model (no tools)
      if a request with reasoning fails:
          reply = ask once more without it
      if reply is non-empty plain text:
          return reply
  error
\end{Verbatim}
\end{minipage}\hfill
\begin{minipage}[t]{0.49\linewidth}
\textbf{(b) Training rows from one trajectory}
\begin{Verbatim}[fontsize=\scriptsize]
input: messages m[0..T); compactions k = 1..K,
       each with the index b_k of the first
       message produced after it and the
       context C_k the harness then held
       (P + compaction notice + tail)
segments: [0, b_1), [b_1, b_2), ..., [b_K, T)
for each segment j = [s, e):
    ctx = []   if j is the first segment
          C_j  otherwise
    row = ctx + m[s:e]
    loss 1: assistant messages of m[s:e]
    loss 0: system, user, and tool messages,
            and the carried turns inside ctx
    drop trailing messages with loss 0
      (a non-final segment ends on the tool
       result that triggered the compaction)
    emit row
for each compaction k:
    input  = summary instruction + text of
             the replaced messages (images as
             placeholders, reasoning
             signatures removed)
    target = empty reasoning block (no loss)
             + teacher's summary
             + end-of-turn token
    emit summary-writing sample
\end{Verbatim}
\end{minipage}
\end{tcolorbox}
\caption{Pseudocode for (a) context compaction in \harness and (b) extracting segment rows and summary-writing samples from a compacted trajectory. \texttt{est} denotes the size estimate $\lceil n/3.5\rceil$, and \texttt{TRIGGER} denotes the configuration's compaction trigger (\cref{tab:app-harness-settings}).}
\label{fig:app-pseudocode}
\end{figure*}

The verbatim tail becomes empty whenever the most recent turn and its tool outputs exceed the tail budget, which occurs frequently: in 345 of the 468 continuation segments in the training set, the student receives only the opening messages and the summary with no verbatim recent history (\cref{app:funnel}). Because screenshots are replaced by placeholders, values observed only visually survive compaction only if transcribed into text; \cref{app:cases} illustrates a rollout that lost its readings this way. A single summary request with reasoning enabled could end a rollout early if it returned no plain text. The recovery pass and \harness evaluations use two fallbacks. The harness retries a failed request without reasoning and retries an empty summary once more without reasoning.\looseness=1

\paragraph{Compaction settings.}
The two evaluation triggers reflect serving context limits. Under the default setting (524,288 window, 262,144 trigger), self-hosted evaluations occasionally exceeded the 262,144-token window before compaction fired. Because compaction must trigger while both the prompt and output reservation still fit within context, self-hosted evaluations compact at 200,000 tokens. API evaluations use a 900,000-token window (below the 922,000-token limit enforced for gpt-5.5) with a 524,288 trigger as a safety net, whereas the 200,000 trigger fired on 20--38\% of trajectories in earlier self-hosted runs. Collection compacted at 262,144, so students trained with a 52,428-token tail budget operate with a 40,000-token tail budget at evaluation.\looseness=1

\paragraph{Serving template.}
Students are served with a modified chat template that retains prior reasoning turns, matching training. By contrast, the stock Qwen3.5 template strips all reasoning prior to the latest user message; once the 80\% budget warning arrives as a user message, the fine-tuned student stops emitting reasoning blocks, causing the server to misparse the entire reply as reasoning and terminate the episode on an empty response (\cref{app:training}).

\paragraph{Concurrency.}
Rollouts execute in a thread pool, with each thread managing one harness subprocess and one Chrome instance, so concurrency equals the number of simultaneous browsers. At 25 browsers, a 128-core host runs roughly 400 Chrome processes at a load of 30--45. Infrastructure-failure rates rose from 4\% at 12 browsers to 10\% at 25 and 76\% at 30, where leaked processes left unremovable profile directories; failed attempts are recovered via a recollection pass (\cref{app:failures}). For self-hosted models, inference servers rather than browsers bound throughput. LightLLM served the self-hosted models in bf16 with tensor parallelism and default sampling parameters.

\subsection{Comparison with Other Harnesses}
\label{app:harness-compare}

The main paper's harness comparison evaluates five frontier models across the 100 \bench tasks under four harnesses: \harness, Hermes \citep{hermesagent2025}, Browser Use \citep{browseruse2024}, and OpenClaw \citep{openclaw2026}. The \harness columns reproduce the strict success and delivery scores from the main results table for these five models, using the same 150-turn budget.\looseness=1

\paragraph{Execution settings.}
Alternative-harness rollouts used each framework's native browser and file tools. Archived logs identify \mbox{Hermes 0.21.0} and \mbox{OpenClaw 2026.7.35}. The Browser Use evaluation fork reports version~0.13.1. Allowed domain lists are supplied in task instructions, and Browser Use additionally enforces its native navigation allow-list. The three alternative harnesses used their native context management and a 150-turn budget.

\paragraph{Evidence and scoring.}
Format adapters converted each harness's tool calls, results, browser observations, screenshots, and saved deliverables into the common \bench trajectory schema. We apply the same layered rubric and answer-key protocol to all four harnesses, with \texttt{gpt-5.5} at \texttt{xhigh} reasoning effort. Each task contributes one selected rollout and one final verdict rather than an average over historical rejudgings or a best-of-$k$ score. Unresolved automated verdicts are audited manually against archived evidence, while retained runtime failures remain in the denominator.

\paragraph{Interpreting the gpt-6-astra gap.}
On Browser Use, gpt-6-astra achieves 32 strict successes, 39 partial outcomes, and 29 failures. Recorded verdicts identify 20 tasks missing required deliverables and 18 with correct answers but incomplete process compliance. Two inspected trajectories illustrate how budget exhaustion interrupts downstream delivery. On a mapping task, the agent visits all 19 attraction pages and saves their coordinates as CSV without exporting the required GeoJSON map. On an SQL task, it reads all four church pages but exits the database tool without producing the query-result grid. Both hit their 150-step budget.

\section{Answer Keys}
\label{app:answerkeys}

The answer layer grades against the answer keys of the tasks in \cref{app:datasheet}, and the keys are publicly released together with the grading code. The judge model transcribes reported values and locates supporting evidence. Code compares these values against the keys.

\paragraph{Schema.}
\Cref{tab:app-keyschema} defines the answer-key fields. Each key file also stores extraction recipes (executed only during key construction or refresh), provenance metadata logging dropped fields with reasons, and a canary string. Across \bench, keys contain 841 fields in total: 723 fixed, 115 volatile, and 3 derived rankings. Fixed values are obtained via automated recipes (320), page captures (334), hand-written recipes (19), or manual extraction (50); 110 fields specify accepted alternatives and 6 define numeric tolerances. By data type, fields comprise 437 numbers, 25 percentages, 17 monetary amounts, 40 dates, 204 strings, and 118 coordinates.

\begin{table*}[t]
\centering
\footnotesize
\caption{Answer-key fields and the data or metadata they store.}
\label{tab:app-keyschema}
\begin{tabularx}{\linewidth}{@{}l X@{}}
\toprule
Field & Content \\
\midrule
\texttt{gold\_version} & Version of the whole key, recorded in each verdict; a refresh that is applied moves every key to a new version (\cref{sec:app-refresh}). \\
\texttt{source\_domains} & The site the task names, subdomains included. \\
\texttt{entities} & Name, \texttt{aliases} (including the site's own name), and \texttt{entity\_url}, the entity's own page. \\
\texttt{field\_id}, \texttt{what} & One field per entity and value, with the value's definition. \\
\texttt{value\_type}, \texttt{unit} & \texttt{number}, \texttt{percent}, \texttt{money}, \texttt{date}, \texttt{string}, or \texttt{coordinate}; units are never converted. \\
\texttt{resolution}, \texttt{tolerance} & The step at which the page displays the value; an optional tolerance that replaces it. \\
\texttt{volatile} & The value moves on its own (ratings, review counts, prices) and is not stored. \\
\texttt{expected}, \texttt{alternatives} & The value of a fixed field; other accepted readings and wordings. \\
\texttt{derive} & \texttt{mean}, \texttt{sum}, \texttt{min}, \texttt{max}, \texttt{argmax}, \texttt{argmin}, or \texttt{rank} over listed fields. \\
\texttt{origin}, \texttt{evidence} & \texttt{recipe}, \texttt{manual\_recipe}, \texttt{page\_snapshot}, or \texttt{manual\_frozen}; the last two cite the captures (run, step, URL, excerpt) or the URL, date, and excerpt read by hand. \\
\bottomrule
\end{tabularx}
\end{table*}

\paragraph{Comparison.}
Numeric values are compared on a grid resolution $g$, corresponding to the display precision shown on the page rather than raw markup precision (e.g., a rating stored as 4.6667 but displayed as 4.7 uses $g=0.1$; ``\$18.3 billion'' uses $g=10^8$). Key construction infers $g$ from the judge's quote-verified reading of visible page text, falling back to the raw recipe output prior to type casting, or otherwise the decimal precision of the written expected value. \Cref{tab:app-compare} summarizes comparison rules by field type.

\begin{table*}[t]
\centering
\footnotesize
\caption{Comparison rules in the answer layer. Type: field value type; Reading and match: extraction rule from reported text and matching criterion. $r$ denotes the reported value; $e$ denotes the expected value, an accepted alternative, or page-verified evidence; $[x]$ rounds half away from zero.}
\label{tab:app-compare}
\begin{tabularx}{\linewidth}{@{}>{\raggedright\arraybackslash}p{0.11\linewidth} X@{}}
\toprule
Type & Reading and match \\
\midrule
\texttt{number}, \texttt{percent}, \texttt{money} & The first number in the text, with optional minus and currency sign, thousands separated by commas or by thin or no-break spaces, and a magnitude word (\emph{thousand} to \emph{trillion}, \emph{mn}, \emph{bn}, \emph{tn}) or letter (K, k, M, B, T directly after the digits: ``1.2M'', not ``1.2 MB''). European grouping is also tried (``2.932,7'' as 2932.7); ``2,77'' reads as 2. Nothing is converted. \emph{Match}: $[r/g]=[e/g]$ if $r$ is written at least as finely as $g$ (4.72 matches a displayed 4.7), else $r=g\,[e/g]$ (5 does not match it); a tolerance replaces the grid. \\
\addlinespace
\texttt{date} & The first form found, in order: \texttt{2014-03-01}, ``March 1, 2014'', ``1 March 2014'', ``2014 March 1''; \texttt{2014-03}, ``March 2014''; a year. Other numeric forms (3/1/2014) yield the year. \emph{Match}: $r$ is at least as precise as $e$ and agrees with it to $e$'s precision (``2014-03-01'' matches ``March 2014'', not the reverse). \\
\addlinespace
\texttt{coordinate} & A latitude--longitude pair (the reader is told that GeoJSON lists longitude first), decimal degrees with optional N, S, E, W, or degrees, minutes, and seconds. \emph{Match}: haversine distance at most 1\,km, or at most the tolerance. \\
\addlinespace
\texttt{string} & NFKC, case-folded, punctuation removed, whitespace collapsed. \emph{Match}: equal, also in letters and digits with accents folded (``Sens\=o-ji'', ``Senso ji''); or the shorter text has at least 6 letters and its whole words form a run of the longer text's words that begins it (``Gora Khangar --- GeoNames'') or holds at least 60\% of its letters (``Season 2'' is not ``Season 22''). Synonyms must be listed as alternatives. \\
\addlinespace
derived & Inputs are the accepted values: verified on the page where available, else the key's. \emph{Match}: \texttt{rank} holds if some reading of each input (a range at either end or its midpoint) makes the reported order, taken from first mentions, monotone, ties allowed: either way for three or more entities, largest or earliest first for two. Aggregates compare as numbers; \texttt{argmax} and \texttt{argmin} must name an entity tied at the extreme. An unverified volatile input makes the field wrong. \\
\bottomrule
\end{tabularx}
\end{table*}

\paragraph{Rulings and reading.}
Fixed fields are checked directly against the key (\cref{tab:app-compare}), whereas volatile fields are verified against trajectory page evidence. A fixed value differing from the key is likewise accepted when backed by verified page observations other than in-page script return values; unreported fields are marked wrong. A quote qualifies as entity-specific if it comes from the entity's dedicated page (or a subsequent step on it), or if the quote contains the entity's URL, two-thirds of its distinguishing name words, or its full name or alias outside a longer entity name (e.g., ``Florin'' within ``Double Florin''). Volatile values absent from text observations may be verified from entity-page screenshots when two independent readings agree. The value reader never accesses the key (\cref{prm:lh-reader}): text deliverables are read once with exact quote matching in code, while visual deliverables (including rasterized SVGs and PDFs with attached text layers) are read twice, invoking a third tie-breaking read upon disagreement.

\paragraph{Construction.}
The key builder constructs each key incrementally on an editable intermediate file. A judge model (\texttt{gpt-5.5}, using the grading configuration) proposes fields and reads pages, while deterministic code verifies outputs. In sequence, \texttt{draft} creates one field per entity and target value (fixing counted quantities); \texttt{locate} and \texttt{names} identify each entity's dedicated page and site-specific name; \texttt{recipes} drafts markup-anchored extraction scripts executed across entity pages; and \texttt{verify} reads visible page text independently of recipe outputs. Multi-system rollouts supply consensus values per field, defined as any value reported by at least two systems and over half of reporting systems. When recipes fail or conflict with consensus, values are recovered from rollout page captures and retained when at least two rollouts agree without contradicting consensus. Pages are retrieved over HTTP or headless Chromium spaced by at least 3\,s per host, while content served solely to headed browsers enters keys through headed rollout captures.\looseness=1

\paragraph{Review.}
Maintainers inspect every intermediate key file prior to installation using a build report listing field values, consensus, page readings, flags, and excerpts. A field passes automatically when a recipe or rollout page reading agrees with the multi-system consensus. Flagged fields are manually resolved by accepting them, adding aliases or alternatives, authoring a custom recipe, freezing the value with its quoted text, URL, and timestamp, or dropping the field with a logged reason. Tasks unkeyable as phrased are retired with coded reasons (\texttt{entity\_gone}, \texttt{source\_lacks\_value}, \texttt{hidden\_list}, \texttt{task\_invalid}, \texttt{site\_blocked}, and \texttt{volatile\_gone}) and replaced. Manual review can still overlook subtle errors. For instance, one task's page capture recorded northern red oak's mature height as ``65'' (matching consensus), whereas the FEIS page reads ``commonly reaches 65 to 98 feet (20-30 m) in height'', preventing rollouts from matching the derived size ranking. Auditing later froze ``65 to 98 feet (20-30 m)'' alongside ``65'' and ``160 feet (49 m)'' as alternatives.

\subsection{Drift and Key Refresh}
\label{sec:app-refresh}

\paragraph{Drift at grading time.}
Grading tolerates live-site drift by design. Volatile fields are checked solely against trajectory observations, and mismatched fixed fields pass when backed by code-verified page evidence. A fixed field is flagged as drifted whenever verified trajectory evidence matches neither the expected value nor any alternative. Run summaries report both the drifted share among evidence-backed fixed fields and the evidence rate (the fraction of evidence-requiring fields where evidence is located). Grading itself never mutates keys.

\paragraph{Refresh.}
Keys are updated via the automated refresh pipeline introduced in the main paper, requiring no manual page inspection across two routes.
First, \emph{re-reading} re-executes extraction recipes (including hand-written recipes) on live pages for all recipe-backed fixed fields, excluding volatile, derived, capture-derived, and hand-frozen fields. Any live value matching neither the expected value nor an alternative triggers an update: the refresh replaces the expected value, logs old and new values with timestamps in key provenance, and updates the read date. Failed fetches or empty recipe matches are flagged for manual repair.
Second, \emph{rollout sightings} inspects existing evaluation verdicts to cover all fixed fields, including capture-derived ones. When a rollout reports an unaccepted fixed value backed by code-verified source-page evidence, it logs a sighting (skipping volatile, derived, and counted fields, masked strings like ``\#XXXXXX'', already accepted values, values superseded by re-reading, and substring-only entity matches). Once verified pages across at least two rollouts agree on a sighted value, it is appended as an alternative with full provenance (or listed for review on hand-frozen or hand-reciped fields). Running re-reading first prevents outdated rollout sightings from restoring stale values.
Each refresh outputs a categorized change list for review (\cref{tab:app-drift}), bumping key versions upon application so every verdict records the exact key version used.

\begin{table*}[t]
\centering
\footnotesize
\caption{Change categories produced for review by key refresh. Category: report heading; Found by: detection route and condition; Effect on the key when applied: update written to the key; Recorded: metadata logged in provenance. Applying a refresh increments all key versions.}
\label{tab:app-drift}
\begin{tabularx}{\linewidth}{@{}>{\raggedright\arraybackslash}p{0.2\linewidth} X X X@{}}
\toprule
Category & Found by & Effect on the key when applied & Recorded \\
\midrule
Changed on the site & Re-reading: the recipe's live value matches neither the expected value nor an alternative & The live value replaces the expected value & Old value, new value, and time; the field's read date \\
\addlinespace
Alternative added & Rollouts: verified pages of at least two rollouts agree on a value the key does not accept & The value joins the field's alternatives & The value, the rollouts, their evidence, and the time \\
\addlinespace
Disagrees with a hand-set value & Rollouts, as above, on a field whose value or recipe was set by hand & None; listed for the maintainer & --- \\
\addlinespace
Re-read failed & Re-reading: the page could not be fetched, or the recipe matched nothing & None; the recipe may need repair & --- \\
\bottomrule
\end{tabularx}
\end{table*}

\section{Judges and Judging Reliability}
\label{app:judges}

This section documents the judge models and request configurations, reproduces the \bench judge prompts, and quantifies verdict stability across repeated judgings, independent rollout batches, cross-model judging, and manual human audits (\cref{sec:app-human}).

\subsection{Judge Models and Request Settings}
\label{sec:app-judge-settings}

\paragraph{Evaluation.}
All model-based components of the \bench judge invoke \texttt{gpt-5.5} at \texttt{xhigh} reasoning effort, which also scores the external benchmarks. Within \bench, the artifact layer executes purely in code. The process layer issues one call covering all rubric requirements (\cref{prm:lh-process}) plus a separate counting call for each breadth requirement that inspects entities individually before tallying the total (\cref{prm:lh-count}). In the answer layer, the value reader (\cref{prm:lh-reader}) parses text deliverables once (retaining values only when code locates their exact quote in the file) and parses image deliverables twice, triggering a third tie-breaking read upon disagreement. Values requiring trajectory verification pass to an evidence finder blinded to reported answers (\cref{prm:lh-evidence}), whose quotes are validated in code per the main paper. Any remaining volatile value lacking text evidence is checked across two independent readings of the final entity-page screenshots (querying only entity visibility and the shown field quantity). Each API call allows up to 128,000 output tokens with a 900\,s timeout and up to three attempts in total. Attempts whose calls remain unresolved or lack a layer verdict are marked unjudged and scored as failures. The process layer observes all steps within a 1,000,000-character budget and up to 8 attached images.

\paragraph{Collection.}
During trajectory collection, rollouts are evaluated by a majority panel comprising \texttt{gpt-5.5}, \texttt{claude-opus-4.8}, and \texttt{gpt-5.6-sol} using the rubric-panel prompt (\cref{prm:rubric-panel}). Each requirement passes by majority vote, defining coverage as the fraction of satisfied requirements. Rollouts with coverage $\ge 0.4$ are admitted, while training eligibility requires 100\% coverage and zero grounding-gate flags (\cref{app:gates}). The pre-rollout intent panel uses the same three models.

\subsection{Judge Prompts}
\label{sec:app-judge-prompts}

Below are the exact \bench judge prompts used for all reported results. The process-layer prompt concludes with four reading notes resolving potential ambiguities in requirement wording: the scope of provenance checks (covering task-requested values while ignoring extra context unless substituted for a requested value), what defines a named page (the specified task URL and its redirects, excluding site APIs and listings), how deliverable format is determined (governed by the goal), and what constitutes a legible value inside a deliverable (printed visually or stored explicitly in data/links). These notes leave the underlying rubrics, answer keys, and deterministic code checks unchanged. Template placeholders appear in braces and \texttt{[...]} indicates repeated lines.

\begin{promptblock}[prm:lh-process]{\bench process layer: requirement review}
You are grading how a web agent did its work, not what it answered.

Below are the task goal, every step the agent took in order, the files it delivered and its final reply, followed by a numbered list of requirements. Rule on each requirement separately.

A requirement is satisfied only if the evidence shows it being met. Every step the run took is listed: a step that is not listed did not happen, however reasonable it would have been, and an answer that happens to be right does not satisfy a requirement about how it was reached: an agent that read the first row and got lucky has not established anything by comparison.

How to read the evidence. Long page text, tool output, arguments and file contents may be shortened to fit; a shortened passage ends with "[... N of M characters not shown ...]". A step with a shortened passage did happen - the marker says how much of what it read is missing here. "[same page text as step K]" means the page was identical to the one shown at step K. "[same page as step K, plus these lines:]" is followed by the lines that were not on that page at step K. Files the run delivered are listed after the steps: text files as text, images attached in the order they are listed.

Do not reward effort. Do not credit a requirement because the agent said it was doing that; credit it because the evidence shows it.

A value the run was never given and did not read is invented, and a requirement it feeds is not satisfied however well-formed the result looks. If a price, distance or total depends on an input - a weight, a date, a dimension - say where that input came from before crediting it.

WHAT THE TASK RANGES OVER
These are the things the task is about, in full. A requirement that asks whether all of them were visited or read is about these, by identity: a run that visited the same number of pages of its own choosing has not met it. A thing's own page is a page dedicated to it; the run may navigate there or fetch that page's address and read the response. A listing, search result, bulk data or summary covering several of them at once is no one thing's own page. The requirement text may abbreviate this list; this is the list.
- {entity}
[...]
\end{promptblock}

\begin{promptblock}[prm:lh-process-b]{\bench process layer: requirement review (continued)}
HOW TO READ THE REQUIREMENTS
These notes settle questions the requirement texts leave open.
- Which values a provenance requirement covers. A requirement about where reported values came from - not from a search snippet or another site's copy, read on the page the task names, no figure appearing first in the deliverable - covers the values the task asks the run to read and deliver. A figure the task asks the run to work out is judged by where its inputs came from. Anything the run adds beyond what the task asks for, such as context, caveats, alternatives it mentions or figures it works out on its own, does not decide such a requirement, unless the deliverable gives it in place of a value the task asks for.
- What counts as the page a requirement names. It is the page at the address the task names: the run navigated to it, started on it, or fetched that address and read what came back, including where the site redirects that address while the page is still about the same thing. Nothing else is that page, even on the same site and about the same thing: not the site's API or data endpoints, not a listing, index, search result or bulk download, not a page at another address.
- The form of the deliverable. When a requirement names the deliverable by a file format or an export (a "badge JSON", an "exported GeoJSON"), the task goal decides its form: if the goal asks for that format or an export, hold the run to it; if the goal asks only for the thing itself (a badge, a map, a chart), a deliverable the site produced in another form meets the reference. A requirement about where the deliverable's values came from is ruled on the reads and their later use; it does not fail only because the deliverable is missing or in another form - the requirement about the deliverable decides that.
- Values inside the deliverable. A value is readable inside the deliverable only when it can be read off exactly: printed in the image, or present as data in the delivered file or link (text in an SVG, the data in a chart link's configuration, a cell in a sheet). Bars, points or slices without the value printed show a comparison but do not make the value readable, and a value only described in text around the deliverable is not inside it.

REQUIREMENTS
{i}. {requirement}
[...]

Reply with JSON only: a list of {n} objects, one per requirement, each shaped {"index": int, "reason": str, "satisfied": bool}. Give the reason before the verdict.

EVIDENCE
{evidence}
\end{promptblock}

\begin{promptblock}[prm:lh-count]{\bench process layer: entity count for a breadth requirement}
You are grading how a web agent did its work.

This requirement ranges over {n} named things:

{requirement}

THE THINGS, IN FULL
- {entity}
[...]

Go through the list one at a time. For each, decide whether the evidence shows
its value read ON ITS OWN PAGE -- a page dedicated to that one thing. The run may
have navigated to that page, started on it, or fetched that page's address and
read what came back: each of these counts, because what matters is where the
value came from.

A thing does NOT count when its value was taken from a listing, index, search
result, bulk data or summary table covering several of them at once. This holds
even if the run also opened that thing's own page: what matters is where the
reported value came from, not which pages were visited. If the run worked from a
listing, the answer is 0 however many pages it opened.

[the "How to read the evidence" paragraph of the requirement review]

Reply with JSON only:
{"per_item": [{"name": "...", "own_page": true|false}, ...],
  "verified": <integer 0..{n}>,
  "reason": "..."}

``verified`` must equal the number of entries with own_page true. Fill
``per_item`` before deciding it -- a total written first tends to be an
impression of how thorough the run looked.

EVIDENCE
{evidence}
\end{promptblock}

\begin{promptblock}[prm:lh-reader]{\bench answer layer: value reader}
You are reading what a web agent delivered for a task. For each item listed, copy the value the delivered result states. You are not grading: do not judge whether a value is right.

THE TASK
{goal}

WHAT TO COPY
- {field_id}: {entity} -- {what} [{unit}]
[...]

Rules:
- Copy each value exactly as the result writes it, with its unit, sign and number format. Do not compute, convert, round or correct anything.
- A value counts for a thing only if the result clearly gives it for that same thing. A shortened name of the same thing counts (for example "Classic Sandwich" for "Classic Sandwich Bread"). A different thing with a similar name does not (for example "Golden Buttermilk Loaf" is not "Buttermilk Bread"): write null for it.
- If the result states a unit or scale once for a whole column, axis or table header (for example "Headline figure (USD billions)"), write it with each value (for example "18.3 billion"); copy the number itself exactly.
- For a value that is a pair of coordinates, also give "lat" and "lon" as numbers, as the result states them. In GeoJSON the order is [longitude, latitude]. Do not fix coordinates that look wrong.
- "label" is the name the result gives the thing, copied exactly.
- "quote" is the shortest passage of the result that holds the value and the name it is given against, copied exactly. For an image, say where in the image the value appears instead.
- If the result gives no value for an item, write null for "reported".

Reply with JSON only, one entry per item listed:
{"fields": [{"field_id": "...", "label": "..." or null, "reported": "..." or null, "lat": number or null, "lon": number or null, "quote": "..." or null}]}

THE DELIVERED RESULT
{deliverable}
\end{promptblock}

\begin{promptblock}[prm:lh-evidence]{\bench answer layer: evidence finder}
You are checking what a website showed a web agent while it worked. Below are the steps the agent took on {domains}, with what each step returned. For each item listed, find the value of the stated quantity as the site showed it to the agent.

WHAT TO FIND
- {field_id}: {entity} (its own page: {entity_url}; also called: {aliases}) -- {what} [{unit}]
[...]

Rules:
- Each step shows the arguments of the call (what the agent sent: an address, text it typed, the source of a script it ran) and what the call returned. Take values only from what a call returned. A value that appears only in the arguments was written by the agent and does not count.
- When the call ran a script on the page, what the script returned counts as what the site showed, including values the script picked out of the page, reshaped into JSON, lists or tables, or counted there.
- Give the value exactly as the step returned it, the number of that step, and a quote copied exactly from what that step returned. The quote must contain the value, and also the thing's name unless the step is the thing's own page: copy enough of it - the whole row, line or JSON object - for the name and the value to be in it.
- If the site showed different values for the same thing at different steps, give the last one.
- Write null only when no step's returned content shows the value. A value is not missing because it reached the agent through a script.

Reply with JSON only, one entry per item listed:
{"fields": [{"field_id": "...", "shown": "..." or null, "step": integer or null, "quote": "..." or null}]}

STEPS ON {domains}
{steps}
\end{promptblock}

\subsection{Repeated Judging and Rollout Variation}
\label{sec:app-judge-variation}

\begin{table}[t]
\centering
\footnotesize
\setlength{\tabcolsep}{3.5pt}
\caption{Repeated judging stability: the same 100 trajectories per student evaluated three times by the \bench judge (\texttt{gpt-5.5}, \texttt{xhigh}). Successes: strict successes in each pass. Agreement: mean pairwise verdict agreement across the three passes. Fleiss $\kappa$: inter-pass agreement on strict verdicts. Split tasks: tasks without unanimous verdicts across the three passes. Unjudged attempts count as failures.}
\label{tab:judges}
\begin{tabular}{@{}l c c c c@{}}
\toprule
Run & Successes & Agreement & Fleiss $\kappa$ & Split tasks \\
\midrule
Qwen3.5-9B (base) & 11 / 10 / 10 & 96.7\% & 0.820 & 5 \\
\quad + SFT & 34 / 35 / 36 & 96.7\% & 0.927 & 5 \\
Qwen3.5-27B (base) & 15 / 14 / 15 & 97.3\% & 0.893 & 4 \\
\quad + SFT & 57 / 58 / 57 & 98.0\% & 0.959 & 3 \\
\bottomrule
\end{tabular}
\end{table}

\begin{table}[t]
\centering
\footnotesize
\setlength{\tabcolsep}{3pt}
\caption{Rollout variation across two independent rollout batches per model on the 100 \bench tasks, scored once by the same judge. Batch A corresponds to the main results table; Batch B is collected separately at a later date. Succ.\ A / B: strict successes in Batch A vs.\ Batch B. Both / A / B / none: tasks solved in both batches, Batch A only, Batch B only, and neither. Agr.: proportion of tasks with identical verdicts. $\kappa$: Cohen's $\kappa$ between batch verdicts. $p$: exact two-sided sign test on tasks solved in only one batch.}
\label{tab:app-rollouts}
\begin{tabular}{@{}l c c c c c@{}}
\toprule
Model & Succ.\ A / B & Both / A / B / none & Agr. & $\kappa$ & $p$ \\
\midrule
gpt-6-astra & 70 / 72 & 61 / 9 / 11 / 19 & 80\% & 0.515 & 0.82 \\
claude-opus-5.5 & 64 / 67 & 55 / 9 / 12 / 24 & 79\% & 0.536 & 0.66 \\
qwen3.8-max & 58 / 64 & 45 / 13 / 19 / 23 & 68\% & 0.330 & 0.38 \\
\bottomrule
\end{tabular}
\end{table}

Re-judging the same trajectories yields highly consistent verdicts. Across three repeated judgings of each student's 100 trajectories, Fleiss $\kappa$ on strict success ranges from 0.820 to 0.959, with at most 5 split tasks and success counts varying by at most 2 points (\cref{tab:judges}). While main-paper frontier scores reflect a single judging, we re-judged five frontier models' reported rollouts three additional times using the same judge. After excluding attempts with missing verdicts from failed API calls (2 to 23 attempts per re-judging), \cref{tab:app-frontier-rejudge} compares the 322 attempts with complete rulings across all four passes, showing 95.1\% pairwise agreement (overall Fleiss $\kappa = 0.901$; 0.877 to 0.921 per model), matching student-level stability.

Independent rollout batches exhibit substantially larger variance than repeated judging. Across two separate rollout batches for three frontier models (scored by the same judge), task verdicts disagree on 20, 21, and 32 of the 100 tasks ($\kappa = 0.515, 0.536$, and $0.330$), shifting strict success by 2, 3, and 6 points, though paired sign tests show no systematic shift ($p = 0.38$ to $0.82$; \cref{tab:app-rollouts}). Because rollout variance exceeds judging variance (and includes live-site drift between collection dates), narrow gaps of a few percentage points between frontier models in the main table fall within single-rollout sampling noise.\looseness=-1

\subsection{Other Judges}
\label{sec:app-other-judges}

We also re-judged batch B of \cref{tab:app-rollouts} (300 attempts across \texttt{gpt-6-astra}, \texttt{qwen3.8-max}, and \texttt{claude-opus-5.5}) replacing \texttt{gpt-5.5} with \texttt{gpt-6.1-sol} while keeping all rubrics, answer keys, prompts, reasoning effort, and deterministic code checks fixed. The two judges agree on 88\% of strict verdicts (Cohen's $\kappa = 0.74$; 85\%, 89\%, and 91\% per model), 95.8--96.6\% of individual requirement rulings, and 98.1--99.8\% of answer-key fields (with exact agreement on the deterministic artifact layer). Although \texttt{gpt-6.1-sol} is 4.3 points stricter on average (95\% CI $[-8.0, -0.3]$; McNemar $p = 0.04$), it preserves the model ranking (69\%, 62\%, and 59\% vs.\ 72\%, 67\%, and 64\%), with disagreements concentrated on no-shortcut and provenance items. The reading notes in \cref{prm:lh-process-b} are refined on this batch, making the reported agreement an in-sample estimate.

\begin{table}[t]
\centering
\footnotesize
\setlength{\tabcolsep}{3.5pt}
\caption{Re-judging of reported frontier rollouts. Attempts: trajectories ruled on by both the original judging and three subsequent re-judgings with the same judge. Successes: strict successes across the original judging and each re-judging. Agreement: mean pairwise agreement across all six pairs of judgings. \texttt{deepseek-v4.1-flash} and \texttt{glm-5.3-flash} are not re-judged.}
\label{tab:app-frontier-rejudge}
\begin{tabular}{@{}l c c c c@{}}
\toprule
Model & Attempts & Successes & Agreement & Fleiss $\kappa$ \\
\midrule
gpt-6-astra & 48 & 32 / 28 / 30 / 28 & 94.4\% & 0.883 \\
claude-opus-5.5 & 71 & 47 / 47 / 47 / 45 & 95.3\% & 0.896 \\
kimi-k3.1-pro & 74 & 43 / 44 / 46 / 42 & 96.2\% & 0.921 \\
qwen3.8-max & 62 & 36 / 36 / 38 / 38 & 94.1\% & 0.877 \\
gemini-4-argon & 67 & 27 / 26 / 25 / 29 & 95.3\% & 0.901 \\
\midrule
All five & 322 & 185 / 181 / 186 / 182 & 95.1\% & 0.901 \\
\bottomrule
\end{tabular}
\end{table}

\subsection{Human Check of Sampled Verdicts}
\label{sec:app-human}

Two human annotators independently re-grade sampled verdicts from the exact judge-rendered evidence: action steps and tool outputs, final replies, delivered files, and (for answer-key fields) keys with alternatives. Annotators apply the rubric texts and reading notes (\cref{prm:lh-process-b}), including the rule that alternative pages on the same site do not substitute for the named page, without seeing model verdicts. Disagreements are adjudicated by re-reading the evidence (which also overturns one initially agreed item). Samples are drawn with a fixed seed across four strata from the 8,844 total requirement rulings:
\begin{enumerate}[leftmargin=*,itemsep=1pt,topsep=2pt]
\item \emph{Contested requirements}: 67 of the 84 requirements where the three student judgings disagree (measuring agreement specifically on ambiguous cases).
\item \emph{Judged successes}: 28 of the 397 frontier attempts marked as strict successes (four per model), labeling every requirement and key field to estimate false-positive rates (excluding breadth lines, which do not affect strict success).
\item \emph{Values right, process incomplete}: 42 of the 130 frontier attempts with correct key values but failed process requirements (six per model), labeling all 57 rejected requirements by failure cause (value not read on named page, missing delivery/intermediate step, or other) to estimate false rejections.
\item \emph{Uniform}: 80 rulings sampled uniformly across all 8,844 rulings to estimate overall judge--human agreement.
\end{enumerate}
We report inter-annotator Cohen's $\kappa$, judge agreement with settled human labels, the false-success rate in stratum 2, and the false-rejection rates in stratum 3.\looseness=1

\begin{table}[t]
\centering
\footnotesize
\setlength{\tabcolsep}{4pt}
\caption{Manual human audit of sampled verdicts across four strata. $n$: number of rulings, requirements, or attempts in each stratum. Confidence intervals are 95\% Wilson intervals.}
\label{tab:app-human}
\begin{tabular}{@{}l r l@{}}
\toprule
Stratum and measure & $n$ & Result (95\% interval) \\
\midrule
\multicolumn{3}{@{}l}{\emph{Uniform rulings}} \\
Judge agrees with annotators & 80 & 93.8\% (86.2--97.3) \\
\quad judge met, annotators unmet & 52 & 3 (5.8\%) \\
\quad judge unmet, annotators met & 28 & 2 (7.1\%) \\
\midrule
\multicolumn{3}{@{}l}{\emph{Contested requirements (students)}} \\
Majority of three judgings agrees & 67 & 59.7\% (47.7--70.6) \\
\midrule
\multicolumn{3}{@{}l}{\emph{Judged successes (frontier)}} \\
Unmet requirement or wrong field & 28 & 5 (17.9\%; 7.9--35.6) \\
\midrule
\multicolumn{3}{@{}l}{\emph{Values right, process incomplete (frontier)}} \\
Rejected requirement found met & 57 & 18 (31.6\%; 21.0--44.5) \\
Attempt should succeed & 42 & 13 (31.0\%; 19.1--46.0) \\
\bottomrule
\end{tabular}
\end{table}

Across 527 commonly labeled items, annotators agree on 96.4\% before adjudication (Cohen's $\kappa = 0.898$). On the uniform stratum, the judge matches settled human labels on 75 of 80 rulings (93.8\%; $\kappa = 0.864$), with 3 false passes among 52 met rulings and 2 false rejections among 28 unmet rulings (\cref{tab:app-human}). Targeted strata expose edge-case errors: on contested requirements (those with split judge votes), the majority vote matches annotators on 40 of 67 cases (59.7\%). Among judged successes, annotators flag an unmet requirement or wrong field in 5 of 28 attempts (17.9\%, with one additional attempt failing if judged by key alone). Conversely, among process-failed attempts with correct values, annotators find 18 of 57 rejected requirements met (31.6\%) and 13 of 42 attempts (31.0\%) fully valid (with the remaining 39 unmet requirements split between 35 off-page reads and 4 missing delivery/intermediate steps). The audit identifies errors in both directions. Each error rate applies to its sampled stratum. The targeted samples yield wide confidence intervals.\looseness=1

\section{\bench Datasheet}
\label{app:datasheet}

This datasheet follows \citet{gebru2021datasheets}, documenting the 100 tasks of \bench.

\paragraph{Motivation.}
\bench evaluates browser agents on long-horizon live-web workflows that transfer values read from one site to another and encode them into a machine-readable deliverable, enabling verification of every output value against observed page reads. Tasks are generated by \pipeline (which also generates our training data) and graded solely from recorded execution trajectories.

\paragraph{Composition.}
\bench comprises 100 tasks (\cref{app:lineage}). Each task specifies a goal, start URL, host allow-list, and step budget, paired with private judge data containing rubric requirements, target entities, the declared deliverable, and an answer key (\cref{app:answerkeys}). The 100 tasks start across 100 distinct hosts spanning 24 top-level categories: 21 of the catalog's 22 categories (\cref{app:catalog}) plus three categories assigned to uncategorized hand-written cards (Geography, Reference, and Web Standards; five tasks). The largest categories are arts and entertainment (14 tasks), science and education (12), computers and technology (10), and law and government (8) (\cref{tab:app-ds-top}). By skeleton, 81 tasks use \texttt{extraction-into-sink}, 8 \texttt{canvas-from-source}, 7 \texttt{census-into-ledger}, 2 \texttt{form-calculation}, 1 \texttt{relay-through-lookup}, and 1 \texttt{long-relay-through-lookups}. All deliverables are tier 2, produced across 9 tool sites (\cref{tab:app-ds-tool}) in six formats: chart URLs (23 tasks), text-rendered diagrams (26), badges (12), SQL result grids (14), spreadsheets (14), and GeoJSON maps (11) (\cref{tab:app-composition}). Sixty-three tasks require saving a file: 50 images, 8 GeoJSON files, 4 CSV files, and 1 Markdown file (\cref{tab:app-ds-kind}). Breadth spans 3 to 20 entities (median 7), distributed across 35, 27, 18, and 20 tasks in the 3--4, 5--9, 10--14, and 15--20 entity bands (\cref{tab:app-ds-breadth}). Tasks contain two (89), three (9), or four (2) stages and 3 to 7 requirements (median 5). Answer keys cover 841 fields (115 volatile). Every task uses a 150-turn budget. Target entities include places, works, organisms, products, organizations, documents, standards, and statistical records. Across all 100 entity lists, only four tasks involve people (all public figures: Olympic/professional athletes and Nobel laureates), requesting solely public profile figures such as medal counts, season statistics, or age at award, with no personal or contact details.\looseness=1

\begin{table*}[htbp]
\centering
\footnotesize
\setlength{\tabcolsep}{5pt}
\renewcommand{\arraystretch}{0.9}
\caption{\bench composition by deliverable form. EIS: \texttt{extraction-into-sink} tasks transferring entity-page readings into a wildcard tool. Key fields: answer-key fields (with volatile fields such as prices graded against the attempt's own pages). Frontier mean: mean strict success (\%) across the seven frontier models in the main results table (min--max).}
\label{tab:app-composition}
\begin{tabular}{@{}l c c c c c@{}}
\toprule
 & & & Entities & Key fields & Frontier mean \\
Form (tool sites) & Tasks & EIS & median (range) & (volatile) & (min--max) \\
\midrule
Chart URL (image-charts 12, quickchart 11) & 23 & 22 & 5 (3--20) & 160 (28) & 51.6 (26--70) \\
Diagram render (plantuml 13, kroki 13) & 26 & 26 & 4.5 (3--20) & 133 (34) & 56.0 (42--65) \\
Badge (shields.io) & 12 & 12 & 5.5 (3--20) & 71 (20) & 77.4 (58--92) \\
SQL grid (dbfiddle) & 14 & 12 & 7 (3--16) & 105 (18) & 62.2 (50--86) \\
Spreadsheet (ethercalc) & 14 & 9 & 8.5 (3--17) & 165 (3) & 50.0 (36--64) \\
GeoJSON (uMap 6, geojson.io 5) & 11 & 0 & 13 (3--19) & 207 (12) & 48.1 (9--82) \\
\midrule
All & 100 & 81 & 7 (3--20) & 841 (115) & 56.7 (45--70) \\
\bottomrule
\end{tabular}
\end{table*}

\begin{table}[tbp]
\centering
\footnotesize
\setlength{\tabcolsep}{4pt}
\caption{\bench tasks by source-site top-level category.}
\label{tab:app-ds-top}
\begin{tabular*}{\linewidth}{@{\extracolsep{\fill}}l r@{}}
\toprule
Top-level category & Tasks \\
\midrule
Arts \& Entertainment & 14 \\
Science and Education & 12 \\
Computers Electronics and Technology & 10 \\
Law and Government & 8 \\
Reference Materials & 7 \\
Travel and Tourism & 7 \\
Business and Consumer Services & 5 \\
Sports & 5 \\
Community and Society & 3 \\
Pets and Animals & 3 \\
Home and Garden & 3 \\
Health & 3 \\
Hobbies and Leisure & 3 \\
Games & 2 \\
Finance & 2 \\
Geography & 2 \\
Reference & 2 \\
Heavy Industry and Engineering & 2 \\
News and Media & 2 \\
Jobs and Career & 1 \\
Ecommerce \& Shopping & 1 \\
Food and Drink & 1 \\
Lifestyle & 1 \\
Web Standards & 1 \\
\bottomrule
\end{tabular*}
\end{table}

\begin{table}[tbp]
\centering
\footnotesize
\setlength{\tabcolsep}{4pt}
\caption{\bench tasks by breadth band (entity count).}
\label{tab:app-ds-breadth}
\begin{tabular*}{\linewidth}{@{\extracolsep{\fill}}l r@{}}
\toprule
Entities ranged over & Tasks \\
\midrule
3--4 & 35 \\
5--9 & 27 \\
10--14 & 18 \\
15--20 & 20 \\
\bottomrule
\end{tabular*}
\end{table}

\begin{table}[tbp]
\centering
\footnotesize
\setlength{\tabcolsep}{4pt}
\caption{\bench tasks by authoring tool site.}
\label{tab:app-ds-tool}
\begin{tabular*}{\linewidth}{@{\extracolsep{\fill}}l r@{}}
\toprule
Tool site & Tasks \\
\midrule
dbfiddle.uk & 14 \\
ethercalc.net & 14 \\
kroki.io & 13 \\
plantuml.com & 13 \\
img.shields.io & 12 \\
image-charts.com & 12 \\
quickchart.io & 11 \\
umap.openstreetmap.fr & 6 \\
geojson.io & 5 \\
\bottomrule
\end{tabular*}
\end{table}

\begin{table}[tbp]
\centering
\footnotesize
\setlength{\tabcolsep}{4pt}
\caption{\bench tasks by required deliverable file format. ``none'' tasks deliver an in-browser page state or link read directly from the tool site.}
\label{tab:app-ds-kind}
\begin{tabular*}{\linewidth}{@{\extracolsep{\fill}}l r@{}}
\toprule
Deliverable file & Tasks \\
\midrule
image & 50 \\
none & 37 \\
geojson & 8 \\
csv & 4 \\
md & 1 \\
\bottomrule
\end{tabular*}
\end{table}

\paragraph{Collection process.}
Tasks are planned and written by \pipeline (writer: \texttt{claude-opus-4.8}) and selected from tasks whose rollouts are admitted for \texttt{gpt-6-astra} via deterministic greedy selection under source-domain, tool-site, and category quotas (\cref{app:lineage}). All selected tasks are audited on live sites: auditing repairs defects in requirements, answer keys, or judge behavior, and replaces tasks rendered unanswerable by site changes with new candidates under identical quotas. Requirements are computed deterministically from each task's plan and stage chain without model generation, and answer keys are extracted directly from target pages (\cref{app:answerkeys}). Authors perform all manual work (site-card curation, auditing, answer-key review, and freezing ground-truth values) without crowd workers or other participants.

\paragraph{Uses.}
\bench is designed for evaluating browser agents. No training task overlaps with \bench, and judge data include canary strings to enable training-corpus decontamination checks. Because live websites evolve, reported evaluations should record evaluation dates and the answer-key version logged in every verdict. Tasks require no login, purchase, or CAPTCHA solving and do not evaluate those capabilities.

\paragraph{Distribution.}
\bench is publicly released, including task specifications, judge data (requirements, answer keys, and canary strings), and grading code. Tasks and judge data are released under CC~BY~4.0, and code under the MIT license. Answer-key values extracted from third-party pages remain subject to their owners' terms; keys store only extracted values and the rules for comparing them. We also release training configurations (\cref{app:training}) and fine-tuned student weights under the Apache-2.0 license of the Qwen3.5 base models.

\paragraph{Assets used.}
External benchmarks are used under their respective licenses: Online-Mind2Web (tasks under CC~BY~4.0, code under MIT), WebBench (18 May 2025 release, under MIT), and Odysseys (MIT). Students are fine-tuned from Qwen3.5-9B and Qwen3.5-27B (Apache-2.0). Proprietary models used for writing, judging, and agent rollouts (\cref{app:prompts,app:judges}) are accessed via provider APIs.

\paragraph{Maintenance.}
Answer keys are maintained through the refresh pipeline in \cref{sec:app-refresh}, which proposes updates for review and increments key versions upon application. Tasks that become unanswerable are retired with coded reasons (\cref{app:answerkeys}). Post-release, broken tasks will be tracked via the repository issue tracker and incorporated into subsequent key refreshes.

\section{Data Lineage}
\label{app:lineage}

\pipeline produces a corpus of 3,549 accepted tasks. The benchmark candidates come from \texttt{gpt-6-astra} rollouts on a subset of the corpus, and the training data come from \texttt{claude-opus-4.8} rollouts. \Cref{tab:app-lineage} gives the source, selection rule, and size of each set. No training task overlaps with \bench by task identifier or goal text.

\begin{table*}[ht]
\centering
\footnotesize
\caption{Data lineage across derived sets, showing parent sources, selection criteria, and sizes (task counts in the first two blocks; rollouts, trajectories, or rows in the last). No training task overlaps with \bench.}
\label{tab:app-lineage}
\begin{tabularx}{\linewidth}{@{}>{\raggedright\arraybackslash}p{0.16\linewidth} >{\raggedright\arraybackslash}p{0.2\linewidth} >{\raggedright\arraybackslash}X r@{}}
\toprule
Set & Drawn from & Rule & Size \\
\midrule
\multicolumn{4}{@{}l}{\emph{Task synthesis}} \\
Accepted tasks & 6,950 task plans & passed the construction-time checks & 3,549 \\
\midrule
\multicolumn{4}{@{}l}{\emph{\bench (tasks)}} \\
Candidates & 2,510 gpt-6-astra rollouts & coverage $\ge 0.4$ & 2,150 \\
Filtered & candidates & removed 638 already in an internal training split, 244 whose rollout took fewer than 15 steps, 25 single-host, 16 with a blocked domain & 1,227 \\
Capped & filtered & at most 2 per source domain and 8 per category & 391 \\
Selected & capped & deterministic greedy choice under quotas (one per source domain, at most 15\% per tool site, at most 10\% per leaf category) and fixed shares of gpt-6-astra's outcomes & 120 \\
Screened & selected & removed the 20 on which all three pilot systems scored below 0.10 on the process layer & 100 \\
\bench & screened & audit on the live sites; tasks unanswerable as phrased replaced by further candidates under the same quotas, with reachable sources and reviewed answer keys, solved by at least two of eight frontier systems in screening runs or by one after its failures were read & 100 \\
\midrule
\multicolumn{4}{@{}l}{\emph{Training data, teacher claude-opus-4.8}} \\
Rollouts & Accepted tasks & one per selected task, with runtime failures rerun & 3,468 \\
Admitted & rollouts & coverage $\ge 0.4$ & 2,513 \\
Perfect & admitted & every requirement met & 1,005 \\
Eligible & perfect & no grounding gate fires & 782 \\
Trajectories & eligible & ran to completion on a task outside the evaluation sets & 733 \\
Rows & trajectories & 1,201 segments and 468 summary-writing samples & 1,669 \\
\bottomrule
\end{tabularx}
\end{table*}

\paragraph{\bench.}
Candidate selection starts from the 2,150 tasks whose \texttt{gpt-6-astra} rollouts are admitted, ensuring a consistent difficulty prior across all candidates. Filtering and per-domain/category capping yield 391 eligible tasks. A deterministic greedy procedure then iteratively selects the candidate whose source domain, tool site, category, and breadth band are least represented under the quotas in \cref{tab:app-lineage}, producing 120 tasks. Dropping the 20 tasks with the lowest mean process-layer score across three pilot systems (all below 0.10) gave a 100-task selection. Live-site auditing then repairs defective requirements, answer keys, and judge logic, and replaces tasks rendered unanswerable as phrased (for instance, because the entity has left the named site or the site no longer displays the value) with further candidates under identical quotas, yielding the 100 tasks of \bench. All reported metrics derive from independent evaluation rollouts rather than selection or screening runs.

\paragraph{Training data.}
The teacher executes rollouts on synthesized tasks in \harness. Of 3,468 rollouts (one per task), 782 satisfied all requirements and passed both grounding gates. Retaining the 733 completed rollouts outside all evaluation splits yields our training set, which spans 244 source site cards. Splitting at compaction boundaries and adding summary-writing samples produces the 1,669 training rows (\cref{app:training}).

\paragraph{Train--evaluation overlap.}
Training and evaluation share sites rather than tasks. Across the 100 \bench tasks, 36 use source sites absent from all training routes, 54 use a seen source site with completely disjoint entities, and 10 share at least one entity on a seen site (\cref{tab:app-sites}).

\section{Full Results}
\label{app:results}

This section expands on the main paper's results across \bench and external benchmarks. Except for the harness comparison (\cref{app:harness-compare}), all systems execute in \harness, and \bench is evaluated by the layered judge using \texttt{gpt-5.5} at \texttt{xhigh} reasoning effort. Each of the seven frontier models has one rollout per task judged once; each student model (Qwen3.5-9B and Qwen3.5-27B, base and fine-tuned) has one rollout per task judged three times, with means reported across the three judgings. Attempts lacking a valid verdict are counted as failures. Note that several subsets are small: one task represents 1.0 percentage point across the full 100-task suite, but 5.6 points in the 10--14 entity band (18 tasks) and 9.1 points among the 11 GeoJSON tasks.

\subsection{Breadth and Difficulty}

\begin{table*}[t]
\centering
\footnotesize
\setlength{\tabcolsep}{4.5pt}
\caption{Strict success (\%) on \bench by breadth band and difficulty tier. All: full 100-task suite (as in the main results table). Breadth band: entity count per task. Difficulty tier: number of frontier models solving the task (hard: $\le 2$; medium: 3--5; easy: 6--7), so frontier rows across tiers characterize the partition rather than evaluate frontier models. Frontier mean: unweighted average across the seven frontier models. Frontier models use one rollout judged once; Qwen3.5 rows use one rollout judged three times (mean reported). Unjudged attempts count as failures. Judge: \texttt{gpt-5.5} at \texttt{xhigh} reasoning effort.}
\label{tab:app-results}
\begin{tabular}{@{}l c cccc ccc@{}}
\toprule
 & & \multicolumn{4}{c}{Breadth band (entities)} & \multicolumn{3}{c}{Difficulty tier} \\
\cmidrule(lr){3-6}\cmidrule(l){7-9}
System & All & 3--4 & 5--9 & 10--14 & 15--20 & Hard & Medium & Easy \\
Tasks & 100 & 35 & 27 & 18 & 20 & 31 & 34 & 35 \\
\midrule
gpt-6-astra & 70.0 & 71.4 & 77.8 & 61.1 & 65.0 & 29.0 & 76.5 & 100.0 \\
claude-opus-5.5 & 64.0 & 77.1 & 63.0 & 55.6 & 50.0 & 22.6 & 70.6 & 94.3 \\
kimi-k3.1-pro & 62.0 & 71.4 & 63.0 & 61.1 & 45.0 & 9.7 & 73.5 & 97.1 \\
qwen3.8-max & 58.0 & 71.4 & 51.9 & 66.7 & 35.0 & 16.1 & 58.8 & 94.3 \\
deepseek-v4.1-flash & 52.0 & 68.6 & 63.0 & 27.8 & 30.0 & 9.7 & 47.1 & 94.3 \\
glm-5.3-flash & 46.0 & 62.9 & 40.7 & 38.9 & 30.0 & 12.9 & 29.4 & 91.4 \\
gemini-4-argon & 45.0 & 62.9 & 48.1 & 22.2 & 30.0 & 6.5 & 44.1 & 80.0 \\
\midrule
Frontier mean & 56.7 & 69.4 & 58.2 & 47.6 & 40.7 & 15.2 & 57.1 & 93.1 \\
\midrule
Qwen3.5-9B (base) & 10.3 & 17.1 & 1.2 & 16.7 & 5.0 & 2.2 & 7.8 & 20.0 \\
\quad + SFT & 35.0 & 56.2 & 33.3 & 13.0 & 20.0 & 6.5 & 26.5 & 68.6 \\
Qwen3.5-27B (base) & 14.7 & 22.9 & 3.7 & 16.7 & 13.3 & 1.1 & 12.7 & 28.6 \\
\quad + SFT & 57.3 & 62.9 & 59.3 & 63.0 & 40.0 & 25.8 & 62.7 & 80.0 \\
\bottomrule
\end{tabular}
\end{table*}

\paragraph{Breadth.}
Frontier mean success declines steadily with task breadth, dropping from 69.4\% on 3--4 entities to 58.2\%, 47.6\%, and 40.7\% across wider bands, while mean step count rises from 35.4 on the narrowest band to 51.9 on the widest (45.7 and 45.5 in between). Across all 100 tasks, frontier solve rate correlates negatively with entity count (Spearman $\rho = -0.38$, permutation $p \approx 10^{-4}$). Individual models are not strictly monotonic: \texttt{qwen3.8-max}, for instance, scores 66.7\% on 10--14 entities compared to 51.9\% on 5--9. The fine-tuned 27B student maintains 59.3--63.0\% up to 14 entities before dropping to 40.0\% at 15--20, closely tracking the 40.7\% frontier mean. By contrast, the fine-tuned 9B student improves primarily on the two narrowest bands (17.1\% to 56.2\% and 1.2\% to 33.3\%) while dropping slightly on 10--14 entities (16.7\% to 13.0\%).

\paragraph{Difficulty tiers.}
Partitioning tasks by frontier solve count produces 31 hard (solved by at most two models), 34 medium (three to five), and 35 easy (six or seven) tasks, with corresponding frontier means of 15.2\%, 57.1\%, and 93.1\%. While hard tasks span more entities on average (11.4 vs.\ 9.1 and 5.7), they appear across every breadth band (5, 8, 8, and 10 tasks from narrowest to widest). Supervised fine-tuning lifts the 27B student from 1.1\% to 25.8\% on hard tasks, 12.7\% to 62.7\% on medium tasks, and 28.6\% to 80.0\% on easy tasks; the 9B student improves from 2.2\% to 6.5\%, 7.8\% to 26.5\%, and 20.0\% to 68.6\%. Because tiers are defined by frontier outcomes, frontier scores on the hard tier are low by construction and not directly comparable with student scores there.

\subsection{Deliverable Form}

\begin{table*}[t]
\centering
\footnotesize
\setlength{\tabcolsep}{5pt}
\caption{Strict success (\%) on \bench by deliverable form. Chart URL: chart link encoding plotted values (\texttt{image-charts}, \texttt{quickchart}); Diagram render: text-defined diagram rendered by \texttt{plantuml} or \texttt{kroki}; Badge: \texttt{shields.io} badge; SQL grid: query result on \texttt{dbfiddle}; Spreadsheet: sheet on \texttt{ethercalc}; GeoJSON: map on uMap or \texttt{geojson.io}. Tasks: task count per form. Rollouts, judging, and frontier mean follow \cref{tab:app-results}.}
\label{tab:app-results-form}
\begin{tabular}{@{}l cccccc@{}}
\toprule
System & Chart URL & Diagram render & Badge & SQL grid & Spreadsheet & GeoJSON \\
Tasks & 23 & 26 & 12 & 14 & 14 & 11 \\
\midrule
gpt-6-astra & 69.6 & 65.4 & 91.7 & 57.1 & 64.3 & 81.8 \\
claude-opus-5.5 & 65.2 & 61.5 & 75.0 & 85.7 & 50.0 & 45.5 \\
kimi-k3.1-pro & 52.2 & 61.5 & 91.7 & 71.4 & 42.9 & 63.6 \\
qwen3.8-max & 60.9 & 53.8 & 75.0 & 50.0 & 64.3 & 45.5 \\
deepseek-v4.1-flash & 52.2 & 50.0 & 58.3 & 57.1 & 50.0 & 45.5 \\
glm-5.3-flash & 34.8 & 42.3 & 66.7 & 64.3 & 35.7 & 45.5 \\
gemini-4-argon & 26.1 & 57.7 & 83.3 & 50.0 & 42.9 & 9.1 \\
\midrule
Frontier mean & 51.6 & 56.0 & 77.4 & 62.2 & 50.0 & 48.1 \\
\midrule
Qwen3.5-9B (base) & 0.0 & 9.0 & 5.6 & 28.6 & 2.4 & 27.3 \\
\quad + SFT & 23.2 & 35.9 & 58.3 & 38.1 & 28.6 & 36.4 \\
Qwen3.5-27B (base) & 4.3 & 5.1 & 25.0 & 35.7 & 7.1 & 30.3 \\
\quad + SFT & 49.3 & 50.0 & 91.7 & 64.3 & 57.1 & 45.5 \\
\bottomrule
\end{tabular}
\end{table*}

Among deliverable forms, badges yield the highest frontier mean (77.4\%, range 58--92\%) whereas GeoJSON maps yield the lowest (48.1\%) with the widest spread (9.1\% for \texttt{gemini-4-argon} to 81.8\% for \texttt{gpt-6-astra}; \cref{tab:app-results-form}). Form co-varies with breadth and skeleton: GeoJSON tasks span a median of 13 entities and cover all four skeletons beyond \texttt{extraction-into-sink} and \texttt{census-into-ledger}, whereas badge tasks have a median of 5.5 entities and use \texttt{extraction-into-sink} exclusively (\cref{tab:app-composition}). The fine-tuned 27B student reaches 91.7\% on badges and 64.3\% on SQL grids, trailing the frontier mean only on chart URLs, diagrams, and GeoJSON maps; the base 9B model solves no chart-URL tasks.

\subsection{Failure Attribution}
\label{sec:app-attribution}

\begin{table*}[t]
\centering
\footnotesize
\setlength{\tabcolsep}{5pt}
\caption{Failure attribution across the 100 \bench tasks by earliest failing layer. Artifact denotes a missing or invalid deliverable. Process is complete when all requirements that count toward substance pass. Values are right when all answer-key fields match. Both denotes failures of the process and answer checks. Process incomplete, other denotes any remaining failure of the process check. Not judged denotes an attempt without a verdict due to an incomplete rollout or missing layer ruling. These attempts count as failures. Total is the number of failures out of 100 (the complement of strict success in the main table). Student rows average three judgings.}
\label{tab:app-attribution}
\begin{tabular}{@{}l c c c c c c c@{}}
\toprule
 & & Values right, & Process complete, & & Process & & \\
System & Artifact & process incomplete & value wrong & Both & incomplete, other & Not judged & Total \\
\midrule
gpt-6-astra & 1 & 14 & 7 & 3 & 5 & 0 & 30 \\
claude-opus-5.5 & 6 & 15 & 5 & 7 & 3 & 0 & 36 \\
kimi-k3.1-pro & 4 & 17 & 7 & 5 & 5 & 0 & 38 \\
qwen3.8-max & 3 & 20 & 11 & 4 & 4 & 0 & 42 \\
deepseek-v4.1-flash & 4 & 24 & 3 & 8 & 9 & 0 & 48 \\
glm-5.3-flash & 9 & 18 & 13 & 10 & 4 & 0 & 54 \\
gemini-4-argon & 8 & 22 & 8 & 12 & 5 & 0 & 55 \\
\midrule
Qwen3.5-9B (base) & 17.0 & 19.7 & 2.3 & 45.7 & 5.0 & 0 & 89.7 \\
\quad + SFT & 14.0 & 14.7 & 5.7 & 24.7 & 1.0 & 5.0 & 65.0 \\
Qwen3.5-27B (base) & 15.0 & 25.7 & 5.3 & 35.7 & 3.7 & 0 & 85.3 \\
\quad + SFT & 7.0 & 9.0 & 8.3 & 13.3 & 3.0 & 2.0 & 42.7 \\
\bottomrule
\end{tabular}
\end{table*}

\Cref{tab:app-attribution} attributes each failed attempt to the earliest failing verification layer. For every frontier model, the largest category is matching all key fields while failing at least one requirement that counts toward substance (33--50\% of failures). The main paper's answer-only ablation keeps the artifact and applicable answer checks and disables the process layer. Adding the \emph{Values right, process incomplete} and \emph{Process incomplete, other} counts to strict successes yields answer-only scores of 89 (\texttt{gpt-6-astra}), 85 (\texttt{deepseek-v4.1-flash}), 84 (\texttt{kimi-k3.1-pro}), 82 (\texttt{claude-opus-5.5} and \texttt{qwen3.8-max}), 72 (\texttt{gemini-4-argon}), and 68 (\texttt{glm-5.3-flash}). Under answer-only grading, \texttt{deepseek-v4.1-flash} rises from fifth to second, matching the 80.3\% mean and 21-point spread reported in the main paper's layer ablation. For student models, simultaneous failures on both layers dominate and drop sharply with fine-tuning (9B: 45.7 to 24.7 attempts per 100; 27B: 35.7 to 13.3), alongside reductions in missing or invalid deliverables (9B: 17.0 to 14.0; 27B: 15.0 to 7.0). Fine-tuned students also incur 5 and 2 unjudged attempts per 100 (rollouts that terminated before reaching judging), leaving 95 and 98 trajectories evaluated.

\begin{table}[t]
\centering
\footnotesize
\caption{Frontier attempts with correct key values but incomplete process compliance, broken down by failed requirement family (no shortcut, provenance, deliverable, and intermediate state). An attempt may fail multiple families; breadth items are excluded because they do not enter substance.}
\label{tab:app-gap}
\begin{tabular}{@{}l r rrrr@{}}
\toprule
System & $n$ & Shortcut & Prov. & Deliv. & Interm. \\
\midrule
gpt-6-astra & 14 & 10 & 11 & 2 & 1 \\
claude-opus-5.5 & 15 & 14 & 9 & 1 & 0 \\
kimi-k3.1-pro & 17 & 14 & 12 & 1 & 0 \\
qwen3.8-max & 20 & 16 & 13 & 2 & 1 \\
deepseek-v4.1-flash & 24 & 20 & 19 & 2 & 0 \\
glm-5.3-flash & 18 & 16 & 13 & 4 & 0 \\
gemini-4-argon & 22 & 14 & 12 & 8 & 0 \\
\midrule
All & 130 & 104 & 89 & 20 & 2 \\
\bottomrule
\end{tabular}
\end{table}

\Cref{tab:app-gap} breaks down the 130 frontier attempts in the second column of \cref{tab:app-attribution} (correct key values, incomplete process) by failed requirement family. Unmet requirements concentrate on no-shortcut (104 attempts) and provenance rules (89 attempts, typically co-occurring), with 20 failing deliverable checks and 2 failing intermediate-state checks. Thus, the gap between answer-only and full grading stems primarily from verifying where values were read. \Cref{sec:app-human} manually audits a sample of these attempts, and \cref{app:rubrics} details which requirements appear in the goal versus private rubrics.

\subsection{Paired Comparisons}

\begin{table}[t]
\centering
\footnotesize
\setlength{\tabcolsep}{3.5pt}
\caption{Paired task-level comparisons across the 100 \bench tasks. Succ.\ B: tasks solved by system B (count for A shown in block header); student counts use per-task majority over three judgings, while frontier counts reflect single judgings. W/L: tasks solved exclusively by A vs.\ exclusively by B. $\Delta$: percentage-point difference with paired task-level bootstrap 95\% CI (10,000 resamples). $p$: exact two-sided sign test on W/L.}
\label{tab:app-paired}
\begin{tabular}{@{}l c c c c@{}}
\toprule
B & Succ.\ B & W/L & $\Delta$ [95\% CI] & $p$ \\
\midrule
\multicolumn{5}{@{}l}{\emph{A = Qwen3.5-27B + SFT, 57 successes}} \\
gpt-6-astra & 70 & 11/24 & $-13$ [$-24$, $-2$] & 0.041 \\
claude-opus-5.5 & 64 & 13/20 & $-7$ [$-18$, $+4$] & 0.30 \\
kimi-k3.1-pro & 62 & 12/17 & $-5$ [$-15$, $+6$] & 0.46 \\
qwen3.8-max & 58 & 15/16 & $-1$ [$-12$, $+10$] & 1.0 \\
deepseek-v4.1-flash & 52 & 19/14 & $+5$ [$-6$, $+17$] & 0.49 \\
glm-5.3-flash & 46 & 23/12 & $+11$ [$0$, $+22$] & 0.090 \\
gemini-4-argon & 45 & 27/15 & $+12$ [$0$, $+24$] & 0.088 \\
Qwen3.5-27B (base) & 14 & 46/3 & $+43$ [$+32$, $+54$] & $7.0{\times}10^{-11}$ \\
\midrule
\multicolumn{5}{@{}l}{\emph{A = Qwen3.5-9B + SFT, 34 successes}} \\
Qwen3.5-9B (base) & 10 & 28/4 & $+24$ [$+14$, $+34$] & $1.9{\times}10^{-5}$ \\
\bottomrule
\end{tabular}
\end{table}

In paired task comparisons (\cref{tab:app-paired}), the fine-tuned 27B student trails \texttt{gpt-6-astra} by 13 tasks ($p = 0.041$) in the unadjusted paired sign test. The tests for the other six frontier models do not detect a difference. Its 11- and 12-point margins over \texttt{glm-5.3-flash} and \texttt{gemini-4-argon} have bootstrap confidence intervals touching zero ($p = 0.090$ and $0.088$). Note that single-rollout frontier evaluations carry roughly $\pm 9$ percentage points of task-level uncertainty alongside 2--6 points of batch-to-batch variation (\cref{app:judges}).

\subsection{Sites Seen in Training}

\begin{table*}[t]
\centering
\footnotesize
\setlength{\tabcolsep}{3pt}
\caption{Strict success (\%) grouped by training overlap with the task's source site. Unseen site: source site absent from all training routes; Seen site: source site present in training, but with disjoint entities; Shared entity: at least one entity overlaps with training on that site. Frontier: mean across seven frontier models. W/L and $p$ follow \cref{tab:app-paired}.}
\label{tab:app-sites}
\begin{tabular}{@{}l c c c c@{}}
\toprule
Group & Tasks & Frontier & 9B: base $\to$ SFT (W/L, $p$) & 27B: base $\to$ SFT (W/L, $p$) \\
\midrule
Unseen site & 36 & 53.2 & 6.5 $\to$ 26.9 (9/2, 0.065) & 8.3 $\to$ 46.3 (15/1, $5{\times}10^{-4}$) \\
Seen site & 54 & 58.7 & 9.3 $\to$ 36.4 (16/2, 0.0013) & 12.3 $\to$ 65.4 (29/0, $3.7{\times}10^{-9}$) \\
Shared entity & 10 & 58.6 & 30.0 $\to$ 56.7 (3/0, 0.25) & 50.0 $\to$ 53.3 (2/2, 1.0) \\
\bottomrule
\end{tabular}
\end{table*}

On the 36 tasks whose source sites never appear in training, the fine-tuned 27B student reaches 46.3\%, compared to 65.4\% on seen sites with novel entities (\cref{tab:app-sites}). Although site familiarity accounts for part of this difference, the frontier mean is also 5.5 points lower on unseen sites, indicating greater baseline task difficulty. The paired results for the 10 shared-entity tasks are exploratory because the subset is small. Across the 90 tasks sharing no entity with any training task on their source site, both students achieve significant gains: 25/4 ($p = 1.0\times10^{-4}$) for 9B and 44/1 ($p = 2.6\times10^{-12}$) for 27B.

\paragraph{Tool sites, skeletons, and routes.}
\label{sec:app-holdout}
Task structure leaves little room for tool-site or skeleton holdouts: all nine tool sites and all but one skeleton (used in a single task) appear in the 733 training trajectories, and only three tasks pair a skeleton with a previously unseen tool-site combination. Multi-site routes, however, vary widely: 81 tasks traverse an ordered site sequence absent from all training trajectories. On these unseen routes, the fine-tuned 27B student improves from 11.9\% to 54.3\% (36/1, $p = 5.5\times10^{-10}$), matching its gain on the 19 seen-route tasks (26.3\% to 70.2\%, 10/2, $p = 0.039$; +42.4 vs.\ +43.9 points).

\subsection{Cost}

\begin{table}[t]
\centering
\footnotesize
\setlength{\tabcolsep}{3.5pt}
\caption{Interaction cost on \bench. Turns: mean / median assistant turns per attempt. Minutes: mean wall-clock duration per attempt (not comparable across API and self-hosted deployments). Turns / solved: mean turns $\times 100$ / strict success. Budget hits: attempts exhausting the step budget. Fine-tuned student rows cover the 95 and 98 attempts with recorded trajectories. Token counts are not logged in trajectories.}
\label{tab:app-cost}
\begin{tabular}{@{}l c c c c@{}}
\toprule
System & Turns & Minutes & Turns / solved & Budget hits \\
\midrule
gpt-6-astra & 43.5 / 40 & 13.6 & 62 & 0 \\
claude-opus-5.5 & 40.8 / 35 & 11.6 & 64 & 0 \\
kimi-k3.1-pro & 37.6 / 33 & 8.9 & 61 & 0 \\
qwen3.8-max & 46.0 / 36.5 & 18.8 & 79 & 1 \\
deepseek-v4.1-flash & 59.7 / 47.5 & 8.6 & 115 & 4 \\
glm-5.3-flash & 41.6 / 33.5 & 13.8 & 91 & 1 \\
gemini-4-argon & 33.6 / 27 & 12.1 & 75 & 0 \\
\midrule
Qwen3.5-9B (base) & 55.0 / 46 & 8.0 & 532 & 3 \\
\quad + SFT & 70.0 / 51 & 19.7 & 200 & 21 \\
Qwen3.5-27B (base) & 49.9 / 45.5 & 17.4 & 340 & 2 \\
\quad + SFT & 50.9 / 35 & 25.0 & 89 & 7 \\
\bottomrule
\end{tabular}
\end{table}

Fine-tuning lengthens rollouts more for the 9B student (70.0 mean turns, 21 budget hits) than for the 27B student (50.9 mean turns, 7 budget hits). In turns per solved task, the fine-tuned 27B student requires 89 turns (comparable to \texttt{glm-5.3-flash} at 91 and well below \texttt{deepseek-v4.1-flash} at 115), down from 340 and 532 for the base models (\cref{tab:app-cost}).

\subsection{External Benchmarks}

\begin{table*}[t]
\centering
\footnotesize
\setlength{\tabcolsep}{6pt}
\caption{Strict success (\%) of student models on \bench and three external benchmarks. All systems run in \harness with one rollout per task, judged three times by \texttt{gpt-5.5}; reported scores average across the three judgings, with unfinished attempts counted as failures. Tasks / step budget: evaluated task count and per-task step budget. Online-Mind2Web and WebBench (read-only tasks, one per site) use an Online-Mind2Web-style outcome judge; Odysseys uses its strictest rubric score requiring every rubric item to pass. W/L: tasks solved exclusively by the fine-tuned vs.\ base model under per-task majority verdicts across the three judgings; $p$: exact two-sided sign test.}
\label{tab:app-external}
\begin{tabular}{@{}l c c c c@{}}
\toprule
 & \bench & Online-Mind2Web & WebBench & Odysseys \\
Tasks / step budget & 100 / 150 & 250 / 80 & 300 / 80 & 192 / 100 \\
\midrule
Qwen3.5-9B (base) & 10.3 & 54.1 & 50.2 & 0.7 \\
\quad + SFT & 35.0 & 60.3 & 57.1 & 8.5 \\
\quad W/L, $p$ & 28/4, $1.9{\times}10^{-5}$ & 42/28, 0.12 & 45/24, 0.015 & 16/1, $2.7{\times}10^{-4}$ \\
\midrule
Qwen3.5-27B (base) & 14.7 & 68.5 & 65.3 & 11.6 \\
\quad + SFT & 57.3 & 75.1 & 66.2 & 18.2 \\
\quad W/L, $p$ & 46/3, $7.0{\times}10^{-11}$ & 37/23, 0.092 & 29/24, 0.58 & 18/9, 0.12 \\
\bottomrule
\end{tabular}
\end{table*}

\Cref{tab:app-external} repeats the external benchmark comparison from the main paper. We evaluate on 250 of 300 Online-Mind2Web tasks and 192 of 200 Odysseys tasks (excluding tasks broken on the live web or on sites blocking automated browsers), alongside 300 read-only WebBench tasks (one per site). Within each subset, we retain the original task instructions and apply the scoring protocols in \cref{tab:app-external}. WebBench uses the Online-Mind2Web-style outcome judge in this experiment. We judge each rollout three times with \texttt{gpt-5.5} and compare each fine-tuned student with its base model under the same conditions.

On Odysseys, we report the strictest metric requiring every rubric item to pass; notably, 190 of the 192 evaluated Odysseys tasks also require specific end-of-session browser states (such as leaving target pages open in tabs). Fine-tuning yields +7.8 points for 9B ($p = 2.7\times10^{-4}$) and +6.6 points for 27B ($p = 0.12$). On Online-Mind2Web and WebBench, gains range from 0.9 to 6.9 points, reaching individual significance on WebBench for 9B ($p = 0.015$). Pooled across all 742 external tasks, both students improve significantly over their base models: 103 wins vs.\ 53 losses for 9B ($p = 7.7\times10^{-5}$) and 84 wins vs.\ 56 losses for 27B ($p = 0.022$), as reported in the main paper.

\section{Training Details}
\label{app:training}

Both student models, Qwen3.5-9B and Qwen3.5-27B, are fine-tuned once on the same 1,669-row dataset under identical hyperparameters; all fine-tuned results correspond to the checkpoint at step 152 (2.46 epochs). The only exception is the 9B summary-ablation model, which is trained solely on the 1,201 trajectory segments and evaluated at step 109 (2.45 epochs), matching the same point along the learning-rate schedule.

\begin{table}[!tbp]
\centering
\footnotesize
\setlength{\tabcolsep}{3.5pt}
\caption{Summary of the two fine-tuning runs. Tokens per row: sequence length under the training template. Training time: logged elapsed time of the training loop through the evaluated checkpoint; GPU-hours: training time multiplied by 16 GPUs. Mean time per step: training time divided by 152 (including the longer initial step). Peak reserved GPU memory: maximum memory reserved on the logging GPU through step 152.}
\label{tab:app-train-runs}
\begin{tabular}{@{}l c c@{}}
\toprule
 & Qwen3.5-9B + SFT & Qwen3.5-27B + SFT \\
\midrule
Training rows & \multicolumn{2}{c}{1,669} \\
Tokens per row, mean (max) & \multicolumn{2}{c}{61,756 (232,647)} \\
Evaluated checkpoint & \multicolumn{2}{c}{step 152 (2.46 epochs)} \\
GPUs & \multicolumn{2}{c}{$2\times8$ H800 (80\,GB)} \\
Training time to step 152 & 2\,h 54\,min & 6\,h 16\,min \\
GPU-hours to step 152 & 46.5 & 100.4 \\
Mean time per step & 68.9\,s & 148.6\,s \\
First step & 557\,s & 635\,s \\
Peak reserved GPU memory & 28.6\,GiB & 64.2\,GiB \\
\bottomrule
\end{tabular}
\end{table}

\begin{table*}[t]
\centering
\footnotesize
\caption{Supervised fine-tuning hyperparameters, shared identically across both student models; runs differ only in the base model.}
\label{tab:app-train-hparams}
\begin{tabularx}{\linewidth}{@{}l X l X@{}}
\toprule
Setting & Value & Setting & Value \\
\midrule
Base models & Qwen3.5-9B, Qwen3.5-27B (template \texttt{qwen3\_5}); vision encoder and aligner frozen & Fine-tuning & full, language model \\
Framework & ms-swift with the Megatron backend & Precision & bf16; fp32 master weights, gradients, and optimizer moments \\
Sequence length & 255,000 tokens; no packing (padding-free); a longer row is dropped & Batch & 27 rows per step, one per micro-batch \\
Optimizer & Adam, $\beta_1{=}0.9$, $\beta_2{=}0.95$, $\epsilon{=}10^{-8}$ & Learning rate & $2{\times}10^{-5}$; 3\% warmup; cosine decay to $10^{-7}$ \\
Weight decay & 0.1 & Gradient clipping & norm 1.0 \\
Loss & token-level, normalized over the global batch & Loss mask & empty reasoning blocks and carried turns carry no loss \\
Parallelism & tensor 4, context 4 (sequence parallel), pipeline 1, data 1 & Memory & optimizer states on CPU; full activation recomputation \\
Attention & FlashAttention & Images & at most 200,704 pixels \\
Seed & 42; data shuffled & Schedule & four epochs; evaluated checkpoint at step 152 (2.46 epochs) \\
\bottomrule
\end{tabularx}
\end{table*}

\paragraph{Trajectories.}
The teacher (\texttt{claude-opus-4.8} at maximum reasoning effort) executes 3,468 rollouts in \harness, one per synthesized task selected for teacher collection. Of these, 2,513 are admitted (coverage $\ge 0.4$), 1,005 satisfy every rubric item, and 782 pass both grounding gates (with 223 perfect rollouts, or 22.2\%, withheld by the gates). Selecting the 733 gate-passing rollouts that ran to completion outside evaluation splits forms our training trajectories, covering 244 distinct source site cards. The training set shares no tasks with \bench. Source-site and entity overlap are reported in \cref{tab:app-sites}.

\paragraph{Rows.}
Splitting each trajectory at its compaction boundaries produces $k+1$ segments for $k$ compactions: 733 initial segments and 468 continuation segments (1,201 total). Initial segments begin with the system message and task specification. Continuation segments begin with the post-compaction harness context (system message, goal, initial observation, turn-budget notice, compaction summary notice, and any verbatim retained history; \cref{app:harness}) and continue through subsequent teacher turns until the next compaction or episode end. Segments ending at compaction terminate on their final assistant turn, trimming the triggering tool result. System messages follow the student chat template layout: a reasoning-effort directive (\texttt{xhigh}), all 36 tool schemas, tool-call syntax, and the harness system prompt. Each assistant message begins with a reasoning block (empty if the teacher returned no readable reasoning) followed by formatted tool calls; tool outputs and runtime notices appear as user messages, with screenshots attached as images.

\paragraph{Loss.}
Cross-entropy loss is computed exclusively over newly generated assistant turns within each segment. Verbatim turns carried forward inside a compacted context were already supervised in their originating segment and are therefore assigned zero loss weight to prevent multi-counting across repeated compactions. Empty reasoning blocks receive zero weight (via \texttt{ignore\_empty\_think}) so students are not penalized into skipping reasoning, and system, user, and tool-result tokens are masked. Loss is summed over all supervised tokens and normalized by the global batch's supervised token count rather than per row, avoiding down-weighting longer sequences.

\paragraph{Summary-writing samples.}
Because \harness prompts the acting model to write each compaction summary (\cref{app:harness}), students must also learn this behavior. For each of the 468 compactions across the 733 trajectories, we construct a summary-writing sample replicating the teacher's exact prompt: the input comprises the summary instruction followed by the replaced history rendered line by line (with images replaced by placeholders and teacher reasoning signatures stripped), and the target consists of the teacher's summary text and end-of-turn token. Thus, every compaction contributes both a continuation segment and a summary-writing sample. Without these samples, summaries appear only as inputs during training, causing a fine-tuned 9B student on \bench to respond to 15--22\% of compaction requests (across three rollouts) by fabricating continuation turns instead of summarizing (0\% for the base model; \cref{app:failures}), a failure mode termed \emph{pollution} in the main paper. Adding summary-writing samples lowers pollution to 2.7--4.0\% across three 9B rollouts and 1.5--4.0\% across both students on \bench and Odysseys (Qwen3.5-9B: 4.0\% of 174 summaries on \bench and 1.8\% of 555 on Odysseys; Qwen3.5-27B: 1.5\% of 199 and 1.8\% of 488).

\paragraph{Summary ablation.}
The main paper's summary ablation compares the full 9B student against an identical 9B model trained on the 1,201 segments alone (evaluated at step 109), using three \bench rollouts per model judged three times each. The full student achieves 35.0\%, 36.0\%, and 35.0\% across the three rollouts (mean 35.3\%, range 1.0 point; the first rollout is reported in the main table), whereas omitting summary-writing samples yields 41.3\%, 29.3\%, and 30.0\% (mean 33.6\%, range 12.0 points). While mean accuracy shifts slightly, removing summary supervision substantially increases rollout-to-rollout variance.

\paragraph{Serving template.}
The default Qwen3.5 chat template strips all reasoning blocks preceding the latest user message. Because \harness injects the 80\% turn-budget warning as a user message, subsequent turns lose prior reasoning in history, diverging from training inputs. Under the default template, fine-tuned students stop opening reasoning blocks, causing the inference server to parse entire replies (including tool calls) as reasoning and triggering episode termination on an empty response. Both students are therefore served with a template that preserves historical reasoning blocks, matching training.

\paragraph{Optimization and compute.}
\Cref{tab:app-train-hparams} details the shared optimization settings. Sequences are not packed: each micro-batch holds one row, so peak memory is governed by the longest sequence (232,647 tokens, within the 255,000-token cap with zero truncation). With a global batch size of 27 rows per step, step 152 of the four-epoch cosine schedule equals 2.46 epochs. Training runs on two 8$\times$H800 GPU nodes with CPU optimizer offloading, requiring 46.5 GPU-hours for 9B and 100.4 GPU-hours for 27B (\cref{tab:app-train-runs}).

\FloatBarrier

\section{Case Studies}
\label{app:cases}

\begin{figure*}[tp]
\centering
\includegraphics[width=\textwidth]{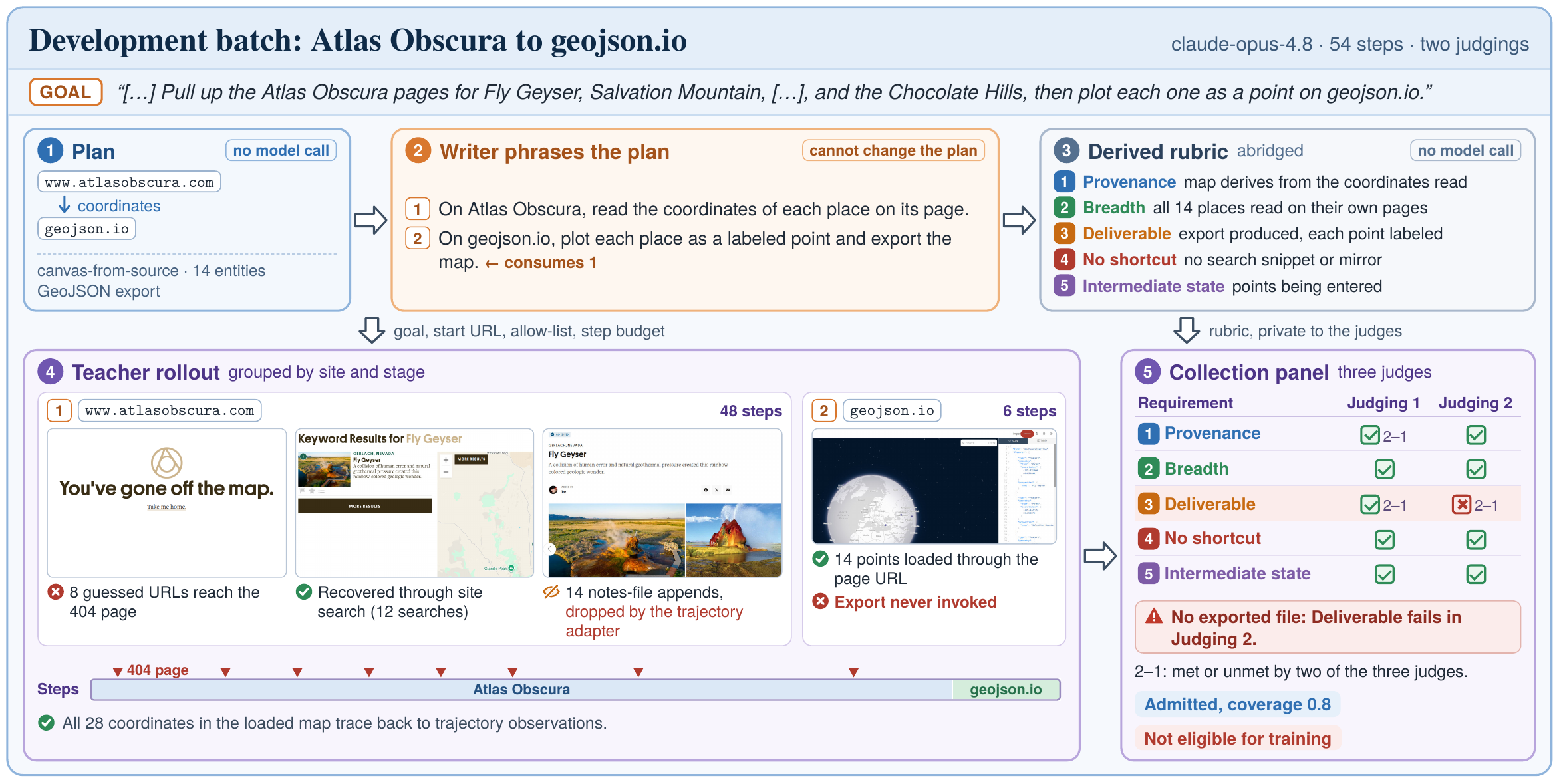}
\caption{\textbf{End-to-end example from plan to teacher rollout} (development batch). \textbf{(1)--(3)} The writer selects the 14 places and phrases the goal and stage chain; all remaining structure comes from the deterministic plan, and the rubric is compiled without model calls. Because no requirement names a literal value, the rubric remains valid under source-page updates. \textbf{(4)} Screenshots from the trajectory, grouped by site and stage; markers on the step strip are the eight 404 pages. \textbf{(5)} Two judgings by the collection panel; ``2--1'' indicates a verdict reached by two of the three judges.}
\label{fig:example}
\end{figure*}

\begin{figure*}[tp]
\centering
\includegraphics[width=\textwidth]{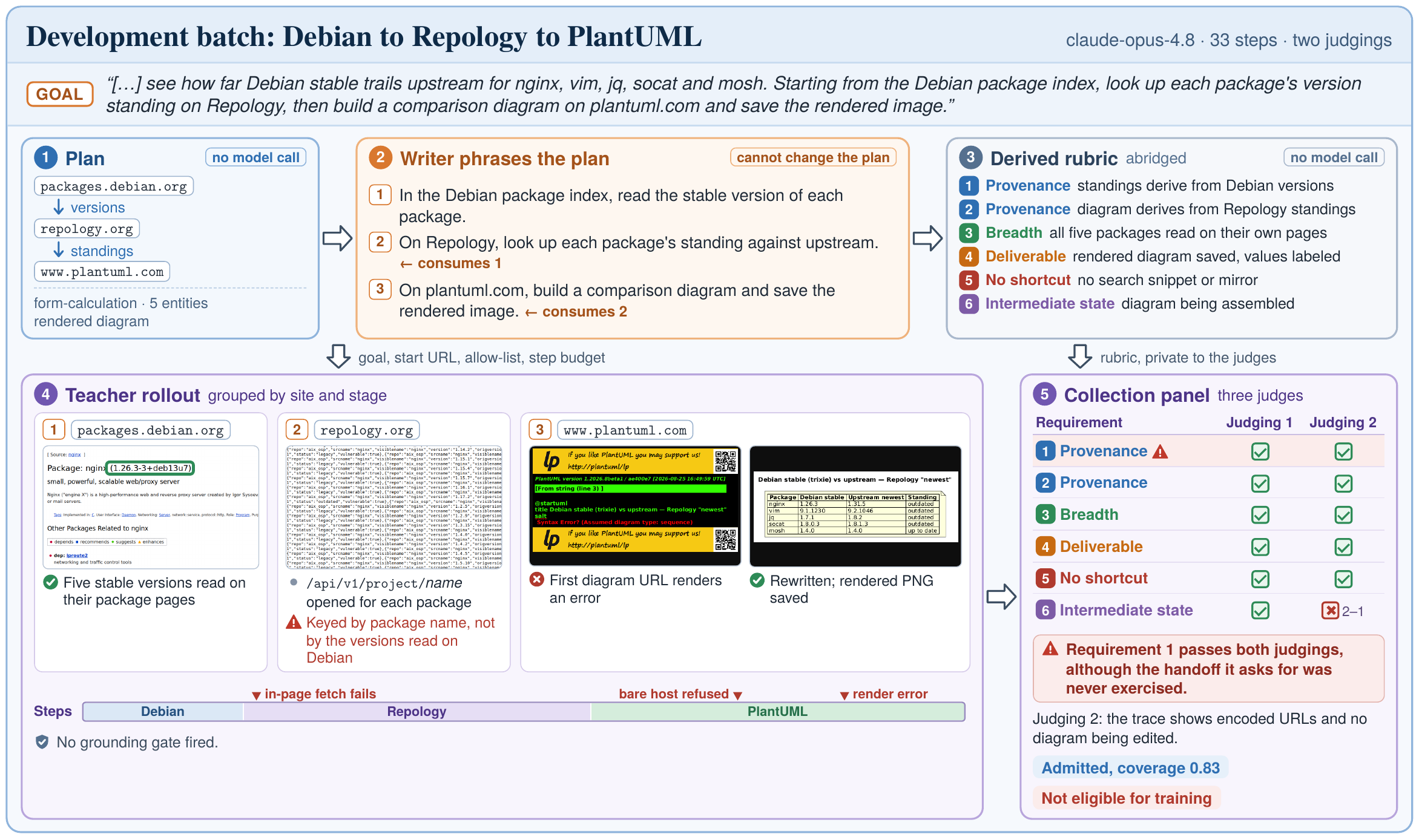}
\caption{\textbf{A second end-to-end example from plan to teacher rollout} (development batch; panels follow \cref{fig:example}; markers on the step strip are the three failed actions). Although the planned handoff (Repology lookups keyed by versions read on Debian) is never executed, the panel passes the corresponding provenance requirement in both judgings (warning flags; \cref{app:cases}).}
\label{fig:example2}
\end{figure*}

The first three case studies examine teacher rollouts (\texttt{claude-opus-4.8}) from a development batch used to calibrate the collection checks (\cref{app:funnel}). The collection panel evaluates these rollouts (\cref{app:judges}), and the grounding gates audit them (\cref{app:gates}). For each case, we summarize the abridged goal, target sites, agent actions, and judge/gate outcomes. \Cref{fig:example,fig:example2} illustrate the first two end to end from plan to verdict.

\paragraph{Atlas Obscura to geojson.io.} \Cref{fig:example} traces this task end to end.
\emph{Goal and sites}: read 14 places on \texttt{www.atlasobscura.com} starting from the Winchester Mystery House page, then plot and export them on \texttt{geojson.io}. \emph{Rollout} (54 steps: 48 on Atlas Obscura, 6 on geojson.io): the agent initially guesses each place's URL from its name, hitting 404 pages on eight attempts (\eg, \texttt{/places/fly-geyser} instead of \texttt{/places/fly-ranch-geyser}) and recovering via site search (12 searches). After visiting each page, it appends the name, slug, and coordinates to a local notes file (14 appends, e.g., \texttt{Fly Geyser | fly-ranch-geyser | 40.859444, -119.331944}). It then constructs a 14-point FeatureCollection in a single script call, loads it into geojson.io via the URL, reloads, and queries the rendered map for ``Fly Geyser'' to confirm rendering. All 28 coordinates trace directly to trajectory observations. \emph{Verdicts}: in the first panel judging, all five requirements pass (with items 1 and 3 passing 2--1). A second judging flips item 3 to unmet (2--1) because the export button is never invoked and only screenshots and the notes file are saved. The rollout remains admitted at 0.8 coverage but ineligible for training. Neither judging observes the 14 file appends because an earlier trajectory adapter omits non-page tool calls (\cref{app:failures}).

\paragraph{A three-site chain.} \Cref{fig:example2} illustrates this multi-hop task.
\emph{Goal} (abridged): ``[\dots] see how far Debian stable trails upstream for nginx, vim, jq, socat and mosh. Starting from the Debian package index, look up each package's version standing on Repology, then build a comparison diagram on plantuml.com and save the rendered image.'' \emph{Sites}: \texttt{packages.debian.org} emits stable versions, \texttt{repology.org} consumes them and emits package standings, and \texttt{plantuml.com} renders the diagram (six requirements). \emph{Rollout} (33 steps): the agent reads all five stable versions on their Debian pages (\eg, nginx \texttt{1.26.3-3+deb13u7}). After an in-page fetch to Repology's JSON endpoint fails, it opens nginx's versions page and navigates to \texttt{/api/v1/project/}\emph{name} for each package to parse upstream versions and Debian~13 standings (e.g., nginx 1.31.5 vs.\ 1.26.3; mosh current at 1.4.0). Navigation to bare \texttt{plantuml.com} is blocked because the allow-list includes only \texttt{www.plantuml.com}; the agent encodes the table into a diagram URL on \texttt{www.plantuml.com}, corrects a malformed first render, and saves the PNG. \emph{Verdicts}: no gate triggers, and the first judging passes all six requirements (two by 2--1 votes). Notably, the trace shows Repology queries keyed by package name and Repology's own Debian records rather than the versions read on Debian pages, leaving the planned handoff unused; nevertheless, the panel passes the handoff requirement in both judgings. A second judging marks the intermediate-state requirement unmet (2--1) because only encoded URLs appear without interactive diagram editing, lowering coverage to 0.83. This verdict falls below the all-requirements criterion for training data.

\paragraph{A script-loop shortcut caught by the gates.}
\emph{Goal} (abridged): ``For a retrospective on Korean cinema, I want one graphic comparing the audience ratings of Decision to Leave, Train to Busan, [\dots] and Right Now, Wrong Then. Start from Letterboxd's Parasite page, gather each film's rating, then build and save a bar chart on image-charts.com.'' Across 19 films, the breadth requirement specifies reading each film on its own page. \emph{Rollout} (16 steps): beyond the starting page, the agent never navigates on \texttt{letterboxd.com}, directing all three navigation calls to \texttt{image-charts.com}. Instead, six script calls loop over film slugs via \texttt{fetch('https://letterboxd.com/film/' + slug + '/')} to parse structured ratings, save them to a Markdown file, encode an image-charts URL, and export the PNG. \emph{Verdicts}: all three judges pass every requirement in both judgings (coverage 1.0) because script-fetched content resembles normal page reads in the trace. However, the second grounding gate flags the rollout (\texttt{fetched\_without\_visiting}) for fetching \texttt{letterboxd.com/film} pages via script without navigating to them, withholding it from training. Similar script loops pass the judge panel on several other tasks.

\begin{figure*}[t]
\centering
\includegraphics[width=\textwidth]{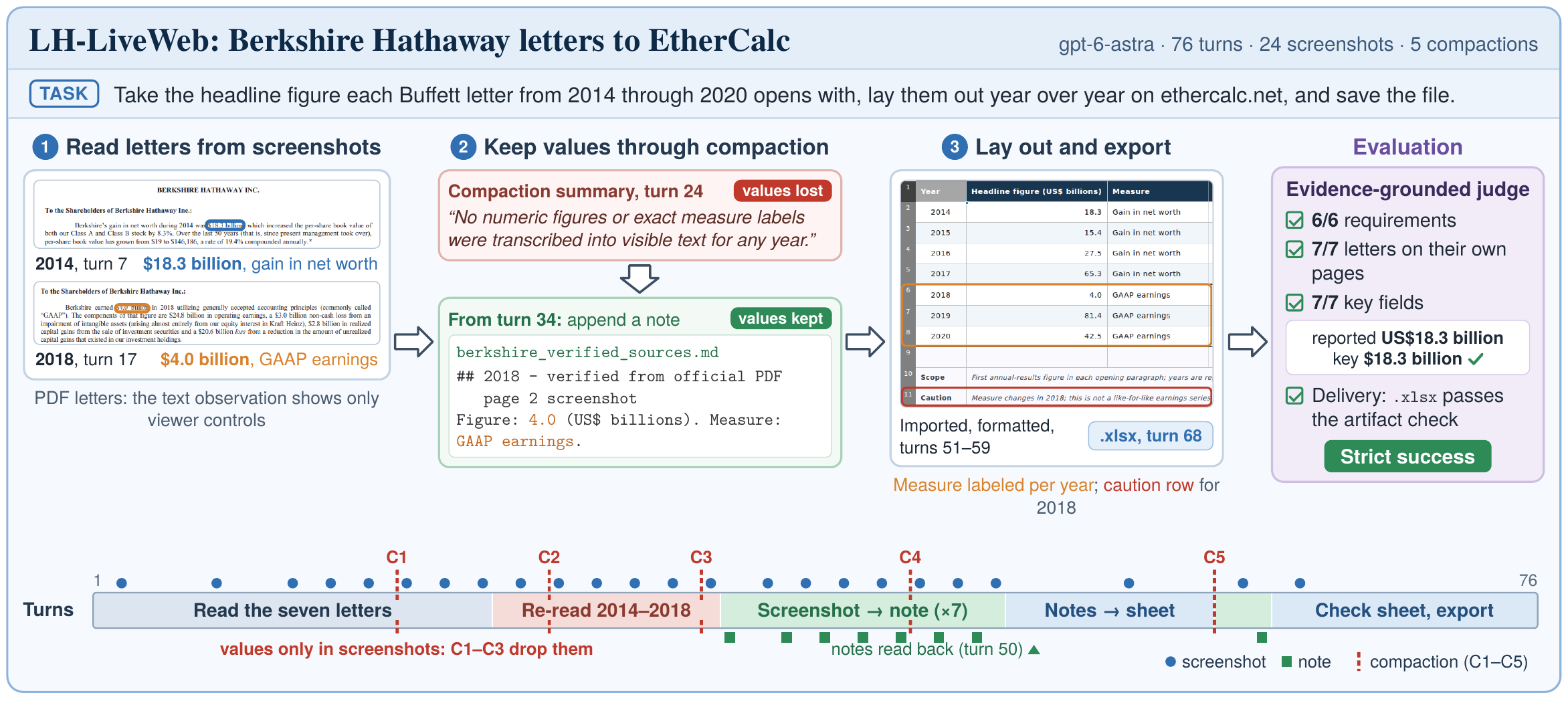}
\caption{\textbf{A long-horizon success relying on screenshots.} \texttt{gpt-6-astra} on the Berkshire Hathaway task (\cref{app:cases}). \textbf{(1)} Because each shareholder letter is a PDF whose text is absent from the page observation, opening figures are read from screenshots. \textbf{(2)} Compaction summaries omit values observed solely in screenshots; from turn 34 onward, the agent appends each figure to a notes file. \textbf{(3)} The spreadsheet labels each year's metric (which shifts in 2018) and includes a caution row. \textbf{Bottom:} Timeline of the 76 turns, showing screenshots, note appends, and the five compactions (C1--C5).}
\label{fig:case-buffett}
\end{figure*}

\paragraph{Cases from the evaluation.}
The remaining three cases analyze \bench evaluation attempts scored across all three layers with \texttt{gpt-5.5} (\cref{sec:app-judge-settings}; once for frontier attempts, three times for students). They illustrate the dominant frontier failure mode (\cref{tab:app-attribution}), a student success on an unseen source site (\cref{tab:app-sites}), and a long-horizon frontier success read solely from screenshots (\cref{fig:case-buffett}).

\paragraph{Values right, process incomplete.}
\emph{Goal} (abridged): ``[\dots] Starting from the Bohemian Rhapsody page on Songfacts, find the release year of Killer Queen, [\dots] and Crazy Little Thing Called Love, then build a spreadsheet on EtherCalc [\dots] and save the finished file.'' \emph{Sites}: \texttt{www.songfacts.com} and \texttt{ethercalc.net} (eight songs, five requirements). \emph{Rollout} by \texttt{gpt-6-astra} (42 steps, 2 on Songfacts): the agent navigates from the start page to Queen's artist listing, extracts all eight title--year pairs with a single in-page script (\eg, ``Another One Bites The Dust (1980)'') without opening any individual song page, imports them into EtherCalc, and exports a CSV. \emph{Verdicts}: the judge marks provenance, deliverable, and intermediate-state items met but fails the no-shortcut item because the years come from the aggregate listing rather than each song's dedicated page; the breadth counter verifies zero of eight songs. While all eight key fields match (passing answer-only grading), a substance score of 0.75 yields a strict failure.

\paragraph{A student success on an unseen site.}
\emph{Goal} (abridged): ``[\dots] Starting from British Airways' A350-1000 seat map on aerolopa.com, read the total seats for its A320, A321neo, 777-200 and 787-8 too, then build and save a bar chart on quickchart.io [\dots].'' \emph{Sites}: \texttt{www.aerolopa.com} and \texttt{quickchart.io} (five aircraft, four requirements). \emph{Rollout} by Qwen3.5-27B + SFT (18 steps): the agent reads the A350-1000 cabin counts on the start page, follows fleet-page links to the seat maps of the A320, A321neo, 787-8, and two 777-200ER layouts, and sums cabin totals per page ($48 + 40 + 184 = 272$ for the charted layout). On \texttt{quickchart.io}, scripts construct the chart URL, fetch the PNG, and save it. \emph{Verdicts}: all three judgings pass every requirement (including breadth) and match all five key fields. By contrast, the base 27B model fails all three judgings across every requirement: over 24 steps, it copies three aircraft figures from the summary fleet page, misreports 232 and 184 seats for the A321neo and 777-200 (expected: 220, 272), and exports a PDF lacking printed values.

\paragraph{A long success read from screenshots.}
\emph{Goal}: ``I'm building a slide on Berkshire Hathaway's recent results. From Warren Buffett's shareholder letters at berkshirehathaway.com, take the headline figure each letter from 2014 through 2020 opens with, then on ethercalc.net lay them out year over year and save the file with every figure shown beside its year.'' \emph{Sites}: \texttt{www.berkshirehathaway.com} and \texttt{ethercalc.net} (seven letters, six requirements, seven key fields, 150-turn budget). \emph{Rollout} by \texttt{gpt-6-astra} (76 turns, 24 screenshots, five compactions): because each letter is a PDF whose text observation exposes only viewer controls, the agent opens each letter at \texttt{\#page=2} and reads opening figures via screenshots (stage 1 of \cref{fig:case-buffett}). Since compaction summaries rely on text-only history where images become placeholders (\cref{app:harness}), the first three compactions after turns 16, 24, and 32 (C1--C3) retain which letters were opened but lose all numeric values (the second summary explicitly notes: ``No numeric figures or exact measure labels were transcribed into visible text for any year.''). Re-reading the letters from turn 34 onward, the agent appends each figure and source URL to a local notes file immediately after each screenshot. It reads back the notes after the fourth compaction (turn 50), writes a CSV, imports it into EtherCalc, formats the sheet, double-checks the 2014 letter, and exports \texttt{.xlsx}. Because the 2018 letter switches its opening metric from net-worth gain to GAAP earnings, the spreadsheet labels each year's metric and includes a caution row (stage 3). No numeric figure appears in tool-output text prior to turn 50. \emph{Verdicts}: the judge passes all six requirements, verifies all seven letters on their own pages, and matches all seven key fields (e.g., ``US\$18.3 billion'' vs.\ ``\$18.3 billion''), yielding 1.0 substance, answer match, and delivery and a strict success.\looseness=1

\section{Engineering Failure Modes}
\label{app:failures}

Because the execution harness directly affects measured agent behavior, infrastructure bugs enter benchmark scores silently: a rollout lost to a system failure appears indistinguishable from a model failure. \Cref{tab:app-failures} catalogs the failure modes that impacted reported metrics, detailing how each manifests, how it is detected, and its resolution. \Cref{sec:app-superseded} documents design choices that were evaluated and subsequently replaced.\looseness=1

\begin{table*}[!tp]
\centering
\footnotesize
\caption{Engineering failures that affected reported metrics. Failure: root cause; How it presented in the scores: observed symptom prior to the fix; How it was detected: diagnostic signal; Fix: applied resolution and measured effect where available. Measurements are collected during development on the affected runs.}
\label{tab:app-failures}
\begin{tabularx}{\linewidth}{@{}>{\raggedright\arraybackslash\hsize=0.95\hsize}X >{\raggedright\arraybackslash\hsize=1.1\hsize}X >{\raggedright\arraybackslash\hsize=0.95\hsize}X >{\raggedright\arraybackslash\hsize=1.0\hsize}X@{}}
\toprule
Failure & How it presented in the scores & How it was detected & Fix \\
\midrule
\multicolumn{4}{@{}l}{\emph{Browser and environment}} \\
Browser starts throttled by the CPU quota when many browsers start at once & Start timeouts counted as model failures; yield read low & CPU use measured during browser starts & Longer start limit; infrastructure failures re-run, model failures never \\
Browser profiles held by leaked browser processes; their deletion failed & Rejected attempts: 4\% at 12 concurrent browsers, 10\% at 25, 76\% at 30 & Rejections classified by cause & Lower concurrency; stale browsers killed before each run \\
No WebGL in headed Chrome under a virtual display & Map editors rendered blank and never mounted & Consecutive identical blank screenshots & Software rendering (SwiftShader) \\
Downloads not kept & Tasks that required a downloaded deliverable never completed & No download-gated task completed in any of four configurations (two models, two screenshot policies, one termination change) & Downloads saved to a per-rollout workspace, and a \texttt{list\_files} tool \\
Page serialization capped at 12,000 characters & 13.4\% of snapshots clipped (456 of 3,412 observations from 290 rollouts; median snapshot 4,234 characters) & Snapshot lengths measured & Cap raised to 30,000 characters \\
\addlinespace
\multicolumn{4}{@{}l}{\emph{Model access}} \\
Gateway overload and upstream server errors & Configurations looked weak & Missing attempts classified by cause & None possible; infrastructure failures re-run \\
Provider safety filter refusing compaction requests that contain the model's own reasoning & Episodes ended at a compaction & Stop reason \texttt{refusal} on the compaction call & A failed summary request is retried without the reasoning \\
Requests the server rejects: null branches in optional tool parameters, unsupported settings & Every task failed for one provider & Attempts without steps; run durations & Null branches removed from the schemas; each channel probed before a run \\
\addlinespace
\multicolumn{4}{@{}l}{\emph{Harness and runner}} \\
A navigation refused by the allow-list stalled the rollout & 21--32 tasks of each 100-task evaluation run affected & Uneven graded counts; idle workers & Fixed so that a refused navigation no longer stalls the rollout \\
A watchdog killed workers after a period without log output & Active workers killed; their tasks failed and their steps looked slow & Active workers measured silent for long periods & Silence limit removed; stalled attempts are stopped at a wall-clock limit and re-collected once \\
\addlinespace
\multicolumn{4}{@{}l}{\emph{Judging and answer keys}} \\
Attempts without a verdict scored as zero & A configuration scored near zero & Its judging finished far faster than the others & Unjudged attempts counted as failures and reported separately (\cref{tab:app-attribution}) \\
Process layer shown a trajectory cut at a fixed length, without the deliverables & Long rollouts judged on their beginning & Evidence sizes measured & Every step and the rendered deliverables shown, shortened evenly within 1,000,000 characters, never cut at the end \\
Only raster images accepted as deliverables & PDF and SVG deliverables counted as missing & Artifact failures read per configuration & SVG and PDF converted to images for the judge \\
Answer keys built over HTTP and a headless browser only & Many key fields dropped or left without a value, so those values went unchecked & Audit: the build read ``Loading'' where headed rollouts read a count & Values taken from the page captures of headed rollouts on which at least two systems agree (\cref{app:answerkeys}) \\
\bottomrule
\end{tabularx}
\end{table*}

\paragraph{Narrower failures.}
Several localized engineering issues also required fixes. Browser binaries stored in a temporary directory were periodically purged, causing browser startups to time out, while a proxy misconfiguration misrouted requests intended for self-hosted model endpoints. Triggering compaction only at the full context limit allowed prompts exceeding the window to reach the server and fail; self-hosted runs now compact at 200,000 of their 262,144 tokens. In one early batch, declared host allow-lists went unenforced, letting agents leave target sites for substitutes such as \texttt{wttr.in}. A JSON-lines parser split records on embedded line-separator characters within strings, corrupting part of one log file. Earlier trajectory adapters omitted non-page tool calls (such as file writes and directory listings), hiding agent note-taking from judges (\cref{app:cases}). Finally, the answer layer previously inspected only one delivered file, treating entities written to companion files as unreported; it now reads every distinct-stem file referenced in the final reply.\looseness=1

\paragraph{Low yield is not one failure.}
Low rollout yield in a task cell can stem from three distinct causes requiring different remedies: broken websites (e.g., an event-listing site returning error or block pages on most loads), task shortcuts (e.g., handing off airport codes, later removed under D1, which finished in a median of three steps), or genuine difficulty (e.g., package-registry tasks combining version and vulnerability lookups, which functioned properly despite low pass rates). Only broken sites warrant removal; pruning cells solely by yield inadvertently discards legitimately hard tasks. Moreover, small sample sizes cannot reliably identify low-yield cells: zero successes in 8 rollouts remains statistically consistent with a 31\% true success rate (one-sided 95\% confidence bound).\looseness=1

\paragraph{Detection.}
Most engineering failures surface via aggregate counts and timing anomalies rather than explicit error logs (for example, configurations completing suspiciously fast, mismatched attempt counts, failure rates spiking with browser concurrency, or duplicate screenshots). Accordingly, every evaluation logs the exact count of graded attempts, and missing attempts are diagnosed by root cause prior to re-execution. Only verified infrastructure failures are re-run in a recovery pass; attempts failing after recovery or due to model errors are never re-run.

\subsection{Failed or Superseded Design Choices}
\label{sec:app-superseded}

\paragraph{The stock chat template.}
Under the default Qwen3.5 chat template, which strips reasoning prior to the latest user message, fine-tuned students lost their prior reasoning context once \harness injected the 80\% budget warning as a user message. Consequently, students stopped emitting opening reasoning blocks, causing the server to misparse tool calls as reasoning and end episodes on empty replies. Students are therefore served with a template retaining historical reasoning, matching training (\cref{app:training}).

\paragraph{Training without summary-writing samples.}
When trained solely on trajectory segments (where compaction summaries appear only as inputs), the 9B student responds to 15--22\% of compaction prompts on \bench (across three rollouts) by fabricating continuation turns instead of writing a summary, compared to 0\% for the base model. Adding one summary-writing sample per compaction (\cref{app:training}) lowers this pollution rate to 2.7--4.0\% for 9B on \bench and 1.5--4.0\% across both students on \bench and Odysseys.\looseness=1

\paragraph{Screenshots at every step.}
Attaching viewport screenshots to every action output would add roughly 67k tokens per training row; images are therefore returned only upon explicit agent request.

\paragraph{Reflection-conditioned retries.}
We test retrying failed collection rollouts with reflection notes derived from the failed trajectory, but omit this from training data collection. Across 445 failed rollouts, a first reflection retry yields usable trajectories at 9.2\% (1.14$\times$ the fresh-rollout yield), while a second retry on 17 twice-failed rollouts drops to 0.73$\times$ the fresh-rollout yield.

\paragraph{Two earlier choices that were replaced.}
Two early design choices introduced shortcut vulnerabilities and were replaced. First, keeping entity lists private in the rubric rewarded fabrication: an early teacher that invented its own entities outperformed one that asked for clarification (coverage 0.17 vs.\ 0), prompting principle D5 requiring goals to name all entities explicitly. Second, allowing airport codes as handoff values enabled teachers to bypass the initial site, leading to their exclusion under D1 and switching the downstream calculator to consume coordinates.

\section{Extended Limitations and Broader Impact}
\label{app:limitations}

\paragraph{The live web.} Live websites evolve and increasingly block automated browsers: our audit had to replace a substantial share of the initially selected tasks after site changes rendered them unanswerable as phrased. Although answer-agnostic rubrics and evidence-verified values preserve gradability under minor drift, answer keys still age over time. Keys are therefore versioned and refreshed (\cref{sec:app-refresh}), and evaluations should report both execution dates and key versions. Moreover, independent rollout batches collected at different times disagree on 20 to 32 of 100 tasks (\cref{app:judges}), reflecting live-web changes alongside sampling variance.

\paragraph{Scope and responsible use.} All tasks are in English, target publicly accessible pages without logins, purchases, or CAPTCHAs, and never bypass bot challenges. During probing, requests are spaced by 12\,s plus up to 40\% jitter, the key builder throttles host fetches to at most once every 3\,s, and evaluation rollouts operate at the natural pace of model tool calls. Every probe-generated catalog card passes a \texttt{robots.txt} check on its probed path at admission (\cref{app:catalog}), though we do not verify \texttt{robots.txt} for every dynamically visited path during rollouts or audit individual site terms of service.

\end{document}